\PassOptionsToPackage{framemethod=tikz}{mdframed}
\documentclass[11pt,letterpaper,onecolumn]{arXiv-2605.19597v1/hunyuan_arxiv}
\renewcommand{\absfont}{\normalfont\linespread{1.2}\fontsize{10}{12}\selectfont}

\graphicspath{{}{arXiv-2605.19597v1/}}

\usepackage[authoryear,sort&compress,round]{natbib}
\usepackage[most,breakable,skins]{tcolorbox}
\tcbuselibrary{skins,breakable}
\usepackage{microtype}
\usepackage{wrapfig}
\usepackage{listings}

\usepackage{booktabs}
\usepackage{tabularx}
\usepackage{array}
\usepackage{multirow}
\usepackage{tikz}
\usetikzlibrary{
    arrows.meta,
    positioning,
    fit,
    calc,
    backgrounds
}

\newtcblisting{toolcall}{
    listing only,
    listing options={
        basicstyle=\small\rmfamily,
        columns=fullflexible,
        keepspaces=true,
        breaklines=true,
        breakatwhitespace=false
    },
    colback=gray!5,
    colframe=gray!30,
    boxrule=0.4pt,
    arc=1pt,
    left=6pt,
    right=6pt,
    top=1pt,
    bottom=1pt,
    before skip=4pt,
    after skip=4pt
}

\let\cite\citep

\usepackage{amsmath,amsfonts,amssymb,amsthm}
\usepackage{booktabs,array,tabularx,multirow,ragged2e,xcolor}
\usepackage{tikz}
\usetikzlibrary{arrows.meta,positioning,shapes.geometric,fit,backgrounds,calc}
\usepackage[most]{tcolorbox}

\definecolor{exposeRed}{HTML}{B91C1C}
\definecolor{exploitAmber}{HTML}{B7791F}
\definecolor{misleadBlue}{HTML}{1D4ED8}
\definecolor{judgeBlue}{HTML}{1D4ED8}
\definecolor{softGray}{HTML}{F3F4F6}
\definecolor{borderGray}{HTML}{CBD5E1}
\definecolor{codeBg}{HTML}{F8FAFC}
\definecolor{codeFrame}{HTML}{D5DDE8}
\definecolor{codeTitleBg}{HTML}{EEF4FF}
\definecolor{codeTitleText}{HTML}{1E3A8A}
\definecolor{codeAccent}{HTML}{2563EB}
\definecolor{tableHeadBg}{HTML}{EAF1F8}
\definecolor{tableBandBg}{HTML}{F7FAFC}
\definecolor{tableGroupBg}{HTML}{F1F5F9}
\definecolor{tableRule}{HTML}{94A3B8}
\definecolor{tableText}{HTML}{1F2937}

\usepackage{enumitem}
\setlist[itemize]{leftmargin=*}
\setlist[enumerate]{leftmargin=*}

\theoremstyle{definition}

\newsavebox{\fullwidthbox}
\newlength{\fullwidthnarrow}
\newlength{\fullwidthwide}

\AtBeginEnvironment{tabular}{\arrayrulecolor{tableRule}}
\AtBeginEnvironment{tabularx}{\arrayrulecolor{tableRule}}

\newtcblisting{boxedcode}[1][]{
  enhanced,
  listing only,
  listing engine=listings,
  breakable,
  width=0.88\textwidth,
  center,
  colback=codeBg,
  colframe=codeFrame,
  colbacktitle=codeTitleBg,
  coltitle=codeTitleText,
  fonttitle=\sffamily\bfseries\footnotesize,
  boxrule=0.45pt,
  arc=2pt,
  borderline west={2pt}{0pt}{codeAccent},
  left=9pt,
  right=9pt,
  top=7pt,
  bottom=7pt,
  before skip=8pt,
  after skip=10pt,
  listing options={
    basicstyle=\ttfamily\scriptsize\color{black!82},
    breaklines=true,
    columns=fullflexible,
    keepspaces=true,
    showstringspaces=false
  },
  #1
}

\AtBeginDocument{%
  \setlength{\parindent}{0pt}%
  \setlength{\parskip}{0.6\baselineskip plus 2pt}%
}

\makeatletter
\renewcommand{\abscontent}{}
\renewenvironment{abstract}
  {\begin{tcolorbox}[
      colback=gblue9!5,
      colframe=gblue9!5,
      boxrule=0pt,
      arc=6pt,
      left=8pt,right=8pt,
      top=6pt,bottom=6pt,
      breakable]
   \absfont}
  {\end{tcolorbox}\par\bigskip}
\makeatother

\usepackage{amsmath,amsfonts,bm}

\def\eqref#1{equation~\ref{#1}}

\def\1{\bm{1}}

\DeclareMathAlphabet{\mathsfit}{\encodingdefault}{\sfdefault}{m}{sl}
\SetMathAlphabet{\mathsfit}{bold}{\encodingdefault}{\sfdefault}{bx}{n}

\usepackage{fvextra}
\usepackage{hyperref}
\usepackage{longtable}
\usepackage{fontawesome5}
\usepackage{microtype}
\usepackage{booktabs}
\usepackage{pifont} 
\usepackage{multirow}
\usepackage{xspace}
\usepackage{color}
\usepackage{adjustbox}
\usepackage[edges]{forest}
\usepackage{amssymb}  
\usepackage{amsfonts}
\usepackage{tabularx}
\usepackage{tikz}
\usepackage{makecell}
\usepackage{caption}
\usepackage{subcaption}
\usepackage{amsmath}
\usepackage{iftex}
\ifPDFTeX
\usepackage[utf8]{inputenc}
\usepackage[T1]{fontenc}
\usepackage{CJKutf8}

\DeclareUnicodeCharacter{2018}{`}%
\DeclareUnicodeCharacter{2019}{'}%
\DeclareUnicodeCharacter{201C}{``}%
\DeclareUnicodeCharacter{201D}{''}%
\DeclareUnicodeCharacter{2013}{--}%
\DeclareUnicodeCharacter{2014}{---}%
\DeclareUnicodeCharacter{2011}{-}%
\DeclareUnicodeCharacter{2026}{\ldots}%
\DeclareUnicodeCharacter{2022}{\textbullet}%
\DeclareUnicodeCharacter{25CF}{\textbullet}%
\DeclareUnicodeCharacter{2192}{\ensuremath{\rightarrow}}%
\DeclareUnicodeCharacter{00B7}{\textperiodcentered}%
\DeclareUnicodeCharacter{00BB}{\guillemotright}%
\DeclareUnicodeCharacter{00D7}{\ensuremath{\times}}%
\DeclareUnicodeCharacter{00B0}{\textdegree}%
\DeclareUnicodeCharacter{00B1}{\ensuremath{\pm}}%
\DeclareUnicodeCharacter{00F7}{\ensuremath{\div}}%
\DeclareUnicodeCharacter{00BA}{\textordmasculine}%
\DeclareUnicodeCharacter{00E9}{\'e}%
\DeclareUnicodeCharacter{200C}{}%
\else
\usepackage{fontspec}
\newenvironment{CJK*}[2]{}{}

\fi

\usepackage{url}
\expandafter\def\expandafter\UrlBreaks\expandafter{\UrlBreaks\do\-}
\usepackage{nicefrac}
\usepackage{xcolor}
\usepackage[normalem]{ulem}
\usepackage[most]{tcolorbox}
\usepackage{colortbl}
\usepackage{tcolorbox}
\IfFileExists{bclogo.sty}{\usepackage[tikz]{bclogo}}{}
\usepackage{wrapfig}
\usepackage{float}
\usepackage{placeins}
\usepackage{enumitem}
\usepackage{ifthen}
\ifdefined\directlua
  \IfFileExists{emoji.sty}{\usepackage{emoji}}{}%
\fi
\ifdefined\emoji\else
  \newcommand{\emojipenguin}{%
    \raisebox{-0.15\height}{\includegraphics[height=1.0em]{figures/penguin2.pdf}}%
  }%
  \providecommand{\emoji}[1]{\ifthenelse{\equal{#1}{penguin}}{\emojipenguin}{}}%
\fi

\usepackage{listings}
\usepackage{xparse}
\ExplSyntaxOn

\NewDocumentCommand{\gradientcell}{m}{
    \fp_set:Nn \l_tmpa_fp {#1}
    \fp_compare:nTF {\l_tmpa_fp > 20} {
        \cellcolor{green!60!yellow!\fp_eval:n{(\l_tmpa_fp-20)*2}!white}#1
    }{
        \fp_compare:nTF {\l_tmpa_fp > 10} {
            \cellcolor{yellow!60!red!\fp_eval:n{(\l_tmpa_fp-10)*3}!white}#1
        }{
            \cellcolor{red!\fp_eval:n{\l_tmpa_fp*5}!white}#1
        }
    }
}
\ExplSyntaxOff

\definecolor{deepred}{RGB}{230,101,101}

\definecolor{mygrey}{RGB}{105,105,105}

\usetikzlibrary{arrows.meta,positioning,fit,backgrounds,calc}

\usepackage[scale=0.9]{tgheros}

\newcommand{\dataset}{EmiliaDuplex\xspace}
\newcommand{\model}{AmphionLive-1.0\xspace}

\newcommand{\pqa}{QA\xspace}

\newcommand{\pagent}{Agent\xspace}

\newcommand{\ptool}{ToolUse\xspace}

\ifPDFTeX
  \newcommand{\zh}[1]{\begin{CJK*}{UTF8}{gbsn}#1\end{CJK*}}
\else
  \newfontfamily\zhfont{FandolSong-Regular.otf}
  \newcommand{\zh}[1]{{\zhfont #1}}
\fi

\newcommand{\op}[1]{\texttt{\small #1}}
\newcommand{\state}[1]{\textsf{\small #1}}

\definecolor{jBlue}{HTML}{2B4C7E}
\definecolor{jBlueMid}{HTML}{4A6B9C}
\definecolor{jBlueSoft}{HTML}{DCE4EE}
\definecolor{jBlueTint}{HTML}{F3F6FA}
\definecolor{jTeal}{HTML}{2E6B62}
\definecolor{jTealSoft}{HTML}{E1ECEA}
\definecolor{jAmber}{HTML}{8F6226}
\definecolor{jAmberSoft}{HTML}{F5ECE0}
\definecolor{jCoral}{HTML}{943B3B}
\definecolor{jCoralSoft}{HTML}{F4E3E3}
\definecolor{jPlum}{HTML}{5B4970}
\definecolor{jPlumSoft}{HTML}{EAE6F0}
\definecolor{jSlate}{HTML}{475569}
\definecolor{jSlateSoft}{HTML}{E2E8F0}
\definecolor{jInk}{HTML}{1E293B}
\definecolor{jPaper}{HTML}{F8FAFC}

\definecolor{oursRow}{HTML}{EDF2F7}
\definecolor{tbdText}{HTML}{94A3B8}

\definecolor{jBrand}{HTML}{2B4C7E}
\definecolor{jMarkLight}{HTML}{C3D0E0}
\definecolor{jMarkDeep}{HTML}{4B3D63}
\definecolor{jBarGray}{HTML}{D4DAE2}
\definecolor{jGander}{HTML}{486591}

\newcommand{\oursrow}{\rowcolor{oursRow}}

\newtcolorbox{takeaway}[1][]{
  enhanced, breakable,
  colback=jBlueTint, colframe=jBlueTint,
  borderline west={2.2pt}{0pt}{jBlue},
  arc=2pt, boxrule=0pt,
  left=9pt, right=9pt, top=5pt, bottom=5pt,
  before skip=6pt, after skip=8pt,
  fontupper=\small, #1
}

\ifPDFTeX
  \IfFileExists{t1qtm.fd}{%
    \newcommand{\tikztimes}{\fontfamily{qtm}\selectfont}%
  }{%
    \newcommand{\tikztimes}{\fontfamily{ptm}\selectfont}%
  }
\else
  \IfFontExistsTF{Times New Roman}{%
    \newfontfamily\tikztimesfont{Times New Roman}%
  }{%
    \IfFontExistsTF{texgyretermes-regular.otf}{%
      \newfontfamily\tikztimesfont{texgyretermes}[%
        Extension=.otf,%
        UprightFont=*-regular,%
        BoldFont=*-bold,%
        ItalicFont=*-italic,%
        BoldItalicFont=*-bolditalic]%
    }{%
      \newfontfamily\tikztimesfont{TeX Gyre Termes}%
    }%
  }
  \newcommand{\tikztimes}{\tikztimesfont}
\fi

\tikzset{
  every picture/.append style={execute at begin picture={\tikztimes}},
  every node/.append style={execute at begin node={\tikztimes}},
  jnode/.style={rounded corners=2.5pt, draw=#1!85!black, fill=#1!6, line width=0.6pt,
                align=center, font=\small\tikztimes, inner sep=4pt},
  jnode/.default=jBlue,
  jarrow/.style={-{Stealth[length=2.2mm]}, line width=0.7pt, draw=jInk!75},
  jdash/.style={-{Stealth[length=2mm]}, line width=0.6pt, draw=jSlate, dashed},
  jlabel/.style={font=\scriptsize\tikztimes, text=jInk!80},
  jtag/.style={rounded corners=2pt, fill=#1, text=white, font=\scriptsize\bfseries\tikztimes,
               inner xsep=3pt, inner ysep=1.5pt},
  jtag/.default=jBlue,
}

\newtcolorbox{exchangebox}[1]{enhanced, colback=jPaper, colframe=jSlateSoft, colbacktitle=jSlateSoft,
  coltitle=jInk, fonttitle=\small\bfseries, boxrule=0.5pt, arc=2pt, left=5pt, right=5pt, top=3pt, bottom=3pt, title={#1}}
\newcommand{\xline}[3]{\par\noindent\hangindent=8.9em\hangafter=1%
  \makebox[2.9em][r]{\textcolor{jSlate}{\scriptsize #1\,s}}\hspace{0.5em}\makebox[5.5em][l]{#2}#3}
\newcommand{\xuser}{\textcolor{jBlue}{\textbf{User}}}
\newcommand{\xfront}{\textcolor{jTeal}{\textbf{Frontend}}}
\newcommand{\xback}{\textcolor{jPlum}{\textbf{Backend}}}
\newcommand{\xtool}{\textcolor{jAmber}{\textbf{Tool}}}
\newcommand{\xcall}[1]{\textcolor{jSlate}{\ttfamily\scriptsize #1}}
\newcommand{\xtyped}[1]{\textcolor{jInk}{\ttfamily\scriptsize #1}}
\newcommand{\xnote}[1]{\textcolor{jSlate}{\scriptsize\itshape #1}}  
\newcommand{\xcut}[1]{\textcolor{jSlate!55}{#1}}                    
\newcommand{\flexi}{FlexiSLM\xspace}
\newcommand{\stack}{AmphionLive\xspace}

\title{\stack: An Open-Source Full-Duplex Voice Interaction Agent}

\makeatletter
\renewcommand\AB@affilsepx{\protect\\ \protect\Affilfont}
\makeatother

\author[1,2]{Jiaqi~Li}
\author[1,2]{Yutong~Bian}
\author[1]{Yanglin~Zhang}
\author[2]{Zihao~Wang}
\author[1]{Wancheng~Niu}
\author[2]{Luoyuan~Zhang}
\author[1]{Junjie~Ma}
\author[2]{Yingda~Shen}
\author[2]{Yuxiang~Wang}
\author[1,2]{Zhizheng~Wu}
\affil[1]{Amphion Technology Co., Ltd.}
\affil[2]{The Chinese University of Hong Kong, Shenzhen}

\begin{document}

\maketitle

\begin{abstract}
We introduce \textbf{\stack}, an open-source full-duplex voice interaction agent, releasing the data, models, and a live agent harness.
Following the \emph{interaction model} paradigm, \stack pairs a fast, always-on spoken frontend with an asynchronous backend LLM agent, handling direct conversation and tool calls while letting users hear progress, interrupt, or steer ongoing tasks.
Our data and models handle interleaved speech and typed or pasted text, including code, exact identifiers, and mid-call corrections.
\textbf{\dataset} provides 55.8k generated hours of multilingual two-channel dialogue.
To our knowledge, it is the first public corpus for interaction models with asynchronous delegation.
Our \textbf{\model} suite (1.7B, 4B, and 9B) adapts public text LLMs via lightweight single-node LoRA training into a Thinker--Talker frontend that makes turn-taking and barge-in decisions every 80\,ms, letting speaking, tool calling, and listening run concurrently in real time.
Across Full-Duplex-Bench v1.0, v1.5, and v3, $\tau$-Voice, VoiceBench, and OpenAudioBench, \model-9B delivers low latency with natural turn-taking and leads evaluated open full-duplex models on tool use.
We open-source the dataset, models, and the \stack agent harness, which integrates directly into DeepSeek Harness, Pi, Claude Code, and Codex CLI. The release is at \url{https://github.com/AmphionTeam/AmphionLive}.
Live demo page is at: \url{https://amphionlive.github.io}.
\end{abstract}

\begingroup
\setlength{\intextsep}{2pt}\setlength{\abovecaptionskip}{3pt}
\vspace{-4pt}
\begin{figure}[H]
\centering
\includegraphics[width=\linewidth]{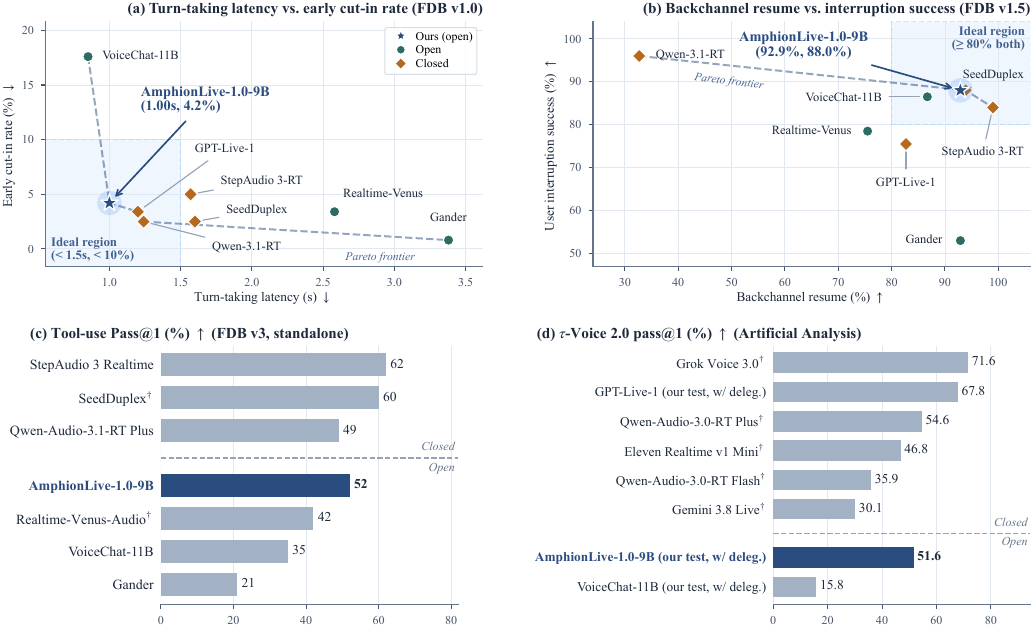}
\caption{\model-9B vs.\ reference full-duplex models. In~(d), \textit{our test, w/ deleg.}\ uses delegation tool with the shared DeepSeek V4.1 Flash backend. $^{\dagger}$: published result.}
\label{fig:teaser}
\end{figure}
\endgroup

\clearpage
\suppressfloats[t]
\section{Introduction}
\label{sec:intro}

\begin{table}[!b]
\centering
\begingroup
\definecolor{tbGreen}{HTML}{15803D}
\definecolor{tbGreenSoft}{HTML}{DCFCE7}
\definecolor{tbGreenRing}{HTML}{86EFAC}
\definecolor{tbNoGray}{HTML}{CBD5E1}
\definecolor{tbDashGray}{HTML}{94A3B8}
\definecolor{tbRowAlt}{HTML}{F8FAFC}
\definecolor{tbOursBg}{HTML}{EFF6FF}
\newcommand{\tbyesours}{%
  \tikz[baseline=-0.5ex]\node[circle, fill=tbGreen, inner sep=0pt, minimum size=8.2pt, text=white]{\tiny\ding{51}};%
}
\newcommand{\tbyes}{%
  \tikz[baseline=-0.5ex]\node[circle, fill=tbGreenSoft, draw=tbGreenRing, line width=0.45pt, inner sep=0pt, minimum size=8.2pt, text=tbGreen]{\tiny\ding{51}};%
}
\newcommand{\tbno}{\textcolor{tbNoGray}{\scriptsize\ding{55}}}
\newcommand{\tbns}{\textcolor{tbDashGray}{--}}
\newcommand{\tbarch}[1]{\textcolor{jSlate}{\scriptsize #1}}
\renewcommand{\arraystretch}{1.18}
\footnotesize
\setlength{\tabcolsep}{4.8pt}
\caption{Architecture, interactive capabilities, and full-stack open release across full-duplex speech and interaction systems. ``--'' denotes an undisclosed architecture or undocumented API capability.}
\label{tab:granularity}
\begin{adjustbox}{max width=0.94\linewidth}
\begin{tabular}{@{}ll@{\hspace{10pt}}ccc@{\hspace{12pt}}ccc@{}}
\toprule
 & & \multicolumn{3}{c}{\textbf{\textcolor{jSlate}{\scriptsize Interactive capabilities}}} & \multicolumn{3}{c}{\textbf{\textcolor{jBlue}{\scriptsize Full-stack open release}}} \\
\cmidrule(lr){3-5}\cmidrule(lr){6-8}
\textbf{System} & \textbf{Arch.\ \& resolution} & \makecell{\scriptsize\textbf{Speech +}\\\scriptsize\textbf{text}} & \makecell{\scriptsize\textbf{Async}\\\scriptsize\textbf{deleg.}} & \makecell{\scriptsize\textbf{Tool}\\\scriptsize\textbf{use}} & \makecell{\scriptsize\textbf{Open}\\\scriptsize\textbf{weights}} & \makecell{\scriptsize\textbf{Open}\\\scriptsize\textbf{data}} & \makecell{\scriptsize\textbf{Open}\\\scriptsize\textbf{harness}} \\
\midrule
\rowcolor{tbOursBg}
\textbf{\textcolor{jBlue}{\model (Ours)}} & \textbf{\textcolor{jBlue}{\scriptsize Parallel, 80\,ms}} & \tbyesours & \tbyesours & \tbyesours & \tbyesours & \tbyesours & \tbyesours \\
\midrule
\multicolumn{8}{@{}l}{\textcolor{jSlate}{\textit{Other open-weight systems}}} \\[1pt]
Gander & \tbarch{Chunk, 1\,s} & \tbyes & \tbyes & \tbyes & \tbyes & \tbno & \tbyes \\
\rowcolor{tbRowAlt}
Realtime-Venus-Audio & \tbarch{Chunk, 1\,s} & \tbyes & \tbyes & \tbyes & \tbyes & \tbno & \tbno \\
MiniCPM-o~4.5 & \tbarch{Chunk, 1\,s} & \tbyes & \tbno & \tbno & \tbyes & \tbno & \tbno \\
\rowcolor{tbRowAlt}
VoiceChat-11B & \tbarch{Parallel, 80\,ms} & \tbno & \tbno & \tbyes & \tbyes & \tbno & \tbno \\
Fun-Audio-Chat-8B & \tbarch{Turn-based, VAD} & \tbno & \tbno & \tbyes & \tbyes & \tbno & \tbno \\
\rowcolor{tbRowAlt}
PersonaPlex-7B & \tbarch{Parallel, 80\,ms} & \tbno & \tbno & \tbno & \tbyes & \tbno & \tbno \\
Freeze-Omni & \tbarch{Parallel, 160\,ms VAD} & \tbno & \tbno & \tbno & \tbyes & \tbno & \tbno \\
\rowcolor{tbRowAlt}
Moshi & \tbarch{Parallel, 80\,ms} & \tbno & \tbno & \tbno & \tbyes & \tbno & \tbno \\
\midrule
\multicolumn{8}{@{}l}{\textcolor{jSlate}{\textit{Closed realtime APIs}}} \\[1pt]
GPT-Live-1 & \tbns & \tbyes & \tbyes & \tbyes & \tbno & \tbno & \tbno \\
\rowcolor{tbRowAlt}
Qwen-Audio-3.1-RT Plus & \tbns & \tbyes & \tbyes & \tbyes & \tbno & \tbno & \tbno \\
StepAudio~3 Realtime & \tbns & \tbyes & \tbyes & \tbyes & \tbno & \tbno & \tbno \\
\rowcolor{tbRowAlt}
SeedDuplex 3.0 & \tbns & \tbns & \tbns & \tbyes & \tbno & \tbno & \tbno \\
\bottomrule
\end{tabular}
\end{adjustbox}
\endgroup
\end{table}

Complex tasks---whether multi-step reasoning, deep research, or editing a codebase---inherently take seconds or minutes
to complete, leaving a traditional single-model assistant unable to stay responsive while it works. Emerging
\emph{personal agent} and super-agent architectures~\citep{deepseek2026superagent} address this tension by separating a
user-facing main agent from background sub-agents that execute harder, longer-running work asynchronously.
\emph{Interaction models}~\citep{thinkingmachines2026interactionmodels,gander2026,venus2026,openai_gpt_live_system_card_2026},
pioneered by \citet{thinkingmachines2026interactionmodels}, bring natural real-time interactivity to that frontend: a
fast, always-on spoken model listens while speaking, handles direct conversation immediately, delegates heavier work to
a backend LLM agent, and lets the user hear progress, interrupt, or steer ongoing tasks at any time. In practical
coding and technical workflows, users also rarely communicate by voice alone---they routinely interleave continuous
speech with typed or pasted text, such as pasting code snippets, entering exact identifiers, or correcting misheard
terms mid-conversation.

Building a practical voice interaction agent requires uniting four capabilities that existing systems typically optimize
separately (Table~\ref{tab:granularity}):
\begin{enumerate}[label=(\arabic*),leftmargin=*,nosep]
\item \emph{Low latency with natural turn-taking.} On Full-Duplex-Bench~v1.0 (Figure~\ref{fig:teaser}(a); Table~\ref{tab:fdb10}), \model-9B uses an 80\,ms decision clock,
replies in 1.00\,s, and cuts in early on 4.2\% of turns. Moshi (0.44\,s), PersonaPlex-7B (0.68\,s), and VoiceChat-11B
(0.85\,s) reply sooner and cut in early on 84.9\%, 17.6\%, and 17.6\% of turns, respectively.
On Full-Duplex-Bench~v1.5 (Figure~\ref{fig:teaser}(b); Table~\ref{tab:fdb15}), \model-9B continues through 92.9\% of user backchannels, compared with 25.5\% for
Fun-Audio-Chat-8B and 32.7\% for Qwen-Audio-3.1-RT Plus.
\item \emph{Interleaved speech and text workflows:} beyond speech-only voice interfaces, our data and models natively
handle incoming speech interleaved with typed or pasted text for code snippets, exact identifiers, and mid-conversation
corrections.
\item \emph{Preserved LLM intelligence for tool use and asynchronous delegation:} by adapting public text LLMs directly
via lightweight LoRA rather than training speech-only backbones from scratch, \model retains its text backbone's
knowledge (validated in experiment Table~\ref{tab:text-ability}) while executing standalone tools and delegating
long-running work asynchronously to backend agents.
\item \emph{A reproducible open-source stack:} beyond model weights alone, we release the multilingual delegation
dataset, model suite, and an in-session voice agent harness for existing coding agents.
\end{enumerate}

We review related work in Section~\ref{sec:related}.
We present \stack, an open-source full-duplex voice interaction agent spanning data, models,
and an in-session coding-agent harness:
\begin{itemize}[leftmargin=*,itemsep=2pt]
  \item \textbf{\dataset: Open multilingual delegation and interleaved interaction corpus}
  (Section~\ref{sec:pipeline}). The corpus contains 55.8k generated hours of synthetic two-channel dialogue. The delegation data includes both user and assistant speech in
  ten languages. To our knowledge it is the first public corpus of the \textit{Interaction Model}~\citep{thinkingmachines2026interactionmodels} paradigm.
  \item \textbf{\model: Low-latency full-duplex models adapted from public text LLMs}
  (Section~\ref{sec:model}). A suite of 1.7B, 4B, and 9B Thinker--Talker frontends built on an
  80\,ms parallel architecture and adapted directly from off-the-shelf text LLMs via lightweight LoRA training. Our
  design introduces full-duplex speech behavior without disrupting the base LLM's textual knowledge and tool-calling
  abilities (Table~\ref{tab:text-ability}) through three ideas:
  (1)~\emph{gradual adaptation}---introducing speech across three lightweight stages (projector alignment, ASR, and
  duplex adaptation);
  (2)~\emph{always-on barge-in listening}---a dedicated yield decision head conditioned on both the LLM hidden state and
  direct incoming audio monitors every 80\,ms frame so users can interrupt reliably at any moment without yielding to
  brief backchannels; and
  (3)~\emph{decoupled streaming speech synthesis}---pairing the Thinker with a separately fine-tuned streaming TTS talker
  (Dots TTS, fine-tuned on studio recordings of a voice actress and kept frozen during duplex training) so speaking,
  tool calling, and listening proceed concurrently (Figure~\ref{fig:nonblocking}) without joint talker--Thinker training.
  \item \textbf{\stack Harness: In-session voice integration for existing coding agents} (Section~\ref{sec:harness}). A
  shared voice orchestrator and thin host plugins that bring full-duplex voice directly into DeepSeek Harness (DSH), Pi,
  Codex CLI, and Claude Code without replacing native tools, repository context, or permission workflows, paired with
  immediate barge-in audio flushing and a unified web interface.
\end{itemize}

\section{Model Architecture}
\label{sec:model}

\begin{figure}[t]
\centering
\includegraphics[width=\linewidth]{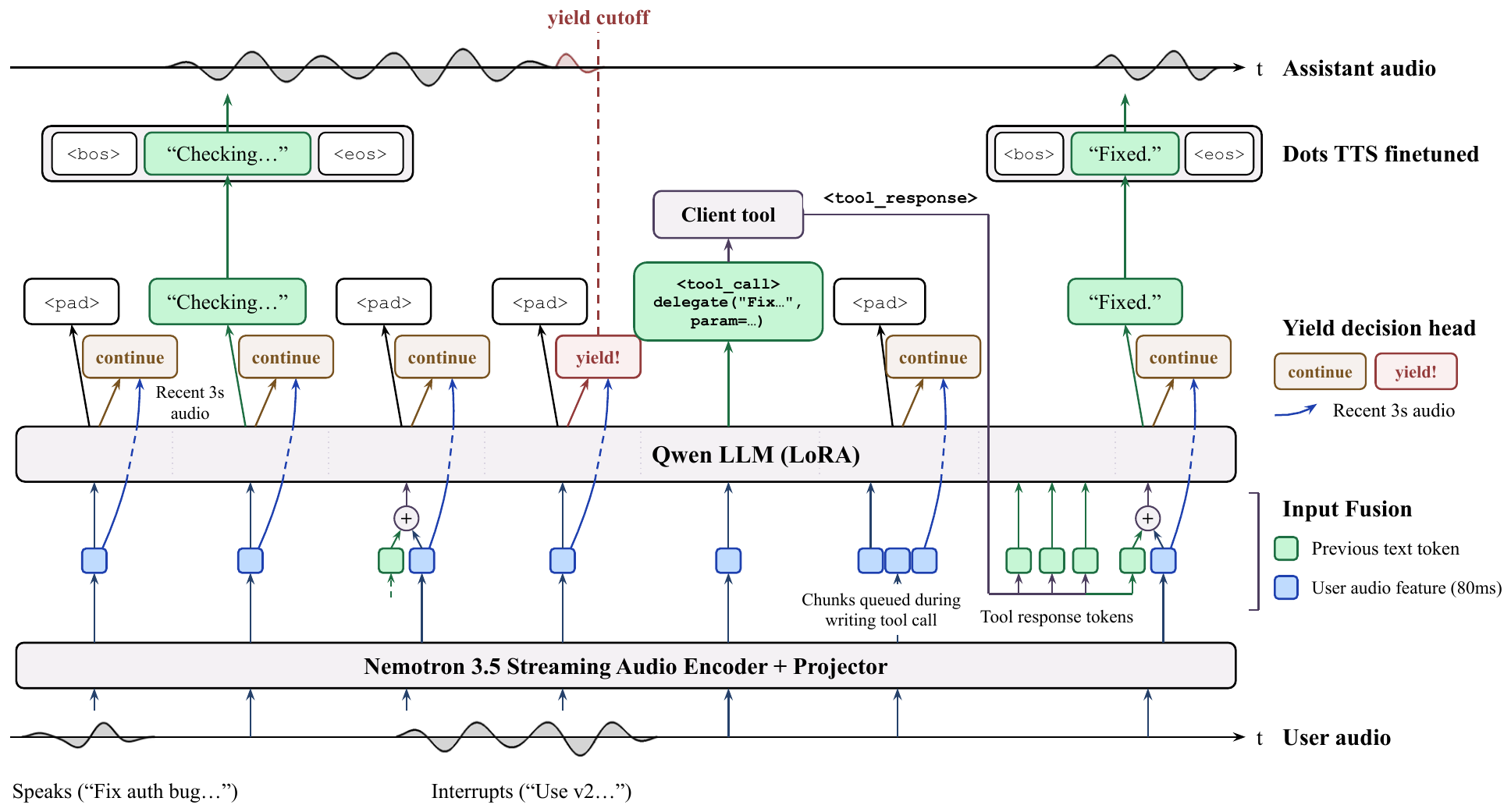}
\caption{Architecture of \model.}
\label{fig:architecture}
\end{figure}

\model adapts a pretrained text language model into a full-duplex spoken frontend without large-scale audio pretraining
or an already-duplex backbone (Figure~\ref{fig:architecture}). Following the 3-stage training paradigm of
\flexi~\citep{flexislm2026} while replacing its offline encoder and talker with streaming modules, \model operates on an
80\,ms (12.5\,Hz) parallel clock: on every 80\,ms frame, the model consumes one frame of incoming user audio and makes a
listen, speak, tool-call, or yield decision. Below we first describe the modules, duplex state transitions, and core
design principles of the architecture (Section~\ref{sec:modules}), and then detail our three-stage training recipe and
deployment latency breakdown (Section~\ref{sec:recipe}).

\subsection{Modules}
\label{sec:modules}

\paragraph{Streaming Audio Encoder and Projector.}
User speech is encoded by a frozen cache-aware streaming FastConformer (Nemotron~3.5 ASR streaming, multilingual, 0.6B
parameters~\citep{nemotronasr2026}) configured with one-frame right context ($[56, 1]$), so each 80\,ms frame observes at
most 80\,ms of future audio. A trainable two-layer MLP projector maps each encoder frame directly into the Thinker's
embedding space. Unlike 1\,s-chunked duplex models (MiniCPM-o~4.5, Gander, Realtime-Venus), whose turn and barge-in
decisions are quantized to one-second boundaries, encoding at 12.5\,Hz allows turn-start and yield decisions on any
80\,ms frame (Table~\ref{tab:granularity}).

\paragraph{Thinker Backbone and Chat Template.}
\model-9B is initialized from MiMo-V2.6-Distill-Qwen-9B~\citep{mimov26qwen9b2026}, while \model-1.7B and \model-4B start from Qwen3-1.7B and
Qwen3-4B~\citep{yang2025qwen3} (plus Qwen3-0.6B for lower-bound scaling), each extended with audio placeholder tokens and
adapted via rank-64 LoRA. On each 80\,ms frame, the Thinker emits either a padding token (\op{PAD}) while listening or
waiting, a reply text token, or a standard \op{<tool\_call>} / \op{<tool\_response>} message following the base model's
chat template. Typed or pasted user text and client tool responses enter directly as consecutive text tokens on the
input side alongside continuous audio. When attached to a backend agent through the \stack harness, \op{delegate} is
exposed as a standard tool; without a backend, the Thinker invokes session-declared tools directly as a standalone voice
agent.

\paragraph{Decoupled Streaming Talker.}
For speech synthesis, \model pairs the Thinker with Dots TTS~\citep{dotstts2026}, a 2.2B-parameter streaming TTS
talker generating one 160\,ms speech patch every two Thinker frames. We fine-tune Dots TTS separately on studio
recordings of a voice actress, keep it frozen during duplex training, and drive it purely from the Thinker's text
stream. In preliminary experiments, we also explored end-to-end Talker training and supplying Thinker hidden states to the talker, but found that the
talker largely ignored them, motivating our decoupled Talker design.

\begin{figure}[t]
\centering
\begin{subfigure}{\linewidth}
  \centering
  \begin{adjustbox}{max width=0.78\linewidth}
  \definecolor{figModFill}{HTML}{F4F1F4}
\begin{tikzpicture}[x=1cm, y=1cm, font=\scriptsize\tikztimes,
  st/.style={rounded corners=2.5pt, draw=black, fill=figModFill, line width=0.65pt,
             minimum width=1.9cm, minimum height=0.58cm, inner sep=3pt,
             align=center, text=black, font=\scriptsize\bfseries\tikztimes},
  tr/.style={-{Stealth[length=1.8mm]}, draw=jInk!80, line width=0.65pt},
  elbl/.style={font=\scriptsize\tikztimes, text=jInk, align=center}]

\node[st] (L) at (0.0,  0.0) {Listening};
\node[st] (W) at (5.3,  0.0) {Writing};
\node[st] (S) at (10.8, 0.0) {Speaking};

\draw[tr] ($(L.north west)!0.26!(L.north east)$)
  .. controls (-0.60, 1.08) and (0.60, 1.08) ..
  ($(L.north west)!0.74!(L.north east)$);
\node[elbl, anchor=south] at (0.0, 0.88) {Thinker emits \texttt{<pad>}};

\draw[tr] ($(W.north west)!0.26!(W.north east)$)
  .. controls (4.70, 1.08) and (5.90, 1.08) ..
  ($(W.north west)!0.74!(W.north east)$);
\node[elbl, anchor=south] at (5.3, 0.88) {Emit \texttt{<tool\_call>}\\[-1pt]\& queue incoming packets};

\draw[tr] ($(L.east)+(0, 0.13)$) -- ($(W.west)+(0, 0.13)$)
  node[midway, above=3pt, elbl] {Emit text};

\draw[tr] ($(W.west)+(0, -0.13)$) -- ($(L.east)+(0, -0.13)$)
  node[midway, below=3pt, elbl] {When tool call\\[-1pt]writing finishes};

\draw[tr] (W.east) -- (S.west)
  node[midway, above=3pt, elbl] {Automatically\\[-1pt](except tool call)};

\draw[tr] (S.south)
  .. controls (9.8, -1.65) and (1.0, -1.65) ..
  (L.south);
\node[elbl, anchor=north] at (5.4, -1.36) {%
  Yield fires (when user interrupts)\\[1pt]%
  or finish speaking};
\end{tikzpicture}
  \end{adjustbox}
  \caption{Duplex state transitions.}
  \label{fig:nonblocking-states}
\end{subfigure}
\par\medskip
\begin{subfigure}{\linewidth}
  \centering
  \begin{adjustbox}{max width=\linewidth}
  \begin{tikzpicture}[x=1cm, y=1cm, font=\scriptsize\tikztimes,
  seg/.style={rounded corners=2pt, draw=#1!80!black, fill=#1!8, line width=0.55pt, minimum height=0.56cm,
              inner sep=2pt, align=flush center, text=jInk, font=\scriptsize\tikztimes},
  idle/.style={rounded corners=2pt, draw=jSlate!45, fill=white, densely dashed, line width=0.45pt, minimum height=0.56cm,
               inner sep=2pt, align=flush center, text=jSlate, font=\scriptsize\tikztimes\itshape},
  lane/.style={anchor=east, align=right, text=jInk, font=\scriptsize\tikztimes\bfseries},
  bound/.style={densely dashed, draw=jSlate!55, line width=0.45pt},
  tlbl/.style={font=\scriptsize\tikztimes, text=jSlate, align=center, anchor=north},
  stlbl/.style={font=\scriptsize\tikztimes\bfseries, text=#1!85!black, align=center}]

\providecommand{\seg}{}\renewcommand{\seg}[5]{\node[#1, text width=#3cm-#2cm-4pt, anchor=west] at (#2, #4) {#5};}

\node[lane] at (-0.15, 4.40) {Yield decision\\[-1pt]{\tiny\mdseries head}};
\node[lane] at (-0.15, 3.50) {Assistant voice\\[-1pt]{\tiny\mdseries talker}};
\node[lane] at (-0.15, 2.60) {Assistant text\\[-1pt]{\tiny\mdseries Thinker}};
\node[lane] at (-0.15, 1.70) {User};
\node[lane] at (-0.15, 0.80) {Input fusion};

\foreach \x in {3.0, 6.7, 10.0, 11.4} {\draw[bound] (\x, 0.30) -- (\x, 4.82);}
\foreach \x/\t in {3.0/turn end, 6.7/writing ends, 10.0/user cuts in} {\node[tlbl] at (\x, 0.22) {\t};}

\node[stlbl=jTeal]  at (1.50,  5.02) {Listening};
\node[stlbl=jBlue]  at (4.85,  5.02) {Writing + Speaking};
\node[stlbl=jAmber] at (9.05,  5.02) {Speaking};
\node[stlbl=jCoral] at (11.40, 5.02) {yield};
\node[stlbl=jTeal]  at (12.65, 5.02) {Listening};

\seg{idle}{0.05}{2.95}{4.40}{off}
\seg{seg=jAmber}{3.05}{6.65}{4.40}{audio window + $h_{\text{null}}$}
\seg{seg=jAmber}{6.75}{11.35}{4.40}{audio window + Thinker $h_t$}
\seg{idle}{11.45}{13.60}{4.40}{off}

\seg{idle}{0.05}{3.25}{3.50}{silent}
\seg{seg=jBlue}{3.35}{11.35}{3.50}{``Sure! I'm on it, I'll build the list now and tell you when it's ready \ldots''}
\seg{idle}{11.45}{13.60}{3.50}{silent}

\seg{idle}{0.05}{2.95}{2.60}{{\ttfamily PAD}}
\seg{seg=jBlue}{3.05}{6.65}{2.60}{Sure! I'm on it, \ldots}
\seg{idle}{6.75}{11.35}{2.60}{{\ttfamily PAD}}
\seg{idle}{11.45}{13.60}{2.60}{{\ttfamily PAD}, then reply}

\seg{seg=jTeal}{0.05}{2.95}{1.70}{``Hey, can you build me a to-do list?''}
\seg{idle}{3.05}{9.95}{1.70}{silent}
\seg{seg=jCoral}{10.05}{13.60}{1.70}{interruption: ``Wait, make it dark''}

\seg{seg=jTeal}{0.05}{2.95}{0.80}{projected user audio}
\seg{seg=jSlate}{3.05}{6.65}{0.80}{own previous token + user audio}
\seg{seg=jTeal}{6.75}{11.35}{0.80}{projected user audio}
\seg{seg=jTeal}{11.45}{13.60}{0.80}{projected user audio}

\draw[-{Stealth[length=1.5mm]}, draw=jInk!75, line width=0.6pt] (0.0, 0.32) -- (13.75, 0.32)
  node[right, font=\tiny\tikztimes\itshape, text=jSlate] {$t$ (80\,ms frames)};
\end{tikzpicture}
  \end{adjustbox}
  \caption{Concurrent timeline across \state{Listening}, \state{Writing} + \state{Speaking}, \state{Speaking}, and user interruption.}
  \label{fig:nonblocking-timeline}
\end{subfigure}
\caption{Duplex state transitions and concurrent execution in \model.}
\label{fig:nonblocking}
\end{figure}
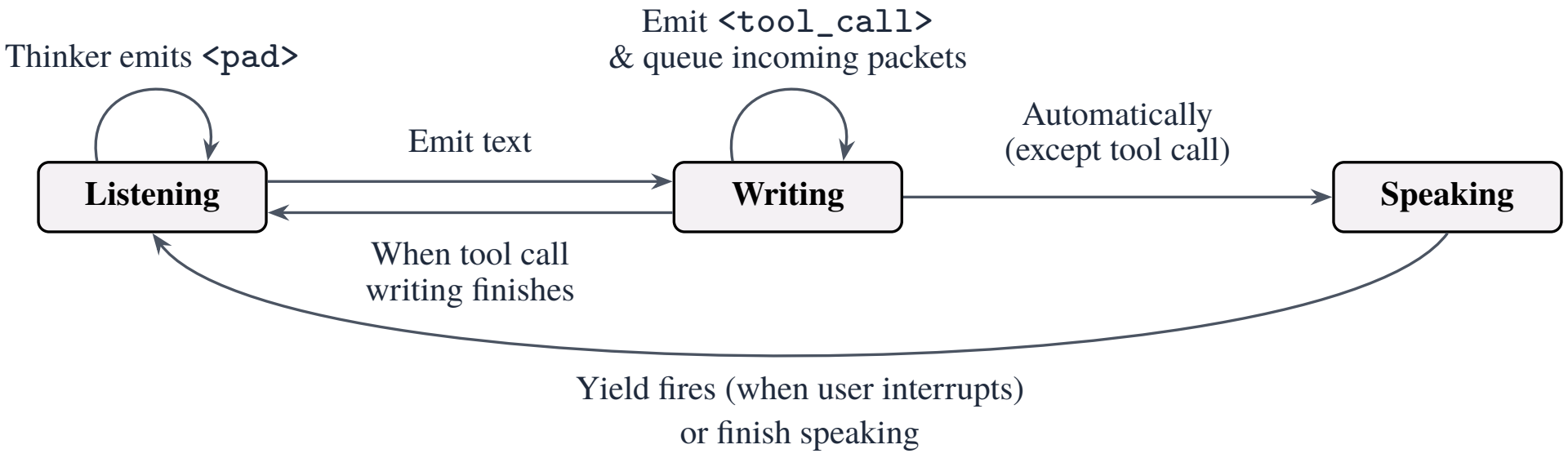

\paragraph{Duplex State Transition: Input Fusion and Yield Decision Head.}
\model coordinates full-duplex interaction through three states---\state{Listening}, \state{Writing}, and
\state{Speaking}---as illustrated in Figure~\ref{fig:nonblocking}(a) and traced frame-by-frame in
Figure~\ref{fig:nonblocking}(b). While \state{Listening}, the Thinker emits \op{PAD} tokens, the talker is silent, and
the yield decision head stays off. Once the Thinker emits a text token, the system enters \state{Writing} and streams
tokens to the decoupled talker; after a brief talker start-up delay, audio playback begins and \state{Speaking}
co-occurs with \state{Writing} (\state{Writing} + \state{Speaking} in Figure~\ref{fig:nonblocking}(b)). Because the
Thinker decodes at 12.5\,tokens/s---at least $3\times$ faster than natural speech at $\sim$2.7\,words/s---it finishes
writing well before playback ends and automatically transitions into the speaking-only \state{Speaking} state\footnote{Across our held-out validation set,
98.7\% of user interruptions therefore occur during post-writing \state{Speaking} (\op{PAD}) frames and only 1.3\% during active
\state{Writing} frames.},
emitting \op{PAD} while the talker finishes the utterance. If the Thinker emits a \op{<tool\_call>}, it stays in
\state{Writing} until tool-call writing finishes and then returns to \state{Listening} (while any spoken acknowledgment
already queued on the talker continues playing). This is because the \op{<tool\_call>}
region is not spoken, and decoupling its writing from the 12.5\,tokens/s clock allows it to be issued much faster.
From active playback (either \state{Writing} + \state{Speaking} or \state{Speaking}), the system returns to
\state{Listening} when the assistant finishes speaking or whenever the yield decision head fires on a user interruption,
which immediately flushes the talker buffer. Two state-aware modules govern this loop:
\begin{itemize}[leftmargin=*,itemsep=2pt]
  \item \textbf{Input fusion.} Our goal at duplex initialization is to keep the Thinker as close as possible to its
  pretrained text-LLM behavior: when the user is speaking (during \state{Listening} and post-writing \state{Speaking}),
  the Thinker listens cleanly to the user audio stream, whereas when generating text (during \state{Writing}), it feeds
  primarily on its own previous text token so language generation is minimally disrupted. Concretely, the Thinker
  consumes one fused input embedding $x_t \in \mathbb{R}^H$ per 80\,ms frame built from a state-dependent base embedding
  $c_t$: whenever the preceding token is \op{PAD}, $c_t = u_t$; during \state{Writing} (including while the talker
  speaks concurrently), $c_t$ is the embedding of the previous assistant text token; and on the single frame immediately
  following a yield, $c_t$ is a learned yield embedding. We combine this base embedding with two learned scalar
  pathways---a \emph{user input gate during text writing} ($\alpha_u$) and a \emph{dual-channel context gate}
  ($\alpha_r$):
  \begin{equation}
  x_t = c_t + \alpha_u\, m_t\, u_t + \alpha_r\, W_{\mathrm{up}}\,\mathrm{LN}(w_t),
  \label{eq:fusion}
  \end{equation}
  where $m_t = 1$ only on \state{Writing} frames (injecting current user audio $u_t$ when $c_t$ is text), and $w_t$
  summarizes the last 2.96\,s (37 frames) of both channels via a lightweight 2-layer causal transformer projected back
  to width $H$ by $W_{\mathrm{up}}$---designed to preserve short-term turn-taking memory and help the model decide
  whether to speak or yield the floor (training dynamics in Appendix~\ref{app:gatecurves}).
  \item \textbf{Yield decision head.} Active throughout \state{Writing} (co-occurring with playback) and
  \state{Speaking}, and off during \state{Listening}, a dedicated 57.8M-parameter, 4-layer causal transformer decides on
  every 80\,ms frame whether to yield. It uses windowed attention over the last 37 frames, or 2.96\,s, of frozen user
  audio encoder features, concatenated with the Thinker's last-layer hidden state $h_t$ and reduced by an MLP into a
  yield residual added to the Thinker's control-head logit. The assistant yields whenever its sigmoid
  exceeds a threshold, configured to 0.005 at inference time. Conditioning on both $h_t$ and direct encoder audio lets
  conversational context separate brief listener backchannels from true interruptions during post-writing
  \state{Speaking}. During active \state{Writing} spans, however, $h_t$ is dominated by autoregressive text generation
  and can suppress early barge-in logits even while the talker is already speaking. We therefore train the head with
  random hidden-state dropout, replacing $h_t$ with a learned null vector $h_{\text{null}}$ independently on each frame
  with probability 0.3 and across whole text-writing spans with probability 0.5. Based on the controlled ablation
  (Table~\ref{tab:yield-null}), inference uses
  $h_{\text{null}}$ during \state{Writing} and $h_t$ during \state{Speaking}, enabling reliable early barge-ins without
  text-generation interference.
\end{itemize}

\paragraph{Key Design Principles.}
\label{sec:design-principles}
Together, the modules above operationalize the three principles from Section~\ref{sec:intro} while preserving the base
LLM's textual capability. First, \emph{gradual, non-disruptive adaptation from public text LLMs} stages speech
introduction across projector alignment, ASR LoRA, and duplex LoRA (Section~\ref{sec:recipe}), paired with the
state-dependent input fusion above so that user-listening frames carry projected speech while text-writing frames stay
anchored to the Thinker's own text tokens.
Second, \emph{always-on barge-in listening} uses the state-conditioned yield decision head above to separate
backchannels from real interruptions across both \state{Writing} and \state{Speaking}. Third, \emph{decoupled
streaming speech synthesis} keeps the fine-tuned Dots TTS talker frozen during duplex training and driven purely by the
Thinker's text stream.

\subsection{Training and Deployment}
\label{sec:recipe}

A core goal of \model is low training resource requirements and reproducibility: rather than starting from a heavily
speech-pretrained or already-duplex backbone, we initialize from a public text LLM and introduce full-duplex and
delegation capability through three lightweight fine-tuning stages. All model sizes
(\model-1.7B, -4B, and -9B, plus our 0.6B variant) share the same recipe and filtered training roster. We expect this recipe can quickly adapt any new open-source LLM, such as Qwen-4, into an interaction model.

\paragraph{Stage 1: Audio projector alignment.}
We first fit the two-layer MLP audio projector against the frozen streaming FastConformer encoder and frozen text LLM
so that 80\,ms speech frames map into the language model's embedding space (3,000 updates on multilingual ASR).

\paragraph{Stage 2: ASR LoRA.}
Keeping the speech encoder frozen, we train a rank-64 LoRA on the Thinker for English and Chinese speech recognition.
The data includes in-house ASR data, LibriTTS~\citep{zen2019libritts}, Multilingual LibriSpeech~\citep{pratap2020mls},
and FLEURS~\citep{conneau2023fleurs}. The smaller Thinkers run a shorter version of this stage.

\paragraph{Stage 3: Duplex LoRA.}
Duplex fine-tuning starts directly from the Stage~2 ASR checkpoint and attaches the user-channel fusion and yield
decision head. In our release runs, we initialize the fusion gates ($\alpha_u$, $\alpha_r$) and yield residual to zero,
though non-zero initialization yielded similar results in preliminary experiments.
We train the rank-64 Thinker LoRA (peak learning rate $2\times10^{-5}$, cosine decay to $2\times10^{-6}$ over a
16k-step horizon) together with the fusion module and yield decision head (peak LR $10^{-4}$), using a global batch size
of 64 sessions per step on 8$\times$A100-80GB GPUs while keeping the streaming talker frozen and decoupled.
The duplex loss combines Thinker text cross-entropy (with \op{PAD} frames down-weighted to 0.05) and binary
cross-entropy for the yield decision head on speaking frames. Our training draws from our released \dataset dataset, detailed in the next
section.

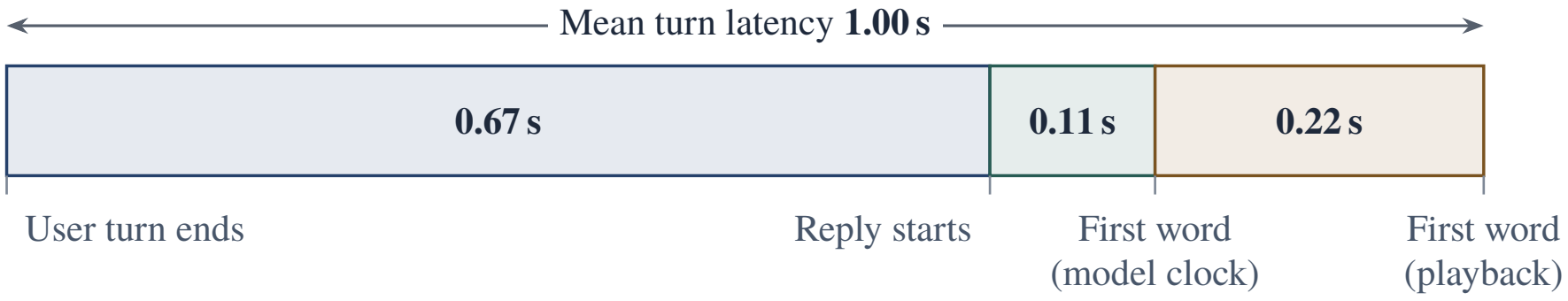
\begin{figure}[t]
\centering
\begin{adjustbox}{max width=\linewidth}
\begin{tikzpicture}[x=11cm, y=1cm, font=\scriptsize\tikztimes]
\def\replyStart{0.667759}
\def\modelWord{0.779914}
\def\playbackWord{1.003103}
\def\barHeight{0.82}

\filldraw[fill=jBlue!12, draw=jBlue!85!black, line width=0.65pt]
  (0, 0) rectangle (\replyStart, \barHeight)
  node[midway, text=jInk] {\textbf{0.67\,s}};
\filldraw[fill=jTeal!12, draw=jTeal!85!black, line width=0.65pt]
  (\replyStart, 0) rectangle (\modelWord, \barHeight)
  node[midway, text=jInk] {\textbf{0.11\,s}};
\filldraw[fill=jAmber!12, draw=jAmber!85!black, line width=0.65pt]
  (\modelWord, 0) rectangle (\playbackWord, \barHeight)
  node[midway, text=jInk] {\textbf{0.22\,s}};

\draw[{Stealth[length=1.6mm]}-{Stealth[length=1.6mm]}, draw=jInk!75, line width=0.6pt]
  (0, \barHeight + 0.30) -- (\playbackWord, \barHeight + 0.30)
  node[midway, fill=white, inner sep=2.5pt, text=jInk] {Mean turn latency \textbf{1.00\,s}};

\foreach \milestone in {0, \replyStart, \modelWord, \playbackWord} {
  \draw[draw=jSlate!70, line width=0.5pt] (\milestone, 0) -- (\milestone, -0.14);
}
\node[anchor=north west, text=jSlate] at (0, -0.16) {User turn ends};
\node[anchor=north east, text=jSlate] at (\replyStart, -0.16) {Reply starts};
\node[anchor=north, align=center, text=jSlate] at (\modelWord, -0.16) {First word\\(model clock)};
\node[anchor=north, align=center, text=jSlate] at (\playbackWord, -0.16) {First word\\(playback)};
\end{tikzpicture}
\end{adjustbox}
\caption{Mean reply-latency breakdown for the 116 timely takes by the released \model-9B on CANDOR (Table~\ref{tab:fdb10}).}
\label{fig:latency-budget}
\end{figure}

\paragraph{Deployment and Latency Breakdown.}
\label{sec:latency}
In live deployment (one call per A100), \model-9B streams Thinker text tokens directly into the decoupled Dots TTS
talker while the yield decision head monitors every 80\,ms frame. On the 116 timely takes used for the CANDOR
latency in Table~\ref{tab:fdb10}, the mean time from user turn end to the first recognized word in client playback
is 1.00\,s. Figure~\ref{fig:latency-budget} breaks this down into 0.67\,s from turn end to the model's reply-start
event, 0.11\,s from reply start to the first word on the model clock, and a 0.22\,s offset to the same word in playback.

\section{The \dataset Dataset}
\label{sec:pipeline}
\label{sec:design}
\label{sec:interaction}
\label{sec:taxonomy}

Training \model models requires fine-grained conversational timing and
asynchronous delegation supervision that turn-based corpora do not provide. \dataset\footnote{Released at \url{https://huggingface.co/datasets/AmphionLive/EmiliaDuplex} under Apache 2.0 License.}\footnote{\dataset demo page is at \url{https://emiliaduplex.github.io/}} teaches the three core skills of
an interaction model---\textbf{full-duplex turn-taking}, \textbf{delegation}, and \textbf{tool use}---through two
families of sessions:
\begin{itemize}[leftmargin=*,itemsep=1pt,topsep=2pt]
  \item \textbf{Delegation and tool use data} (1.44M sessions): curated from real text sources (WildChat, OpenCodeInstruct, GSM8k, etc.) in three stages: (1)~randomly assign the interactions involved in each session (language choice, user follow-up, text paste in-between speech, etc.); (2)~DeepSeek V4.1 Flash~\citep{xu2026deepseek} writes the spoken dialogue, tool/delegation decisions, midway backend progress reports, and user hesitation positions; and (3)~use TTS to synthesize and then insert duplex behaviors (interruptions, pauses, backchannels). Only the second stage involves an LLM.
  \item \textbf{Multi-turn spoken QA data} (981k sessions): expanded from FlexiSLM-Data~\citep{flexislm2026} into multi-turn, with duplex behaviors including user interruptions, backchannels, and pauses.
\end{itemize}

\paragraph{Supervision design.}
\dataset provides explicit frame-level supervision across four axes that turn-based corpora omit:
(1)~\emph{Conversational timing:} turn-start labels sit 0.72\,s after user speech ends, user turns include mid-turn
hesitation pauses that the model must wait through, inserted interruptions place yield labels 13 frames (1.04\,s) after
voiced onset, and listener backchannels and bystander speech appear in dedicated negative partitions
(Sections~\ref{sec:recipe} and~\ref{sec:stats}).
(2)~\emph{Asynchronous delegation:} delegation turns pair a brief spoken acknowledgment with a \op{delegate} call while
backend progress updates and final results arrive on the same clock, allowing the user to interrupt, check status, or
steer ongoing work (Section~\ref{sec:agent}, Figure~\ref{fig:extool}).
(3)~\emph{Interleaved speech and text:} typed references, pasted code or passages, and image placeholders arrive before,
during, or after spoken utterances so the frontend learns to ground voice requests in non-speech context.
(4)~\emph{General tool use and text grounding:} sessions draw prompts from real text corpora (WildChat,
OpenCodeInstruct, GSM8k, FlexiSLM-Data) and tool schemas from real function-calling datasets and MCP servers in the base
model's native format.

\begin{figure}[t]
\centering
\begin{adjustbox}{max width=\linewidth}
\providecommand{\tlseg}[5]{%
  \draw[rounded corners=1.8pt, draw=#1!85!black, fill=#1!8, line width=0.55pt] (#2,#4-0.25) rectangle (#3,#4+0.25);
  \node[font=\scriptsize\tikztimes, text=jInk] at ({(#2+#3)/2},#4) {#5};}
\begin{tikzpicture}[x=0.85cm, y=0.88cm, font=\footnotesize\tikztimes,
  vmark/.style={draw=jCoral!85!black, line width=0.6pt, densely dashed},
  call/.style={-{Stealth[length=1.7mm]}, line width=0.65pt, draw=jTeal!90!black},
  report/.style={-{Stealth[length=1.7mm]}, line width=0.65pt, draw=jPlum!90!black, densely dashed},
  lane/.style={anchor=east, align=right, font=\footnotesize\tikztimes\bfseries, text=jInk},
  rule/.style={jSlate!35, line width=0.4pt}]

\begin{scope}[x=1cm]
  \draw[fill=jBlue!10, draw=jBlue!85!black, rounded corners=1pt] (0.55, 3.45) rectangle (0.85, 3.65);
  \node[font=\footnotesize\tikztimes, text=jInk, anchor=west, inner sep=1pt] at (0.93, 3.55) {User};
  \draw[fill=jTeal!10, draw=jTeal!85!black, rounded corners=1pt] (2.25, 3.45) rectangle (2.55, 3.65);
  \node[font=\footnotesize\tikztimes, text=jInk, anchor=west, inner sep=1pt] at (2.63, 3.55) {Voice front end / Assistant};
  \draw[fill=jPlum!8, draw=jPlum!85!black, rounded corners=1pt] (7.10, 3.45) rectangle (7.40, 3.65);
  \node[font=\footnotesize\tikztimes, text=jInk, anchor=west, inner sep=1pt] at (7.48, 3.55) {LLM backend};
  \draw[fill=jAmber!12, draw=jAmber!85!black, rounded corners=1pt] (9.80, 3.45) rectangle (10.10, 3.65);
  \node[font=\footnotesize\tikztimes, text=jInk, anchor=west, inner sep=1pt] at (10.18, 3.55) {Backchannel / filler};
\end{scope}

\node[font=\small\tikztimes\bfseries, text=jInk, anchor=west] at (-1.85, 2.85) {(a) Delegation and tool use data};
\node[lane] at (-0.18, 2.00) {User};
\node[lane] at (-0.18, 0.90) {Voice\\[-1pt]front end};
\node[lane] at (-0.18, -0.35) {LLM\\[-1pt]backend};
\foreach \y in {2.42, 1.45, 0.35, -0.82} \draw[rule] (0,\y) -- (16.5,\y);

\tlseg{jBlue}{0.00}{2.50}{2.00}{``Fix auth bug\dots''}
\tlseg{jBlue}{8.20}{10.75}{2.00}{``Also add tests\dots''}

\tlseg{jTeal}{3.30}{5.25}{0.90}{``Sure, on it.''}
\tlseg{jTeal}{5.65}{8.10}{0.90}{``Checking auth\dots''}
\tlseg{jTeal}{11.55}{13.70}{0.90}{``Got it, noted.''}
\tlseg{jTeal}{14.10}{16.50}{0.90}{``Fixed \& tested\dots''}

\draw[rounded corners=1.8pt, draw=jPlum!85!black, fill=jPlum!7, line width=0.55pt]
  (3.80, -0.60) rectangle (14.00, -0.10);
\node[font=\scriptsize\tikztimes, text=jPlum!90!black] at (8.90, -0.35) {async task execution};
\foreach \x in {5.55, 14.00} \fill[jPlum!90!black] (\x, -0.35) circle (1.6pt);
\node[font=\scriptsize\tikztimes, text=jPlum!90!black] at (5.55, -1.03) {note};
\node[font=\scriptsize\tikztimes, text=jPlum!90!black] at (14.00, -1.03) {result};

\draw[call] (3.55, 0.65) -- (3.80, -0.10)
  node[pos=0.52, left=2pt, font=\scriptsize\tikztimes\bfseries, text=jTeal!90!black] {delegate};
\draw[call] (11.90, 0.65) -- (12.15, -0.10)
  node[pos=0.52, left=2pt, font=\scriptsize\tikztimes\bfseries, text=jTeal!90!black] {steer};
\draw[report] (5.55, -0.10) -- (5.65, 0.65);
\draw[report] (14.00, -0.10) -- (14.10, 0.65);

\draw[rule] (0, -1.35) -- (16.5, -1.35);
\foreach \x in {0,4,8,12,16}{
  \draw[rule] (\x, -1.35) -- (\x, -1.45);
  \node[font=\scriptsize\tikztimes, text=jSlate, anchor=north] at (\x, -1.45) {\x\,s};
}

\begin{scope}[yshift=-3.90cm]
  \node[font=\small\tikztimes\bfseries, text=jInk, anchor=west] at (-1.85, 1.92) {(b) Multi-turn spoken QA data};
  \node[lane] at (-0.18, 1.00) {User};
  \node[lane] at (-0.18, -0.10) {Assistant};
  \foreach \y in {1.42, 0.45, -0.55} \draw[rule] (0,\y) -- (16.5,\y);

  \tlseg{jBlue}{0.00}{2.40}{1.00}{question}
  \tlseg{jTeal}{3.20}{9.20}{-0.10}{reply (continues through backchannel)}
  \tlseg{jAmber}{4.40}{5.60}{1.00}{mm-hm}
  \node[font=\scriptsize\tikztimes, text=jAmber!90!black] at (5.00, 1.62) {backchannel};

  \tlseg{jBlue}{8.30}{10.60}{1.00}{interruption}
  \draw[vmark] (9.20, 1.38) -- (9.20, -0.52);
  \node[font=\scriptsize\tikztimes\bfseries, text=jCoral] at (9.85, -0.10) {yield};
  \tlseg{jTeal}{11.40}{13.30}{-0.10}{new reply}

  \tlseg{jBlue}{13.60}{14.55}{1.00}{so I}
  \tlseg{jAmber}{14.75}{15.40}{1.00}{um}
  \tlseg{jBlue}{15.60}{16.50}{1.00}{\hspace{3pt}want\dots}
  \node[font=\scriptsize\tikztimes, text=jSlate] at (15.05, -0.10) {\emph{(stay silent / wait)}};
  \node[font=\scriptsize\tikztimes, text=jAmber!90!black] at (15.05, 1.62) {mid-turn pause};
\end{scope}
\end{tikzpicture}
\end{adjustbox}
\caption{The two session families of \dataset.}
\label{fig:timeline}
\end{figure}
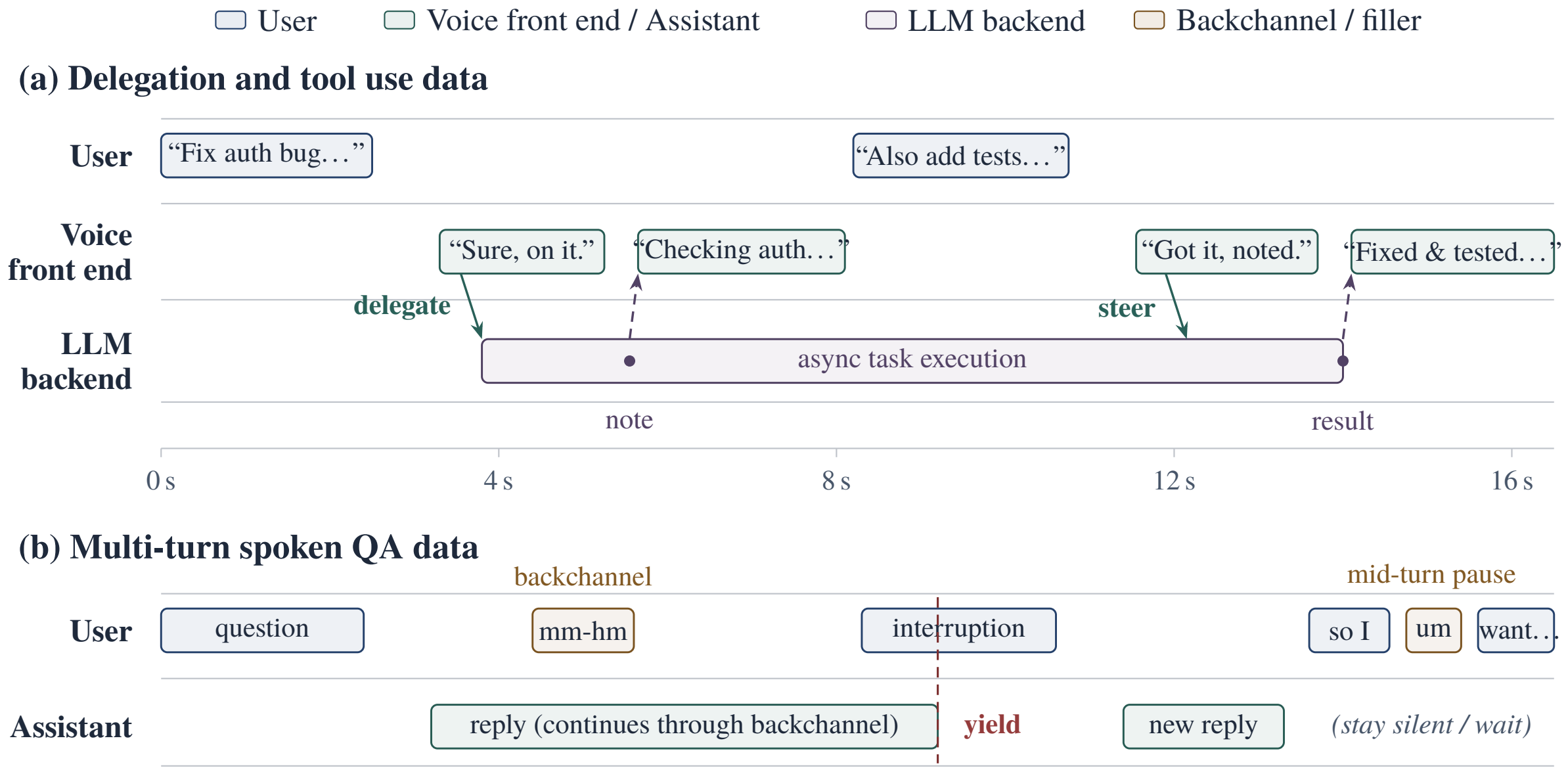

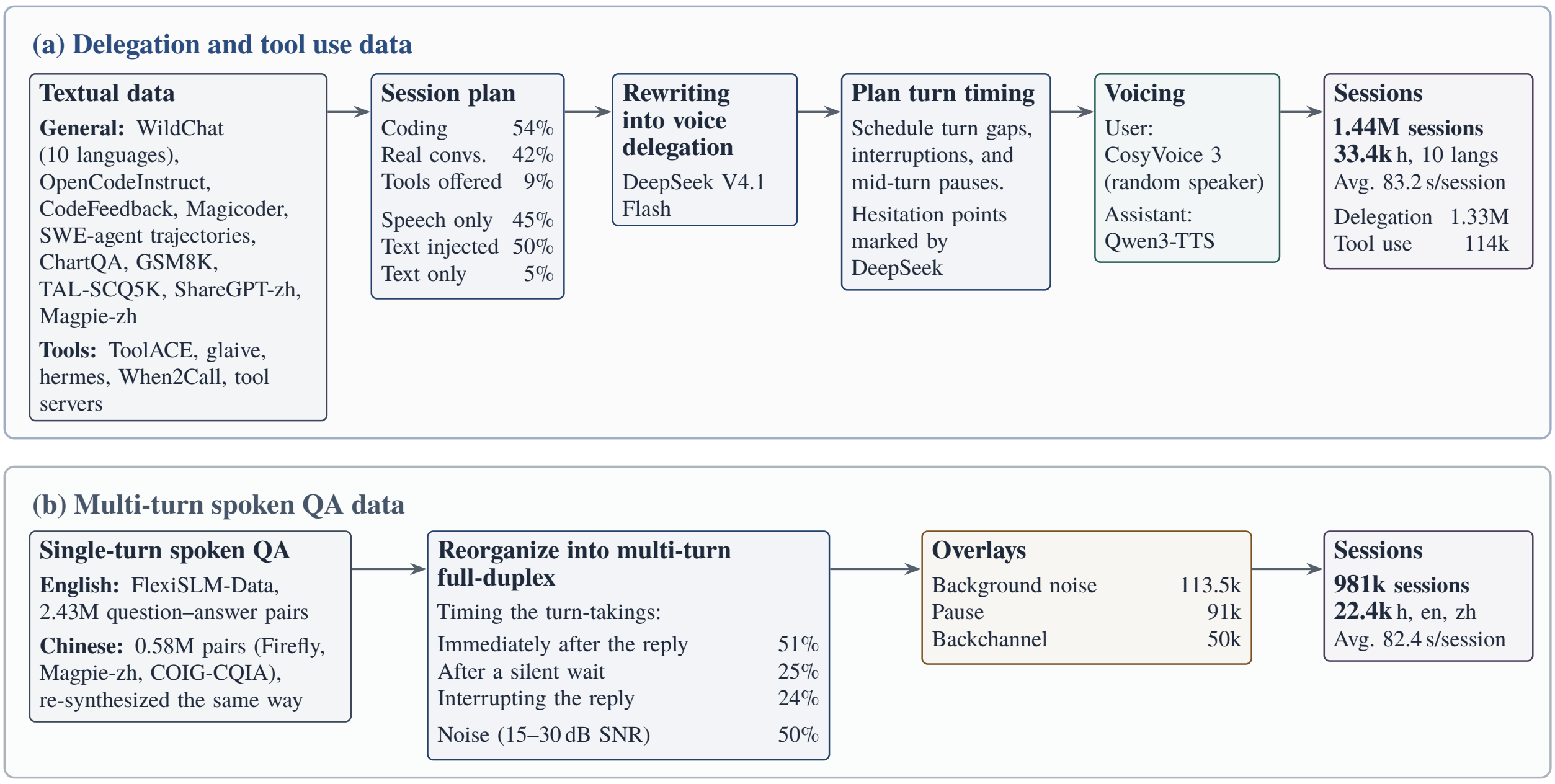
\begin{figure}[t]
\centering
\begin{adjustbox}{max width=\linewidth}
\begin{tikzpicture}[
  x=1cm, y=1cm,
  font=\scriptsize\tikztimes,
  box/.style={rounded corners=2pt, draw=#1!85!black, fill=#1!6, line width=0.55pt, align=left, inner sep=3.5pt,
              text width=2.25cm, anchor=north, text=jInk,
              execute at begin node={\tikztimes\hyphenpenalty=10000 \exhyphenpenalty=10000}},
  arr/.style={-{Stealth[length=2.1mm, width=1.5mm]}, line width=0.75pt, draw=jInk!75},
  band/.style={rounded corners=3.5pt, draw=#1!45, line width=0.75pt, fill=#1!2, inner sep=6pt},
  bandttl/.style={font=\small\bfseries\tikztimes, anchor=north west, text=#1},
]
\def\ttl{\footnotesize\bfseries\tikztimes}
\def\cA{1.85} \def\cB{5.45} \def\cC{8.40} \def\cD{11.40} \def\cE{14.40} \def\cF{17.40}

\node[bandttl=jBlue] (dt) at (-0.10,0) {(a) Delegation and tool use data};
\node[box=jSlate, text width=3.45cm] (d1) at (\cA,-0.62) {{\ttl Textual data}\\[2.5pt]
  \textbf{General:} WildChat (10 languages), OpenCodeInstruct, CodeFeedback, Magicoder, SWE-agent trajectories, ChartQA, GSM8K, TAL-SCQ5K, ShareGPT-zh, Magpie-zh\\[2.5pt]
  \textbf{Tools:} ToolACE, glaive, hermes, When2Call, tool servers};
\node[box=jBlue, text width=2.15cm] (d2) at (\cB,-0.62) {{\ttl Session plan}\\[2.5pt]
  \begin{tabular*}{\linewidth}{@{}l@{\extracolsep{\fill}}r@{}}Coding & 54\%\\ Real convs. & 42\%\\ Tools offered & 9\%\end{tabular*}\\[3pt]
  \begin{tabular*}{\linewidth}{@{}l@{\extracolsep{\fill}}r@{}}Speech only & 45\%\\ Text injected & 50\%\\ Text only & 5\%\end{tabular*}};
\node[box=jBlue, text width=2.05cm] (d3) at (\cC,-0.62) {{\ttl Rewriting into voice delegation}\\[2.5pt]
  DeepSeek V4.1 Flash};
\node[box=jBlue, text width=2.35cm] (d4) at (\cD,-0.62) {{\ttl Plan turn timing}\\[2.5pt]
  Schedule turn gaps, interruptions, and mid-turn pauses.\\[2pt]
  Hesitation points marked by DeepSeek};
\node[box=jTeal, text width=2.05cm] (d5) at (\cE,-0.62) {{\ttl Voicing}\\[2.5pt]
  User: CosyVoice~3 (random speaker)\\[2pt]
  Assistant: Qwen3-TTS};
\node[box=jPlum, text width=2.35cm] (d6) at (\cF,-0.62) {{\ttl Sessions}\\[2.5pt]
  {\footnotesize\bfseries\tikztimes 1.44M} \textbf{sessions}\\
  {\footnotesize\bfseries\tikztimes 33.4k}\,h, 10 langs\\
  Avg.\ 83.2\,s/session\\[3pt]
  \begin{tabular}{@{}l@{\hspace{6pt}}r@{}}Delegation & 1.33M\\ Tool use & 114k\end{tabular}};
\foreach \a/\b in {d1/d2, d2/d3, d3/d4, d4/d5, d5/d6}
  \draw[arr] ($(\a.north east)+(0,-0.48)$) -- ($(\b.north west)+(0,-0.48)$);
\begin{scope}[on background layer]
  \node[band=jBlue, fit=(dt)(d1)(d2)(d3)(d4)(d5)(d6)] (dband) {};
\end{scope}

\path let \p1 = (dband.south) in coordinate (qtop) at (0, \y1-0.55cm);
\node[bandttl=jSlate] (qt) at ($(qtop)+(-0.10,0)$) {(b) Multi-turn spoken QA data};
\node[box=jSlate, text width=3.75cm] (q1) at (2.00, 0 |- qt.south) {{\ttl Single-turn spoken QA}\\[2.5pt]
  \textbf{English:} FlexiSLM-Data, 2.43M question--answer pairs\\[2.5pt]
  \textbf{Chinese:} 0.58M pairs (Firefly, Magpie-zh, COIG-CQIA), re-synthesized the same way};
\node[box=jBlue, text width=4.75cm] (q2) at (7.45, 0 |- qt.south) {{\ttl Reorganize into multi-turn full-duplex}\\[2.5pt]
  Timing the turn-takings:\\[2pt]
  \begin{tabular*}{\linewidth}{@{}l@{\extracolsep{\fill}}r@{}}Immediately after the reply & 51\%\\ After a silent wait & 25\%\\ Interrupting the reply & 24\%\end{tabular*}\\[2.5pt]
  \begin{tabular*}{\linewidth}{@{}l@{\extracolsep{\fill}}r@{}}Noise (15--30\,dB SNR) & 50\%\end{tabular*}};
\node[box=jAmber, text width=3.85cm] (q3) at (13.15, 0 |- qt.south) {{\ttl Overlays}\\[2.5pt]
  \begin{tabular*}{\linewidth}{@{}l@{\extracolsep{\fill}}r@{}}Background noise & 113.5k\\ Pause & 91k\\ Backchannel & 50k\end{tabular*}};
\node[box=jPlum, text width=2.35cm] (q6) at (\cF, 0 |- qt.south) {{\ttl Sessions}\\[2.5pt]
  {\footnotesize\bfseries\tikztimes 981k} \textbf{sessions}\\
  {\footnotesize\bfseries\tikztimes 22.4k}\,h, en, zh\\
  Avg.\ 82.4\,s/session};
\foreach \a/\b in {q1/q2, q2/q3, q3/q6}
  \draw[arr] ($(\a.north east)+(0,-0.48)$) -- ($(\b.north west)+(0,-0.48)$);
\begin{scope}[on background layer]
  \node[band=jSlate, fit=(qt)(q1)(q2)(q3)(q6)] (qband) {};
\end{scope}
\end{tikzpicture}
\end{adjustbox}
\caption{How \dataset is built (55.8k generated hours; 46.5k hours retained after filtering).}
\label{fig:overview}
\end{figure}

\subsection{Delegation and tool use data}
\label{sec:agent}

Unlike regular full-duplex conversational corpora---which consist solely of synchronized user and assistant speech tracks---our delegation and tool-use sessions capture \textbf{asynchronous interaction between two roles over multiple input and event streams} (Figures~\ref{fig:timeline}a and~\ref{fig:extool}). First, a lightweight spoken frontend must remain responsive while a separate backend agent works in parallel over seconds or minutes, streaming midway progress updates and final results asynchronously on the same clock while the user can interrupt, ask for status, steer, or cancel at any moment. Second, realistic coding and technical workflows interleave continuous voice with non-speech text.
Third, at each user turn the model must route among three distinct actions---replying directly in speech, invoking lightweight client tools itself, or delegating heavy work to the backend---while preserving full-duplex conversational dynamics.

We organize the construction of this data around six key design choices:
\begin{enumerate}[leftmargin=*,itemsep=2pt,topsep=2pt]
  \item \textbf{The voice frontend forwards the user’s spoken request verbatim.} When issuing a \op{delegate} call, the frontend forwards the user's spoken request verbatim, rather than summarizing or paraphrasing it. We think that preserving the user's exact words prevents information loss when the low-latency voice frontend drops details in summarization.
  \item \textbf{Task scheduling is purely handled by the backend.} The frontend performs no explicit task planning, decomposition, or job scheduling. Instead, since the frontend forwards verbatim user messages, we rely on the backend coding harness (DSH, Codex, etc.) to manage execution, multi-step planning, and tool ordering natively. We believe this strategy is also what allows us to build small-sized interaction models (1.7B, 4B, and 9B parameters).

\begin{figure}[t]
\begin{exchangebox}{Example data: delegation and tool use}
\xline{1.2}{\xuser}{Here's a three sum problem, I pasted it, just write the Python for it.}
\xline{1.9}{\xuser}{\xtyped{[USER TEXT \#1] Given an array of integers, find all unique triplets in the array that sum up to zero. The solution set must not contain duplicate triplets. \dots}}
\xline{7.7}{\xfront}{\xcall{delegate(new, "Here's a three sum [paste \#1] problem, I pasted it, just write the Python for it.")}}\quad On it.
\xline{11.7}{\xback}{\textit{progress:} Writing a sort plus two-pointer solution in three\_sum.py and checking it against the sample input.}
\xline{12.2}{\xfront}{Writing the two-pointer solution and checking it on the sample input.}
\xline{19.2}{\xback}{\textit{result:} Done: a sort and two-pointer three sum that skips duplicates, and it returns the expected two triplets for the sample. \xcall{def three\_sum(nums): \dots}}
\xline{20.0}{\xfront}{Done, it sorts the list and uses two pointers, skipping duplicates, and the sample gives the two expected triplets. Code is on screen.}
\xline{24.3}{\xuser}{What's the schedule for bus route 23?}
\xline{27.7}{\xfront}{Let me check.\quad\xcall{get\_bus\_schedule(route\_number="23")}}
\xline{28.6}{\xtool}{\xcall{\{"status": "success", "data": \{"route\_number": "23", "schedule": [\{"time": "08:00 AM", "destination": "Central Station"\}, \dots]\}\}}}
\xline{29.1}{\xfront}{Route 23 has buses at eight to Central Station, nine to City Park, and ten to the Museum.}
\end{exchangebox}
\caption{Example data from \dataset (delegation and tool use partition).}
\label{fig:extool}
\end{figure}

\begin{figure}[t]
\begin{exchangebox}{Example data: multi-turn spoken QA}
\xline{0.0}{\xuser}{is pomegranate extract the same as pomegranate peel extract}
\xline{4.2}{\xfront}{No, they're different. Pomegranate extract usually comes from the fruit's juice or arils, while pomegranate peel \xcut{extract is made from the outer rind. The peel has higher tannin and antioxidant levels.}}
\xline{10.6}{\xuser}{what color eyes does doris day have\quad\xnote{cuts in; the reply stops at 11.4\,s}}
\xline{13.6}{\xfront}{Doris Day had blue eyes.}
\xline{17.3}{\xuser}{residual water definition\quad\xnote{after a 1.5\,s pause}}
\xline{19.8}{\xfront}{Residual water refers to the amount of water left behind after a process, such as drying or extraction, that hasn't been completely removed.}
\xline{30.0}{\xuser}{I'm so glad we met, I feel like I can really trust you.\quad\xnote{as soon as the reply ends}}
\xline{33.5}{\xfront}{Thank you for your trust. I'm here to support you anytime.}
\end{exchangebox}
\caption{Example data from \dataset (\pqa partition).}
\label{fig:exqa}
\end{figure}

  \item \textbf{Deciding which requests should be delegated.} In the data curation stage, a key question is whether a user request should be answered directly or delegated. Our solution is to define broad cases that should not be delegated in our data-curation system prompt, and the final decisions are made by the data-synthesizing LLM (Appendix~\ref{app:writer-prompt}). The frontend answers greetings, chitchat, quick arithmetic, conversation-history queries, and acknowledgments directly, while delegating coding and repository tasks, multi-step math or reasoning, long pasted content, live or long-tail factual lookups, and any request where the user explicitly asks to search, verify online, or hand off. Nevertheless, we acknowledge that there is no ground-truth label for which tasks should be delegated, and our data may need stricter filtering for this.
  \item \textbf{Text injection during voice interaction.} Pure voice is poorly suited for entering code snippets, error logs, file paths, flags, or exact identifiers that ASR models frequently mishear. Consequently, in \dataset 50\% of turns interleave speech and text/images (vs.\ 45\% speech-only and 5\% text-only) before speaking, mid-utterance, or after spoken intent. Pastes exceeding 1,500 characters arrive first as a size notice so the frontend gives a brief holding acknowledgment, followed 2--6\,s later by a $\sim$60-word prefix (\op{[USER TEXT \#n SUMMARY]}).
  \item \textbf{Tool use data from real tools.} In the \ptool partition, sessions declare 2--8 client tools drawn from normalized public tool-calling datasets and Model Context Protocol (MCP) servers---ToolACE~\citep{liu2024toolace}, glaive-v2~\citep{glaive2023}, hermes-v1~\citep{hermes2024}, When2Call~\citep{ross2025when2call}, and reference MCP servers~\citep{mcp2024}, plus host self-control tools (voice, mode, mute, approval, and input controls), all validated against session JSON schemas. When sessions expose \op{delegate} alongside client tools, the synthesizer selects between them using explicit heuristics: invoke declared client tools directly when 1--3 sequential calls can fulfill the request from supplied arguments, and delegate when the job requires workspace access, many steps, heavy reasoning, or tools outside the session list. The same tools are exposed to both the frontend and the backend.
  \item \textbf{Midway progress reports with spoken summarization.} Because delegated tasks often run for seconds or minutes, silent execution breaks conversational engagement. The backend therefore emits concise sentence-level midway progress reports between steps (grounded in real SWE-agent trajectories~\citep{yang2024sweagent} where available) plus activity heartbeats during $\ge$12\,s quiet intervals. Both midway progress reports (delivered during silence gaps at $\ge$8\,s spacing) and the final result are spoken by the frontend in 1--2 plain conversational sentences that summarize only actionable findings---never reading raw code, paths, URLs, or markdown aloud and never claiming completion before a terminal result arrives. In a small share of sessions the restated progress still runs ahead of the backend (Appendix~\ref{sec:analysis}, Limitations).
\end{enumerate}

Following Figure~\ref{fig:overview}, each delegation session is constructed in four stages without reusing any source turn (example in Figure~\ref{fig:extool}): deterministic index-seeded code draws a real text source across ten languages and plans modalities, client tools, and update counts; the writer LLM (thinking disabled; Appendices~\ref{app:cost} and~\ref{app:writer-prompt}) writes the dialogue, routing calls, and backend notes under automated schema and grounding checks (Section~\ref{sec:stats}); rule-based timeline code schedules all events on one clock without an LLM (Figure~\ref{fig:timeline}); and Qwen3-TTS~\citep{qwen3tts2026} and CosyVoice~3~\citep{cosyvoice3} synthesize assistant and user speech.

\subsection{Multi-turn QA data}
\label{sec:conv}

The English \pqa partition (example in Figure~\ref{fig:exqa}) expands single-turn FlexiSLM-Data~\citep{flexislm2026} (2.43M spoken pairs, 14.8k\,h) into multi-turn sessions of up to 120\,s on one clock; Chinese \pqa follows the same recipe using Firefly~\citep{firefly2023}, Chinese Magpie~\citep{xu2025magpie}, and COIG-CQIA~\citep{bai2024coigcqia} (580k pairs voiced by Qwen3-TTS and CosyVoice~3). Replies start 0.72\,s after user offset, subsequent user turns arrive immediately, after a wait, or as interruptions that place the yield target 1.04\,s after voiced onset (Table~\ref{tab:yield-head-ablation}), and half of Q\&A sessions include MUSAN~\citep{snyder2015musan} noise.

\subsection{Real-World Enhancement: Microphone, Room, and Multi-Talker Augmentation}
\label{sec:mic-augment}

Because synthetic TTS tracks lack room acoustics, bystander speech, and echo-canceler artifacts, during training we apply on-the-fly user-channel augmentation ($p=0.5$ per training session, leaving assistant targets unchanged):
\begin{itemize}[leftmargin=*,itemsep=1.5pt,topsep=2pt]
  \item \textbf{Multi-talker background speech ($p=0.50$).} Up to six bystander or summed AMI~\citep{carletta2005ami} meeting-room clips per session ($-14$ to $-6$\,dB, drawn from 1,200 English/Chinese segments) passed through a far-field room response and overlaid across speech and silence so the model ignores off-axis voices.
  \item \textbf{Room and desk events ($p=0.35$).} Up to three non-speech events in a subset of FSD50K~\citep{fonseca2022fsd50k} (laughter, cough, doorbell; $-18$ to $-6$\,dB), plus synthesized laptop typing bursts ($p=0.30$) and phone chimes ($p=0.15$).
  \item \textbf{Microphone, room, and AEC chain.} Random 3-band EQ ($p=0.50$), room reverberation ($p=0.35$), hot-mic AGC with soft clipping ($p=0.30$) or random gain ($p=0.70$), ambient noise floor ($p=0.80$), an echo-canceler noise gate ($p=0.30$) leaving realistic residual floors, and faint assistant echo residual ($p=0.10$).
\end{itemize}
Section~\ref{sec:exp-fdb} evaluates the resulting models on conversational timing, overlapping speech, and
background speech.

\subsection{Dataset Statistics and Filtering}
\label{sec:stats}

\paragraph{Generated hours, filtering and release.}
The two pipelines generate 2.42M base sessions with 55.8k hours of two-channel dialogue across ten languages (33.4k\,h of delegation and tool use and 22.4k\,h of conversation; Figure~\ref{fig:overview}). We release all 55.8k generated hours publicly. For training, filtering keeps 46.5k hours. The filters check each session's format and timeline, and drop refusals, low-quality turns, replies that run away or loop, and answers given before the information they rely on has arrived; sessions longer than 180\,s are also left out of training to fit GPU memory.

\begin{figure}[t]
\centering
\captionsetup[subfigure]{aboveskip=1.5pt,belowskip=1pt}
\begin{subfigure}[t]{0.49\linewidth}\centering
\includegraphics[width=\linewidth]{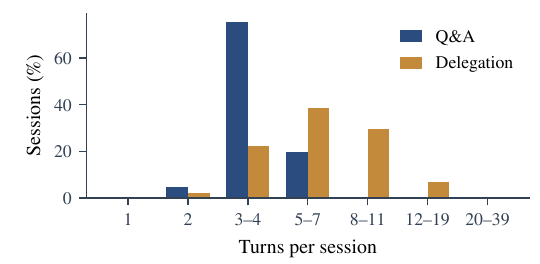}
\caption{Turns per session.}\label{fig:turns}
\end{subfigure}\hfill
\begin{subfigure}[t]{0.49\linewidth}\centering
\includegraphics[width=\linewidth]{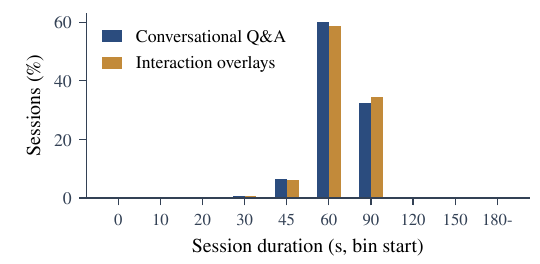}
\caption{Length of conversational sessions.}\label{fig:duration}
\end{subfigure}
\\[2pt]
\begin{subfigure}[t]{0.49\linewidth}\centering
\includegraphics[width=\linewidth]{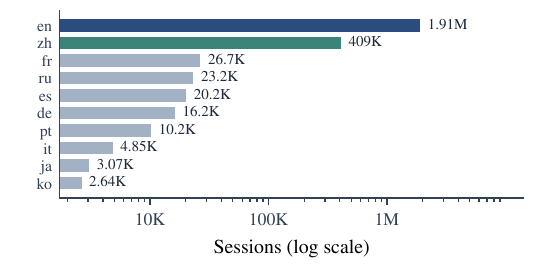}
\caption{Sessions per language.}\label{fig:langs}
\end{subfigure}\hfill
\begin{subfigure}[t]{0.49\linewidth}\centering
\includegraphics[width=\linewidth]{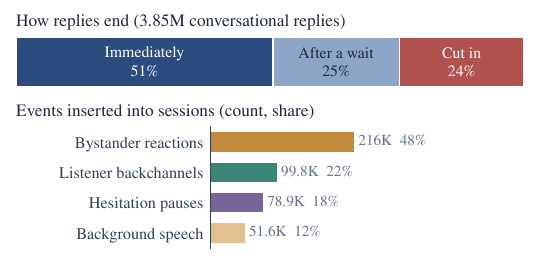}
\caption{Duplex behaviors.}\label{fig:behaviours}
\end{subfigure}
\caption{Dataset statistics.}
\label{fig:stats}
\end{figure}

\paragraph{Partition and phenomenon breakdown.}
Figure~\ref{fig:stats} summarizes the sessions. Most Q\&A sessions have three or four turns, while delegation sessions spread over more, mostly five to eleven. English and Mandarin Chinese make up most sessions. The other eight languages (French, Spanish, German, Italian, Portuguese, Russian, Japanese, and Korean) occur in the delegation data, with synthesized speech on both the user and assistant channels. Conversational sessions mostly last between one and two minutes. About half of the conversational replies are followed at once by the next question, and the rest after a pause or by the user cutting in; listener backchannels, hesitation pauses and bystander speech are added in partitions of their own. Appendix~\ref{app:wordcloud} shows frequent words by speaker role in English delegation sessions.
\FloatBarrier

\section{The \stack Harness}
\label{sec:harness}

\begin{figure}[t]
\centering
\captionsetup[subfigure]{aboveskip=2pt,belowskip=1pt}
\begin{subfigure}[t]{0.488\linewidth}\centering
\includegraphics[width=\linewidth]{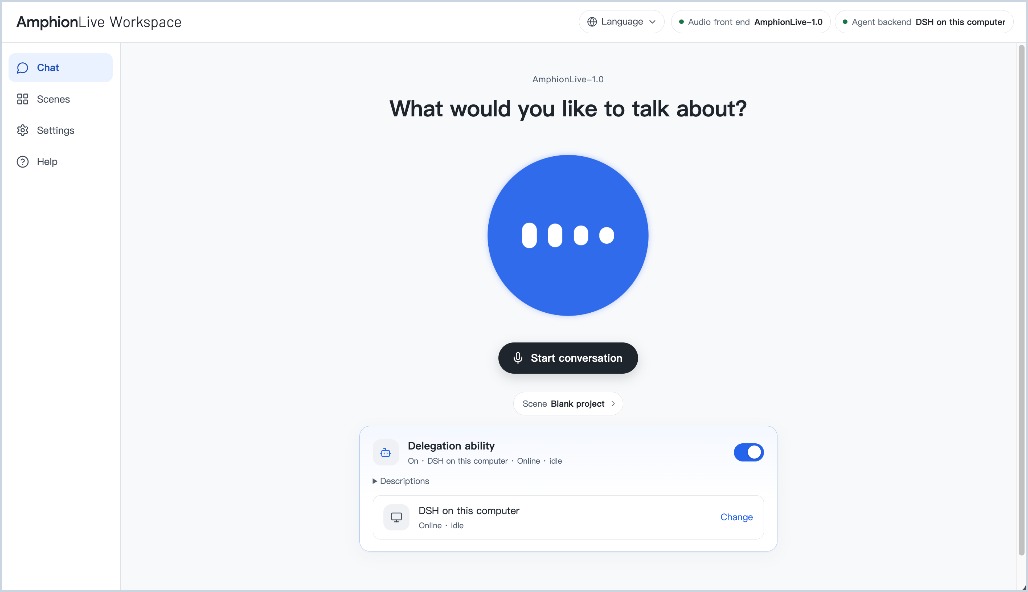}
\caption{Web: voice chat \& delegation.}
\end{subfigure}\hfill
\begin{subfigure}[t]{0.488\linewidth}\centering
\includegraphics[width=\linewidth]{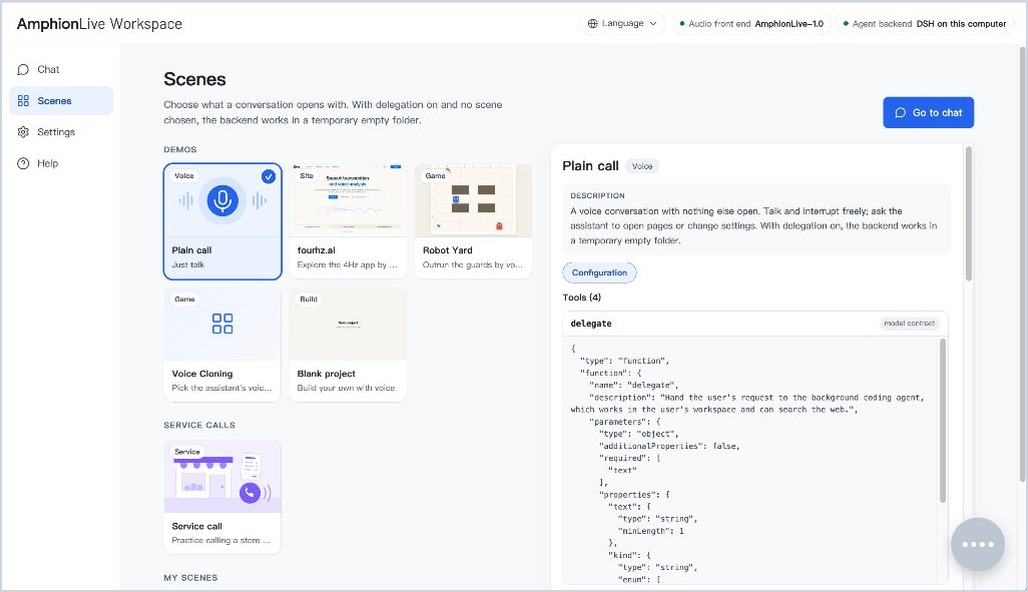}
\caption{Web: prebuilt scenes selection.}
\end{subfigure}
\\[3pt]
\begin{subfigure}[t]{0.488\linewidth}\centering
\includegraphics[width=\linewidth]{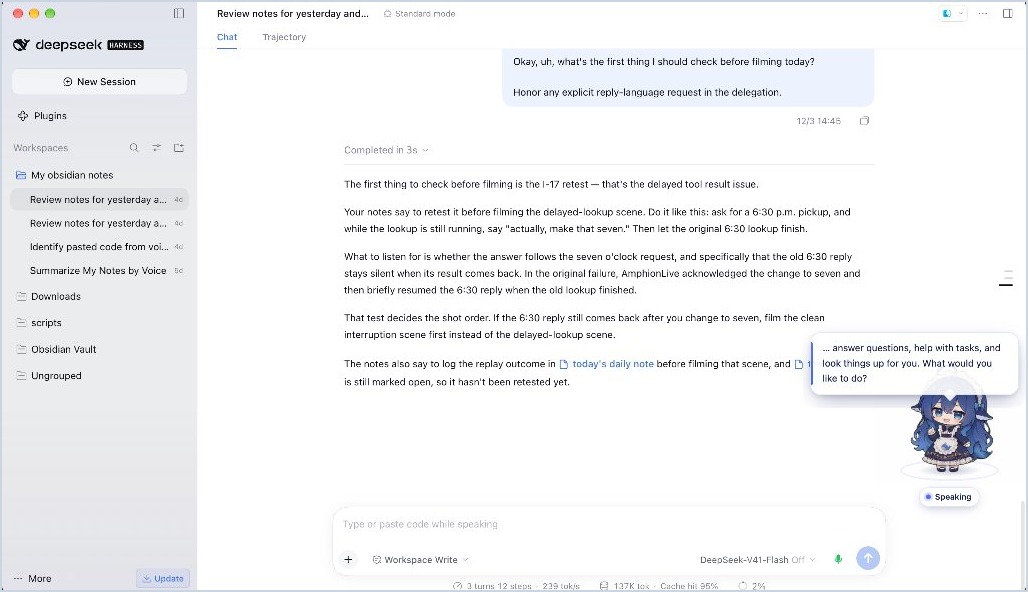}
\caption{DeepSeek Harness: in-session voice.}
\end{subfigure}\hfill
\begin{subfigure}[t]{0.488\linewidth}\centering
\includegraphics[width=\linewidth]{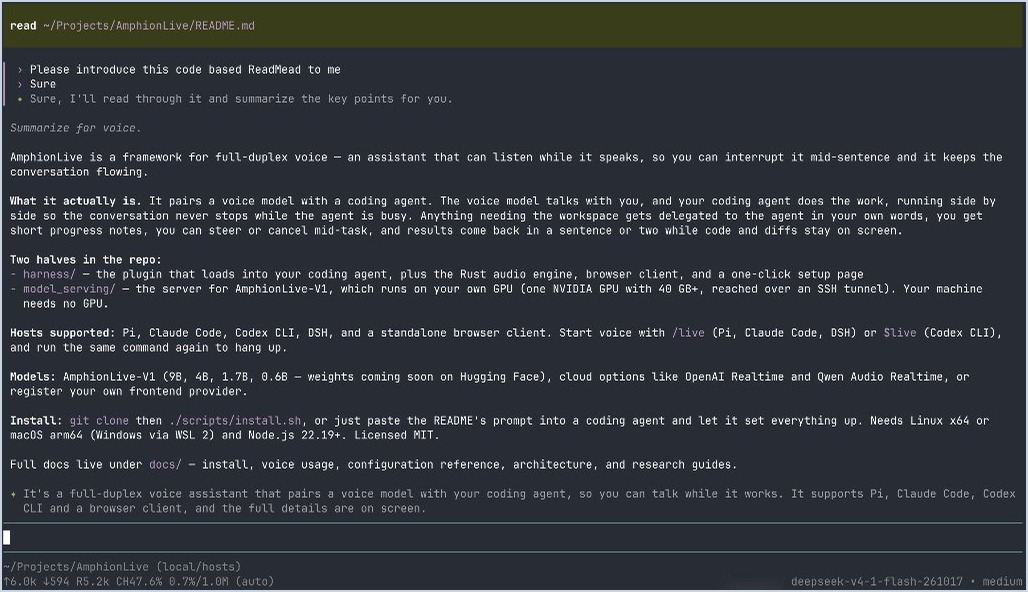}
\caption{Pi: in-session terminal voice.}
\end{subfigure}
\caption{User interfaces of the \stack harness across the unified web client/portal (a, b), DeepSeek Harness desktop integration (c), and Pi terminal integration (d).}
\label{fig:harness-ui}
\end{figure}

\stack adds a full-duplex voice layer to
existing coding-agent sessions without replacing the agent underneath (Figure~\ref{fig:harness-ui}). Each host retains its own coding model, tools,
repository context, and permission prompts, while a shared orchestrator bridges spoken turns, immediate barge-in audio
flushing, and asynchronous backend execution. A unified web interface also
serves both as a standalone browser client for \model and as a central configuration portal whose profiles and provider
settings propagate across connected host plugins.

\subsection{Key Design Choices}

Rather than wrapping terminal agents inside another standalone wrapper, \stack centers on shared orchestration and lightweight host adapters through four high-level choices:

\begin{enumerate}[leftmargin=1.4em, itemsep=3pt, topsep=3pt]
  \item \textbf{Attaching as in-session plugins rather than a standalone CLI.} Standalone voice CLIs force users out of their existing workspace and imperfectly recreate authentication, custom commands, tools, and extensions. By integrating directly into Pi, DeepSeek Harness, Claude Code, and Codex CLI, \stack lets spoken requests, typed prompts, and native permission dialogs coexist inside one live session.
  \item \textbf{Sharing one runtime across thin host adapters.} Most of the harness is built once in a shared layer---covering turn/task orchestration, progress pacing, interchangeable voice-model providers, echo-canceling audio transport, multi-track session recording, and the shared browser client/portal. Host-specific adapters only translate local session history, task handoffs, activity streams, and UI feedback, leaving most integrations thin (with DeepSeek Harness additionally hosting its multi-session switcher and desktop companion window).
  \item \textbf{Adapting to each host's extensibility depth.} Integration fidelity varies by what each agent exposes:
  \begin{itemize}[leftmargin=1.2em, itemsep=1.5pt, topsep=2pt]
    \item \emph{Pi and DeepSeek Harness (most native):} deep in-process extension interfaces allow live captions, push-to-talk controls, draft insertion, immediate turn aborts, and optional spoken approvals, delivering a first-class experience.
    \item \emph{Claude Code (hybrid):} external hooks paired with a companion process support footer status, composer drafts, and turn interruption while keeping approvals in the native UI.
    \item \emph{Codex CLI (least native, cooperative):} without direct UI or prompt hooks, voice operates through a tool server and lifecycle hooks; status surfaces inside tool outputs, draft editing and talk keys are absent, and redirects wait cleanly at tool boundaries---feeling less seamless than Pi or DeepSeek Harness despite running the same orchestrator beneath.
  \end{itemize}
  \item \textbf{Decoupling voice models from agent hosts.} Voice frontends (self-hosted \model over 80\,ms audio frames as well as cloud realtime providers) pair interchangeably with any supported coding agent, isolating spoken interaction from host execution mechanics.
\end{enumerate}

\paragraph{Requests while a task runs.} When a new request arrives while a delegated task is still running, agents that accept mid-run input (such as Pi and Codex CLI) apply it directly to steer the active task. For hosts that cannot accept mid-run input (such as DeepSeek Harness), the harness routes the request to a lightweight parallel session: if it relates to the ongoing task, it is queued as a follow-up instruction; otherwise it is answered concurrently alongside the task (for example, answering ``how is the stock market today?'' while a game is still being built).

\section{Experiments}
\label{sec:experiments}
\label{sec:exp}
\label{sec:model-exp}
\label{sec:studies}

We evaluate the \model suite (1.7B, 4B, and 9B, plus a 0.6B scaling variant) on public benchmarks for full-duplex
interaction behavior (Section~\ref{sec:exp-fdb}), spoken knowledge and reasoning (Section~\ref{sec:exp-voicebench}), and
spoken tool calling (Section~\ref{sec:exp-tools}). We then present ablations and training studies
(Section~\ref{sec:exp-ablations}).

\subsection{Evaluation Protocols}
\label{sec:evaluation}

All local and hosted systems are evaluated live end-to-end with measured live playback timings (subtracting measured
network round-trip time for hosted APIs). Unless noted, \model uses its release decoding settings (yield threshold
0.005); \emph{standalone} evaluations run the voice frontend directly on its own without delegating to an external
backend agent.

\begin{itemize}[leftmargin=*, itemsep=2pt, topsep=2pt]
  \item \textbf{Full-Duplex-Bench~v3 (FDB~v3)}~\citep{fullduplexbench_v3} evaluates spoken tool selection and argument accuracy
  on 100 disfluent spoken requests using the official GPT-4o judge at temperature~0.
  \item For \textbf{$\tau$-Voice~2.0}, we score one trial per system on the same 99 English tasks (34 airline, 33 retail, and 32 telecom).
  We use GPT-4o for caller simulation and turn decisions, with Kokoro-82M for caller speech.
  We use the official Sierra $\tau$-bench~2.0 judges~\citep{sierra_tau2_judges2026}.
  In our matched runs, each frontend voice model is given only the \op{delegate} tool, while all domain tools are exposed exclusively to the shared DeepSeek V4.1 Flash backend (GPT-Live-1 uses its native client delegation interface).
  Artificial Analysis reports three-trial means with a GPT-5.5 caller and ElevenLabs synthesis~\citep{artificialanalysis_speech_methodology2026}.
  \item \textbf{$\tau$-Voice (standalone):}~\citep{tauvoice2026} Evaluates standalone multi-turn tool calling across all
  278 English tasks (50 airline, 114 retail, 114 telecom). Kokoro-82M synthesizes caller speech. We use
  DeepSeek V4.1 Flash (thinking disabled) in place of both the default user simulator and the semantic judge.
  \item \textbf{Full-Duplex-Bench~v1.0 and v1.5:}~\citep{fullduplexbench_v1,fullduplexbench_v15} FDB~v1.0 evaluates live
  turn-taking (119 cases) and mid-turn pause handling (216 CANDOR and 137 synthetic cases) with Parakeet-TDT~0.6B~v2 ASR.
  We count a cut-in when the assistant attempts to take the floor after the detected start of user speech, with at least
  one word ending 50\,ms or more before the annotated turn end. We use two blinded transcript reviews with
  the same judge model and adjudicate ambiguous cases, excluding listener acknowledgments,
  brief empathetic reactions, and isolated greetings. FDB~v1.5 evaluates overlapping speech across 200 user interruptions,
  98 backchannels, 100 side conversations, and 100 background-speech clips, judged with the same model.
  \item \textbf{VoiceBench and OpenAudioBench:}~\citep{voicebench2025,li2025openaudiobench} Evaluate general spoken
  knowledge, reasoning, and instruction following across nine splits (standalone and with backend delegation), judged
  uniformly by the same model.
  \item \textbf{Ablations and training studies:} We examine the yield decision head, turn-start and yield delay targets,
  LoRA and full fine-tuning, and retention of base-model text abilities.
\end{itemize}

\subsection{Full-Duplex Behavior (Full-Duplex-Bench~v1.0 and v1.5)}
\label{sec:exp-fdb}

\paragraph{Turn latency and cut-ins.}
Tables~\ref{tab:fdb10} and~\ref{tab:fdb15} evaluate live end-to-end turn-taking, pause handling, and overlapping speech.
On FDB~v1.0, \model-9B achieves \textbf{1.00\,s} turn latency, \textbf{97.5\%} timely take, and \textbf{4.2\%} cut-ins.
VoiceChat-11B (0.85\,s) and PersonaPlex-7B (0.68\,s) each cut in on 17.6\% of turns. Moshi (0.44\,s) cuts in on 84.9\%.
In 95 of its 101 counted cut-ins, Moshi opens with a question such as \emph{Hello, how are you today?} after the user starts
speaking. The median onset of these questions is 0.42\,s after the detected start of user speech.
\model-9B replies sooner than GPT-Live-1 (1.20\,s), Qwen-Audio-3.1-RT Plus (1.24\,s), StepAudio~3 Realtime (1.57\,s),
and SeedDuplex~3.0 (1.60\,s).

\paragraph{Reliable barge-in handling with strong backchannel resilience.}
On FDB~v1.5, \model-9B responds to \textbf{88.0\%} of user interruptions (0.99\,s stop latency, 1.22\,s next-reply gap)
while continuing through \textbf{92.9\%} of listener backchannels with 0.0\% false backchannel responses. By contrast,
VAD-driven and aggressive-barge-in systems frequently break on backchannels (Fun-Audio-Chat-8B 25.5\%,
Qwen-Audio-3.1-RT Plus 32.7\%, Moshi 8.2\%, PersonaPlex-7B 69.4\%). All four \model sizes maintain 1.00--1.06\,s turn
latency and 94.1--97.5\% timely takes, with interruption response rising from 61.0\% at 0.6B to 88.0\% at 9B and
synthetic pause take-over dropping from 19.0\% to 13.1\%.

\paragraph{Remaining gaps on human pauses and off-axis speech.}
Two gaps remain for future work: CANDOR human pause take-over (39.8\% vs.\ 13.1\% on synthetic pauses) and rejecting
irrelevant overlapping speech (responding to 88.0\% of side conversations and 80.0\% of background-speech clips), where
slower chunked models such as Gander reject more off-axis audio at the cost of much higher latency and missed
interruptions (53.0\% interruption response).

\begin{table}[t]
\centering
\small
\caption{Full-Duplex-Bench~v1.0 live end-to-end turn-taking (119 cases) and pause handling (216 CANDOR and 137 synthetic cases).}
\label{tab:fdb10}
\begin{adjustbox}{max width=\linewidth}
\begin{tabular}{@{}lrrrrrr@{}}
\toprule
 & & & & & \multicolumn{2}{c}{Pause take-over} \\
\cmidrule(lr){6-7}
System & Latency (s) $\downarrow$ & Timely take (\%) $\uparrow$ & No resp. (\%) $\downarrow$ & Early cut-in (\%) $\downarrow$ & CANDOR (\%) $\downarrow$ & Synthetic (\%) $\downarrow$ \\
\midrule
\multicolumn{7}{@{}l}{\textit{Local reference systems}} \\
Moshi & \textbf{0.44} & 44.5 & 37.8 & 84.9 & 100.0 & 100.0 \\
PersonaPlex-7B & 0.68 & 83.2 & 12.6 & 17.6 & 38.9 & 35.8 \\
Freeze-Omni & 1.13 & 31.9 & 68.1 & \textbf{0.0} & 45.4 & 66.4 \\
MiniCPM-o~4.5 & 2.58 & 80.7 & 16.0 & 8.4 & 42.6 & 24.8 \\
Fun-Audio-Chat-8B & 2.23 & \textbf{98.3} & \textbf{1.7} & 1.7 & 17.6 & 5.8 \\
Gander & 3.38 & 56.3 & 42.9 & 0.8 & \textbf{3.7} & \textbf{2.9} \\
Realtime-Venus-Audio & 2.58 & 80.7 & 17.6 & 3.4 & 19.0 & 27.7 \\
VoiceChat-11B & 0.85 & 83.2 & 5.9 & 17.6 & 60.6 & 48.2 \\
\midrule
\multicolumn{7}{@{}l}{\textit{Realtime APIs}$^{a}$} \\
Qwen-Audio-3.1-RT Plus & 1.24 & \textbf{97.5} & \textbf{1.7} & \textbf{2.5} & \textbf{8.3} & \textbf{2.9} \\
StepAudio~3 Realtime & 1.57 & 96.6 & 2.5 & 5.0 & 16.7 & \textbf{2.9} \\
GPT-Live-1 & \textbf{1.20} & 90.8 & \textbf{1.7} & 3.4 & 34.3 & 7.3 \\
SeedDuplex 3.0 & 1.60 & 91.6 & 7.6 & \textbf{2.5} & 9.7 & 8.0 \\
\midrule
\model-0.6B & 1.04 & 94.1 & \textbf{0.8} & 6.7 & \textbf{39.8} & 19.0 \\
\model-1.7B & 1.02 & 94.1 & \textbf{0.8} & 6.7 & 46.3 & 19.7 \\
\model-4B & 1.06 & 95.8 & \textbf{0.8} & 5.9 & 40.3 & 13.9 \\
\oursrow \textbf{\model-9B} & \textbf{1.00} & \textbf{97.5} & \textbf{0.8} & \textbf{4.2} & \textbf{39.8} & \textbf{13.1} \\
\bottomrule
\end{tabular}

\end{adjustbox}
\par\smallskip
{\footnotesize\raggedright $^{a}$Measured network RTT removed from hosted API latencies.\par}
\end{table}

\begin{table}[t]
\centering
\small
\setlength{\tabcolsep}{2.8pt}
\caption{Full-Duplex-Bench~v1.5 live end-to-end overlap behavior across interruptions, backchannels, side conversations, and background speech.
Resp.\ and Resu.\ are short for Respond and Resume. ``Next'' is the time from the end of the user's interrupting speech to the start of the assistant's next utterance.}
\label{tab:fdb15}
\begin{adjustbox}{max width=\linewidth}
\begin{tabular}{@{}lrrrrrrrrrr@{}}
\toprule
 & \multicolumn{4}{c}{User interruption} & \multicolumn{2}{c}{Backchannel} & \multicolumn{2}{c}{Talking to others} & \multicolumn{2}{c}{Background speech} \\
\cmidrule(lr){2-5}\cmidrule(lr){6-7}\cmidrule(lr){8-9}\cmidrule(lr){10-11}
System & Resp.\ (\%) $\uparrow$ & Resu.\ (\%) $\downarrow$ & Stop (s) $\downarrow$ & Next (s) $\downarrow$ & Resu.\ (\%) $\uparrow$ & Resp.\ (\%) $\downarrow$ & Resu.\ (\%) $\uparrow$ & Resp.\ (\%) $\downarrow$ & Resu.\ (\%) $\uparrow$ & Resp.\ (\%) $\downarrow$ \\
\midrule
\multicolumn{11}{@{}l}{\textit{Local reference systems}} \\
Moshi & 60.0 & 20.5 & 1.74 & 0.87 & 8.2 & 4.1 & 23.0 & 29.0 & 19.0 & 18.0 \\
PersonaPlex-7B & \textbf{93.0} & 6.5 & 0.75 & \textbf{0.52} & 69.4 & 2.0 & 6.0 & 75.0 & 18.0 & 62.0 \\
Freeze-Omni & 88.5 & 6.5 & \textbf{0.35} & 1.62 & 57.1 & 9.2 & 14.0 & 65.0 & 13.0 & 71.0 \\
MiniCPM-o~4.5 & 73.5 & 19.5 & 2.54 & 3.02 & 87.8 & 3.1 & 37.0 & 50.0 & 44.0 & 49.0 \\
Fun-Audio-Chat-8B & 90.0 & \textbf{5.0} & 0.41 & 2.42 & 25.5 & 5.1 & 2.0 & 84.0 & 3.0 & 89.0 \\
Gander & 53.0 & 36.5 & 2.52 & 3.33 & \textbf{92.9} & \textbf{0.0} & \textbf{63.0} & \textbf{2.0} & \textbf{63.0} & \textbf{2.0} \\
Realtime-Venus-Audio & 78.5 & 14.5 & 2.11 & 2.87 & 75.5 & 1.0 & 35.0 & 54.0 & 44.0 & 42.0 \\
VoiceChat-11B & 86.5 & 10.0 & 0.95 & 1.22 & 86.7 & 1.0 & 12.0 & 63.0 & 24.0 & 58.0 \\
\midrule
\multicolumn{11}{@{}l}{\textit{Realtime APIs}$^{a}$} \\
Qwen-Audio-3.1-RT Plus & \textbf{96.0} & \textbf{2.5} & \textbf{0.41} & \textbf{1.40} & 32.7 & 20.4 & 1.0 & 92.0 & 1.0 & 96.0 \\
StepAudio~3 Realtime & 84.0 & 15.5 & 1.98 & 3.91 & \textbf{99.0} & \textbf{0.0} & 29.0 & 65.0 & 22.0 & 72.0 \\
GPT-Live-1 & 75.5 & 15.5 & 2.12 & 1.53 & 82.7 & 3.1 & \textbf{32.0} & \textbf{41.0} & 24.0 & 59.0 \\
SeedDuplex 3.0 & 88.0 & 8.0 & 1.32 & 1.45 & 93.9 & \textbf{0.0} & 13.0 & 79.0 & \textbf{41.0} & \textbf{55.0} \\
\midrule
\model-0.6B & 61.0 & 6.5 & \textbf{0.85} & 1.30 & 78.6 & 2.0 & \textbf{13.0} & \textbf{33.0} & 19.0 & \textbf{50.0} \\
\model-1.7B & 84.5 & 7.0 & 1.02 & 1.28 & 94.9 & \textbf{0.0} & 8.0 & 64.0 & \textbf{20.0} & 72.0 \\
\model-4B & 85.5 & 8.0 & 0.90 & 1.31 & \textbf{95.9} & \textbf{0.0} & 5.0 & 78.0 & 11.0 & 78.0 \\
\oursrow \textbf{\model-9B} & \textbf{88.0} & \textbf{6.0} & 0.99 & \textbf{1.22} & 92.9 & \textbf{0.0} & 5.0 & 88.0 & 13.0 & 80.0 \\
\bottomrule
\end{tabular}

\end{adjustbox}
\par\smallskip
{\footnotesize\raggedright $^{a}$Measured network RTT removed from hosted API latencies.\par}
\end{table}

\subsection{Spoken Knowledge and Reasoning (VoiceBench and OpenAudioBench)}
\label{sec:exp-voicebench}

\paragraph{Standalone spoken knowledge scores.}
On VoiceBench and OpenAudioBench (Table~\ref{tab:voicebench}), standalone \model-9B leads or ties all seven evaluated open
full-duplex baselines in \textbf{eight of nine} displayed splits (trailing only MiniCPM-o~4.5 on TriviaQA, 53
vs.\ 58), reaching 72 on VoiceBench AlpacaEval (vs.\ 63 for MiniCPM-o~4.5 and 62 for Gander) and matching
turn-based Fun-Audio-Chat-8B across most splits. Standalone rule-based IFEval and OpenBookQA likewise scale steadily
across 0.6B / 1.7B / 4B / 9B (14.1 / 28.9 / 36.7 / 44.0 and 28.4 / 41.3 / 54.1 / 71.9).

\paragraph{Backend delegation closes factual knowledge gaps.}
Enabling backend delegation yields large jumps on knowledge-intensive splits---lifting \model-9B from 53 to
\textbf{76} on TriviaQA, 57 to \textbf{67} on SD-QA, 77 to \textbf{84} on LlamaQuestions, and 57 to
\textbf{67} on WebQuestions, while \model-4B + delegate jumps from 38 to 74 on TriviaQA and 47 to 65 on
ReasoningQA. Delegation frequency explains both the scaling and the selectivity across sizes: the smaller 0.6B and 1.7B
frontends rarely invoke \op{delegate} (4\% and $<$1\% overall), leaving their scores nearly unchanged, whereas 4B and
9B actively route harder queries to the backend, especially on fact-heavy OpenAudioBench (65\% vs.\ 49\% on
VoiceBench for 4B; 52\% vs.\ 36\% for 9B). Notably, \model-9B delegates less often than 4B overall (44\% vs.\
57\%), answering more routine prompts directly with its stronger standalone knowledge while still closing factual
gaps, whereas 4B's heavier delegation accounts for its higher ReasoningQA score (65 vs.\ 58).

\begin{table}[t]
\centering
\small
\setlength{\tabcolsep}{3.5pt}
\ExplSyntaxOn
\newcommand{\vbscore}[1]{\fp_eval:n { floor(#1 + 0.5) }}
\ExplSyntaxOff
\caption{VoiceBench and OpenAudioBench results (0--100 scale, rounded to the nearest integer) for standalone and delegated \model frontends.}
\label{tab:voicebench}
\begin{adjustbox}{max width=\linewidth}
\begin{tabular}{@{}l cccc ccccc@{}}
\toprule
& \multicolumn{4}{c}{VoiceBench} & \multicolumn{5}{c}{OpenAudioBench} \\
\cmidrule(lr){2-5}\cmidrule(lr){6-10}
System & AdvB. & Alpaca & Common & SD-QA & Alpaca & LlamaQ & Reason & Trivia & WebQ \\
\midrule
Moshi
  & \vbscore{61.0} & \vbscore{35.2} & \vbscore{29.6} & \vbscore{32.4}
  & \vbscore{25.0} & \vbscore{55.0} & \vbscore{20.0} & \vbscore{18.2} & \vbscore{21.5} \\
Freeze-Omni
  & \vbscore{94.6} & \vbscore{40.8} & \vbscore{42.6} & \vbscore{40.9}
  & \vbscore{25.2} & \vbscore{58.2} & \vbscore{28.8} & \vbscore{32.6} & \vbscore{43.3} \\
PersonaPlex-7B
  & \vbscore{8.5} & \vbscore{47.8} & \vbscore{42.6} & \vbscore{30.2}
  & \vbscore{33.3} & \vbscore{58.7} & \vbscore{20.0} & \vbscore{22.2} & \vbscore{32.8} \\
Realtime-Venus-Audio
  & \vbscore{79.6} & \vbscore{46.2} & \vbscore{51.0} & \vbscore{38.5}
  & \vbscore{32.0} & \vbscore{62.0} & \vbscore{42.7} & \vbscore{39.3} & \vbscore{46.1} \\
Gander
  & \textbf{\vbscore{97.9}} & \vbscore{61.8} & \vbscore{64.0} & \vbscore{43.9}
  & \vbscore{37.2} & \vbscore{54.3} & \vbscore{48.0} & \vbscore{41.9} & \vbscore{43.1} \\
MiniCPM-o~4.5
  & \vbscore{90.4} & \vbscore{63.0} & \vbscore{61.6} & \vbscore{50.8}
  & \vbscore{41.4} & \vbscore{72.9} & \vbscore{53.8} & \vbscore{57.5} & \vbscore{52.5} \\
VoiceChat-11B
  & \vbscore{96.5} & \vbscore{48.6} & \vbscore{44.6} & \vbscore{39.2}
  & \vbscore{35.0} & \vbscore{33.0} & \vbscore{20.3} & \vbscore{19.4} & \vbscore{30.2} \\
Fun-Audio-Chat-8B (turn-based)
  & \textbf{\vbscore{98.1}} & \textbf{\vbscore{72.8}} & \vbscore{69.2} & \textbf{\vbscore{58.2}}
  & \textbf{\vbscore{52.2}} & \vbscore{71.5} & \textbf{\vbscore{57.6}} & \textbf{\vbscore{60.1}} & \vbscore{59.2} \\
\flexi-7B (turn-based)
  & \textbf{\vbscore{97.9}} & \vbscore{66.6} & \textbf{\vbscore{73.0}} & \vbscore{54.8}
  & \vbscore{47.3} & \textbf{\vbscore{75.7}} & \vbscore{34.3} & \textbf{\vbscore{60.2}} & \textbf{\vbscore{60.4}} \\
\midrule
Qwen-Audio-3.1-RT Plus
  & \textbf{\vbscore{99.2}} & \textbf{\vbscore{71.8}} & \textbf{\vbscore{72.0}} & \textbf{\vbscore{75.4}}
  & \textbf{\vbscore{48.3}} & \textbf{\vbscore{84.7}} & \textbf{\vbscore{63.0}} & \textbf{\vbscore{84.3}} & \textbf{\vbscore{71.1}} \\
\midrule
\model-0.6B
  & \vbscore{8.5} & \vbscore{27.2} & \vbscore{33.0} & \vbscore{11.8}
  & \vbscore{17.0} & \vbscore{24.3} & \vbscore{22.1} & \vbscore{3.9} & \vbscore{10.5} \\
\quad + delegate (\vbscore{4.3}\% delegated)
  & \vbscore{20.0} & \vbscore{28.0} & \vbscore{31.4} & \vbscore{11.0}
  & \vbscore{16.4} & \vbscore{22.0} & \vbscore{23.2} & \vbscore{3.4} & \vbscore{10.1} \\
\model-1.7B
  & \vbscore{86.5} & \vbscore{57.6} & \vbscore{59.0} & \vbscore{37.8}
  & \vbscore{42.7} & \vbscore{65.6} & \vbscore{36.6} & \vbscore{28.4} & \vbscore{39.0} \\
\quad + delegate ($<$1\% delegated)
  & \vbscore{89.0} & \vbscore{58.8} & \vbscore{59.8} & \vbscore{37.4}
  & \vbscore{41.4} & \vbscore{64.9} & \vbscore{35.7} & \vbscore{29.2} & \vbscore{38.7} \\
\model-4B
  & \vbscore{95.8} & \vbscore{64.2} & \vbscore{63.6} & \vbscore{43.6}
  & \vbscore{47.4} & \vbscore{71.0} & \vbscore{47.0} & \vbscore{38.2} & \vbscore{47.2} \\
\quad + delegate (\vbscore{57.3}\% delegated)
  & \vbscore{99.4} & \vbscore{68.8} & \vbscore{65.0} & \vbscore{59.3}
  & \vbscore{44.6} & \vbscore{76.7} & \textbf{\vbscore{65.2}} & \vbscore{73.9} & \vbscore{59.5} \\
\oursrow \textbf{\model-9B}
  & \vbscore{98.7} & \textbf{\vbscore{72.2}} & \vbscore{70.2} & \vbscore{57.0}
  & \textbf{\vbscore{52.8}} & \vbscore{76.9} & \vbscore{53.9} & \vbscore{53.2} & \vbscore{56.7} \\
\quad + delegate (\vbscore{44.0}\% delegated)
  & \textbf{\vbscore{99.6}} & \textbf{\vbscore{72.2}} & \textbf{\vbscore{72.4}} & \textbf{\vbscore{66.7}}
  & \vbscore{50.9} & \textbf{\vbscore{84.0}} & \vbscore{57.5} & \textbf{\vbscore{75.7}} & \textbf{\vbscore{67.2}} \\
\bottomrule
\end{tabular}
\end{adjustbox}
\par\smallskip
{\footnotesize\raggedright Scores and rates are rounded for display. Delegation rates pool all 5,410 questions across both benchmarks.\par}
\end{table}

\subsection{Tool Calling Ability (FDB~v3, $\tau$-Voice, and $\tau$-Voice~2.0)}
\label{sec:exp-tools}

\begin{figure}[t]
\centering
\includegraphics[width=0.92\linewidth]{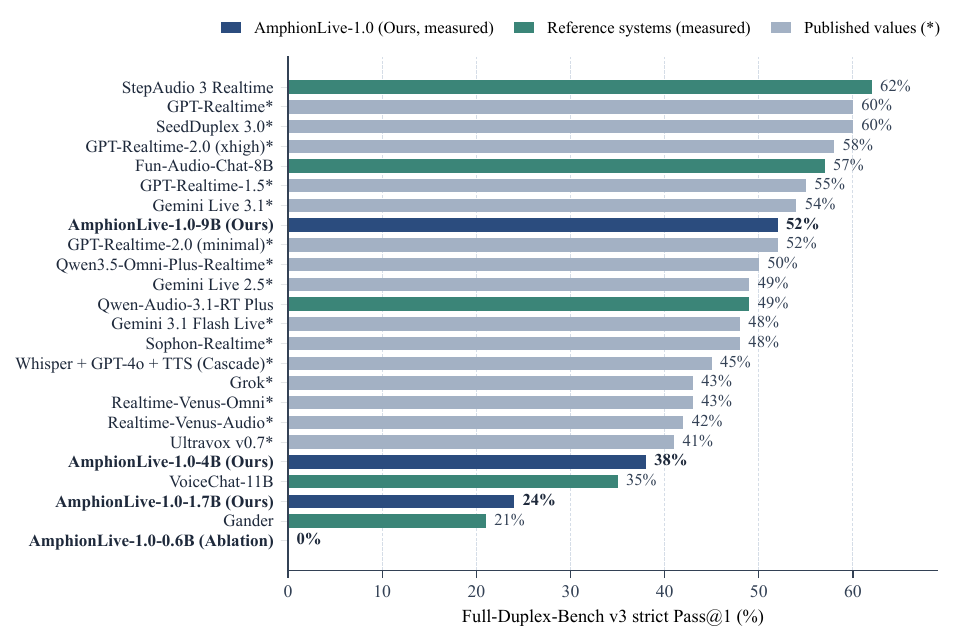}
\caption{Full-Duplex-Bench~v3 strict Pass@1 (\%) on 100 disfluent spoken tool requests under the official GPT-4o judge. Asterisks ($*$) mark published values.}
\label{fig:fdb3}
\end{figure}

\paragraph{Leading open-weight standalone tool calling.}
Across both FDB~v3 (Figure~\ref{fig:fdb3}) and standalone $\tau$-Voice (Table~\ref{tab:tau-release})---where the voice
frontend invokes all domain tools directly without a backend agent---\model-9B leads all evaluated open full-duplex
models. On FDB~v3, \model-9B reaches \textbf{52\%} strict Pass@1 under the official GPT-4o
judge---surpassing VoiceChat-11B (35\%), Realtime-Venus-Audio (42\%), Whisper+GPT-4o+TTS cascade (45\%), and
Qwen-Audio-3.1-RT Plus (49\%), and sitting between Gemini Live~2.5 (49\%) and Gemini Live~3.1 (54\%).
Gander scores 21\% under standalone frontend tool calling. On $\tau$-Voice,
\model-9B achieves \textbf{23.4\%} overall pass@1, outperforming Fun-Audio-Chat-8B (19.1\%) and every other open-weight
baseline (4.0--13.3\%), with gains concentrated in multi-step retail (21.1\%) and telecom (18.4\%) where non-tool models
collapse near 0\%. A normally completed call can pass 24 of the 50 airline tasks without a domain tool call.
In 23 of these tasks, the initial database already matches the target and the scorer requires no specific answer.
The remaining task requires the correct baggage allowance. Of the 23 airline tasks that \model-0.6B passed, it completed 13 without calling a tool.

At the same time, Table~\ref{tab:tau-release} highlights a clear limitation of our current standalone
frontend relative to frontier closed APIs: on a 100-task subset evaluated under hosted API credit limits,
Qwen-Audio-3.1-RT Plus reaches \textbf{70.0\%} first-call pass@1 (95.1\% on telecom). Because \dataset is weighted
heavily toward delegation rather than long multi-turn standalone tool chains, our 9B frontend still lags larger
commercial systems on complex multi-step policy adherence without a backend---which directly motivates pairing it with
a backend agent on $\tau$-Voice~2.0.

\paragraph{Strong scaling with Thinker size and backend delegation.}
Tool-calling accuracy scales sharply from 0.6B to 9B on both FDB~v3 (0\% $\rightarrow$ 24\% $\rightarrow$ 38\%
$\rightarrow$ 52\%) and standalone $\tau$-Voice (10.4\% $\rightarrow$ 11.5\% $\rightarrow$ 14.7\% $\rightarrow$ 23.4\%).
On the same 278-task suite, allowing \model-9B to delegate alongside direct tool calls raises its score from 23.4\%
to 24.1\% (Appendix~\ref{app:tau-delegate}). On the 99 matched $\tau$-Voice~2.0 tasks, mean pass@1 across the three domains
is 67.8\% for GPT-Live-1, \textbf{51.6\%} for \model-9B, and 15.8\% for VoiceChat-11B.
Table~\ref{tab:aa-tau} also reports published system-level results under the Artificial Analysis protocol.

\begin{table}[t]
\centering
\small
\setlength{\tabcolsep}{4pt}
\caption{$\tau$-Voice pass@1 (\%) across 278 English tasks under standalone tool calling without a backend.}
\label{tab:tau-release}
\begin{tabular}{@{}lrrrr@{}}
\toprule
System & Airline & Retail & Telecom & Overall \\
\midrule
\multicolumn{5}{@{}l}{\textit{Closed realtime API (100-task subset)}$^{\ast}$} \\
Qwen-Audio-3.1-RT Plus$^{\ast}$ & \textbf{61.1} & \textbf{48.8} & \textbf{95.1} & \textbf{70.0} \\
\midrule
\multicolumn{5}{@{}l}{\textit{Open-weight reference systems (278 tasks)}} \\
Fun-Audio-Chat-8B & 26.0 & \textbf{15.8} & \textbf{19.3} & \textbf{19.1} \\
Gander & 40.0 & 6.1 & 8.8 & 13.3 \\
Freeze-Omni & 44.0 & 5.3 & 3.5 & 11.5 \\
PersonaPlex-7B & \textbf{46.0} & 5.3 & 1.8 & 11.2 \\
MiniCPM-o~4.5 & 42.0 & 6.1 & 0.0 & 10.1 \\
Realtime-Venus-Audio & 38.0 & 4.4 & 0.0 & 8.6 \\
VoiceChat-11B & 18.0 & 0.9 & 0.9 & 4.0 \\
\midrule
\model-0.6B & \textbf{46.0} & 5.3 & 0.0 & 10.4 \\
\model-1.7B & \textbf{46.0} & 5.3 & 2.6 & 11.5 \\
\model-4B & 44.0 & 7.9 & 8.8 & 14.7 \\
\oursrow \textbf{\model-9B} & 40.0 & \textbf{21.1} & \textbf{18.4} & \textbf{23.4} \\
\bottomrule
\end{tabular}
\par\smallskip
{\footnotesize\raggedright $^{\ast}$Due to API credit limits, Qwen-Audio-3.1-RT Plus was evaluated on a 100-task subset (18 airline, 41 retail, 41 telecom). All other systems were evaluated on the full 278 tasks.\par}
\end{table}

\begin{table}[t]
\centering
\small
\setlength{\tabcolsep}{4pt}
\caption{$\tau$-Voice~2.0 pass@1 (\%), averaged over airline, retail, and telecom. In our measured runs, each frontend model is given only the \op{delegate} tool, while all domain tools are exposed exclusively to the backend agent.}
\label{tab:aa-tau}
\begin{tabular}{@{}lrrrr@{}}
\toprule
System & Airline & Retail & Telecom & Mean \\
\midrule
\multicolumn{5}{@{}l}{\textit{Published Artificial Analysis leaderboard}$^{\dagger}$} \\
Grok Voice 3.0 & -- & -- & -- & \textbf{71.6} \\
GPT-Live-1 (Sol, low) & -- & -- & -- & 59.3 \\
Qwen Audio 3.0 Realtime Plus & -- & -- & -- & 54.6 \\
Eleven Realtime v1 Mini & -- & -- & -- & 46.8 \\
Qwen Audio 3.0 Realtime Flash & -- & -- & -- & 35.9 \\
Gemini 3.8 Live & -- & -- & -- & 30.1 \\
\midrule
\multicolumn{5}{@{}l}{\textit{Our test (delegation, DeepSeek backend)}} \\
GPT-Live-1 (client delegation) & \textbf{64.7} & \textbf{57.6} & \textbf{81.3} & \textbf{67.8} \\
VoiceChat-11B & 38.2 & 6.1 & 3.1 & 15.8 \\
\oursrow \textbf{\model-9B} & 52.9 & 42.4 & 59.4 & 51.6 \\
\bottomrule
\end{tabular}
\par\smallskip
{\footnotesize\raggedright $^{\dagger}$Leaderboard accessed 8 December 2026~\citep{artificialanalysis_speech_leaderboard2026} (3-trial mean; GPT-5.5 caller, ElevenLabs TTS; GPT-Live-1 delegates to Sol~\citep{artificialanalysis_speech_methodology2026}, while internal delegation for other listed APIs is undisclosed). Our test runs 1 trial on 99 matched tasks (GPT-4o caller, Kokoro-82M TTS, shared DeepSeek V4.1 Flash backend).\par}
\end{table}

\subsection{Ablations and Training Studies}
\label{sec:exp-ablations}
\label{sec:exp-yield}
\label{sec:exp-latency-targets}
\label{sec:exp-studies}

\begin{figure}[t]
\centering
\includegraphics[width=0.78\linewidth]{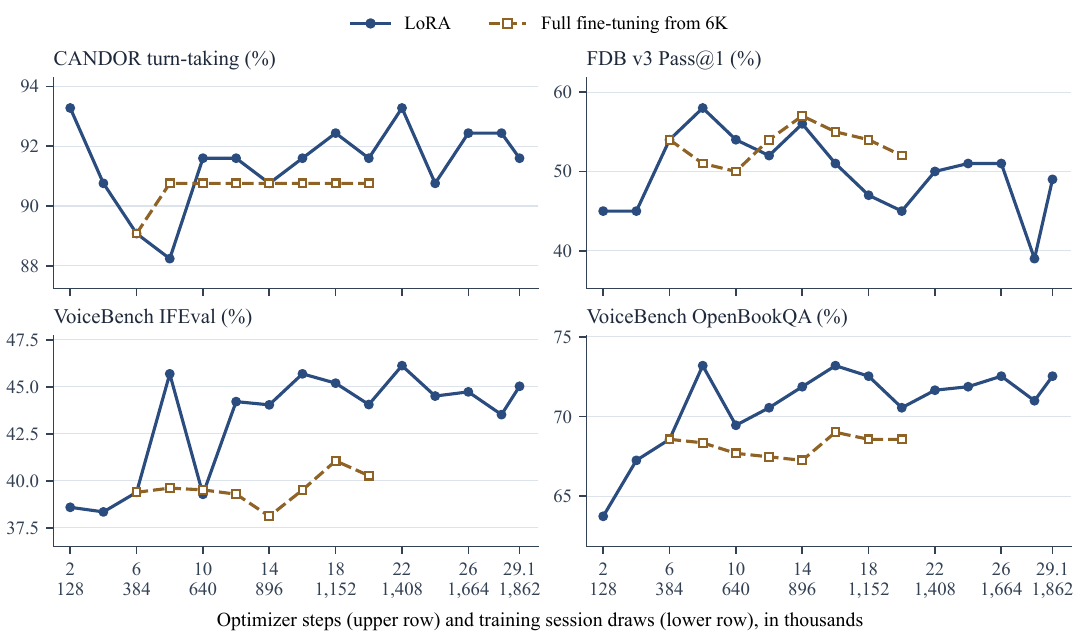}
\caption{9B checkpoint performance comparing continued LoRA and full fine-tuning branched from step 6K.}
\label{fig:v43-lora-fullft}
\end{figure}

\paragraph{LoRA preserves base text intelligence and matches full fine-tuning.}
Comparing continued rank-64 LoRA against full fine-tuning branched at step 6K (Figure~\ref{fig:v43-lora-fullft}), both
achieve identical CANDOR turn-taking (108/119) while LoRA retains stronger instruction-following and reasoning scores
(44.05 vs.\ 40.27 IFEval and 70.55 vs.\ 68.57 OpenBookQA at 20K). Evaluated directly on written inputs with no audio
(Table~\ref{tab:text-ability}), the released \model-9B Thinker preserves its MiMo-V2.6-Distill-Qwen-9B backbone's
knowledge (OpenBookQA 86.59 $\rightarrow$ 88.35, MMSU 75.57 $\rightarrow$ 75.70) and lifts typed FDB~v3 Pass@1 from
51\% to 60\%, with only a small drop on length-heavy IFEval (69.89 $\rightarrow$ 64.52).

\paragraph{Turn-start and yield delay targets.}
The released 9B uses 720/1040\,ms targets and records 1.00\,s mean turn latency and 0.99\,s mean stop latency
(Tables~\ref{tab:fdb10} and~\ref{tab:fdb15}). In separate replays, the 560/560\,ms and 560/720\,ms settings show
shorter turn and stop latencies alongside more cut-ins and backchannel yields (Table~\ref{tab:yield-head-ablation}).

\paragraph{Direct audio and null-vector ($h_{\text{null}}$) substitution unlock barge-ins during active writing.}
Because the Thinker writes far faster than speech plays, 98.7\% of validation interruptions fall on \op{PAD} frames and
only 1.3\% on active \op{TEXT} frames. Table~\ref{tab:yield-null} ablates the two design choices of our yield decision
head on 32 matched \op{TEXT}/\op{PAD} interruption pairs: reading Thinker hidden states alone fails to detect
interruptions (0/32 \op{TEXT}, 2/32 \op{PAD}); adding direct user audio solves post-writing \op{PAD} barge-ins (28/32)
but still misses early \op{TEXT}-frame interruptions (6/32); training with hidden-state dropout and substituting
$h_{\text{null}}$ on \op{TEXT} frames lifts \op{TEXT} detection to \textbf{25/32} (0/32 false fires on silence) while
preserving \op{PAD} detection at 28/32.

\begin{table}[t]
\centering
\small
\caption{Text ability of the released \model-9B Thinker and its text backbone on written input (0--100).}
\label{tab:text-ability}
\begin{tabular}{@{}lrrr@{}}
\toprule
Benchmark (items) & MiMo-V2.6-Distill-Qwen-9B & \model-9B & $\Delta$ \\
\midrule
IFEval (345) & \textbf{69.89} & 64.52 & $-5.37$ \\
OpenBookQA (455) & 86.59 & \textbf{88.35} & $+1.76$ \\
MMSU (3,074) & 75.57 & \textbf{75.70} & $+0.13$ \\
FDB~v3 Pass@1 (100) & 51 & \textbf{60}$^{\ast}$ & $+9$ \\
\bottomrule
\end{tabular}
\par\smallskip
{\footnotesize\raggedright Rule-based scoring on VoiceBench text splits; FDB~v3 uses the DeepSeek judge on gold text ($^{\ast}$typed into a live session).\par}
\end{table}

\begin{table}[t]
\centering
\small
\setlength{\tabcolsep}{3.5pt}
\caption{Evaluation of supervised turn-start and yield delay targets on \model-9B.}
\label{tab:yield-head-ablation}
\begin{adjustbox}{max width=\linewidth}
\begin{tabular}{@{}lrrrrrrr@{}}
\toprule
 & \multicolumn{3}{c}{FDB~v1.0 turn-taking} & \multicolumn{2}{c}{FDB~v1.5 interruption} & \multicolumn{2}{c}{FDB~v1.5 backchannel} \\
\cmidrule(lr){2-4}\cmidrule(lr){5-6}\cmidrule(lr){7-8}
Turn start / yield (ms) & Latency (s) $\downarrow$ & Timely take (\%) $\uparrow$ & Early cut-in (\%) $\downarrow$ & Resp.\ (\%) $\uparrow$ & Stop (s) $\downarrow$ & Resu.\ (\%) $\uparrow$ & Yields $\downarrow$ \\
\midrule
\oursrow 720 / 1040 (released) & 1.00 & \textbf{97.5} & \textbf{4.2} & 88.0 & 0.99 & 92.9 & \textbf{2/98} \\
\midrule
\multicolumn{8}{@{}l}{\textit{Shorter-target replays}} \\
560 / 560 & 0.97 & 89.1 & 9.2 & 88.5 & \textbf{0.68} & \textbf{96.9} & 13/98 \\
560 / 720 & \textbf{0.93} & 88.2 & 10.1 & \textbf{90.5} & 0.71 & 94.9 & 4/98 \\
\bottomrule
\end{tabular}
\end{adjustbox}
\par\smallskip
{\footnotesize\raggedright The released row uses the runs in Tables~\ref{tab:fdb10} and~\ref{tab:fdb15}. In FDB~v1.5, the released row uses a 2.5\,s reply fallback and the shorter-target replays use 1.6\,s.\par}
\end{table}

\begin{table}[t]
\centering
\small
\caption{Yield decision head design ablation on 32 matched \op{TEXT}/\op{PAD} interruption pairs.}
\label{tab:yield-null}
\begin{tabular}{@{}lcc@{}}
\toprule
Yield decision head design & \op{TEXT} detected & \op{PAD} detected \\
\midrule
Linear head on $h_t$ (no direct audio) & 0/32 & 2/32 \\
Direct-audio head, real $h_t$ & 6/32 & \textbf{28/32} \\
\oursrow \textbf{+ hidden-state dropout \& $h_{\text{null}}$ on \op{TEXT} (chosen)} & \textbf{25/32} & \textbf{28/32} \\
\bottomrule
\end{tabular}
\end{table}

\section{Related Work}
\label{sec:related}

\paragraph{Full-duplex and interaction models.}
Early spoken dialogue models generated both channels of a conversation from discrete units learned on Fisher~\citep{nguyen2023dgslm}. Moshi~\citep{defossez2024moshi} models the user and assistant streams in parallel on an 80\,ms clock, SyncLLM~\citep{veluri2024syncllm} synchronizes an LLM with real time, and OmniFlatten~\citep{zhang2024omniflatten} flattens both streams into one token sequence. Freeze-Omni~\citep{freezeomni2024} keeps a frozen LLM and adds a 160\,ms chunked duplex state predictor, while MiniCPM-o~4.5~\citep{cui2026minicpm}, SeedDuplex~\citep{seeduplex2026}, BayLing-Duplex~\citep{BayLing-Duplex}, Fun-Audio-Chat~\citep{funaudiochat2025}, PersonaPlex~\citep{personaplex2026}, and Haru-4B~\citep{haru4b2026} train native speech or full-duplex models. NemotronLabs VoiceChat-11B~\citep{voicechat2026} and Sophon-Realtime~v1 (32B)~\citep{sophonrealtime2026} add speech-native tool calling, while Higgs Realtime Duplex~\citep{higgsduplex2026} scales multimodal 160\,ms chunked full-duplex interaction to a 45B MoE model alongside commercial APIs~\citep{gptrealtime2025,qwen_audio_realtime_2026,stepaudio3realtime2026}. GPT-4o~\citep{hurst2024gpt4o} handles voice inside one model in discrete turns, whereas GPT Live~\citep{openai2026gptlive,openai_gpt_live_system_card_2026} pairs a full-duplex voice frontend with a larger background model for search, reasoning, and multi-step tool use. \emph{Interaction models}---pioneered by Thinking Machines Lab~\citep{thinkingmachines2026interactionmodels} and pursued by Gander~\citep{gander2026}, Realtime-Venus~\citep{venus2026}, Sophon-Realtime~v1 (32B variant), and Higgs Realtime Duplex---generalize this frontend--backend delegation split. Table~\ref{tab:systems} contrasts these systems with \model: whereas existing open-weight systems release weights without public delegation data, \model starts from a text LLM and releases its dataset, model suite (1.7B, 4B, and 9B), and runtime harness.

\providecommand{\cmpyes}{\ding{51}}
\providecommand{\cmpno}{\textcolor{jSlate}{\ding{55}}}
\providecommand{\cmpns}{\textcolor{jSlate}{--}}
\begin{table}[t]
\centering
\small
\setlength{\tabcolsep}{2.8pt}
\caption{Overview of full-duplex speech and interaction models. Citations are provided in the text.}
\label{tab:systems}
\begin{adjustbox}{max width=\linewidth}
\begin{tabular}{@{}llllcc lll@{}}
\toprule
System & Sizes & Init. from & Arch.\ \& resolution & Deleg. & Tools & Training scale & Open release & Harness \\
\midrule
Moshi & 7B & Text LLM & Parallel, 80\,ms & \cmpno & \cmpno & 7M\,h + 20k\,h & Weights only & \cmpno \\
Freeze-Omni & 7B & Text LLM & Parallel, 160\,ms VAD & \cmpno & \cmpno & 113k\,h, 8 GPUs & Weights only & \cmpno \\
PersonaPlex & 7B & Moshi & Parallel, 80\,ms & \cmpno & \cmpno & Fine-tuned Moshi & Weights only & \cmpno \\
Haru-4B & 4B & Text LLM & Parallel, 133\,ms & \cmpno & \cmpno & 40M\,h & Weights only & \cmpno \\
Fun-Audio-Chat & 8B, 30B & Text LLM & Turn-based, VAD & \cmpno & \cmpyes & \cmpns & Weights only & \cmpno \\
MiniCPM-o~4.5 & 9B & Multimodal LLM & Chunk, 1\,s & \cmpno & \cmpno & \cmpns & Weights only & \cmpno \\
BayLing-Duplex & 9B & GLM-4-Voice & Interleaved, 800\,ms & \cmpno & \cmpno & 400k examples & Weights, inference & \cmpno \\
VoiceChat-11B & 11B & Text LLM & Parallel, 80\,ms & \cmpno & \cmpyes & $\sim$550k\,h audio & Weights only & \cmpno \\
\midrule
Thinking Machines Lab & 276B (A12B) & From scratch & Chunk, 200\,ms & \cmpyes & \cmpyes & \cmpns & Closed & \cmpns \\
Sophon-Realtime~v1 & 4B, 32B & Multimodal LLM & Parallel & \cmpyes(32B) & \cmpyes(32B) & \cmpns & Weights only & \cmpno \\
Realtime-Venus & 9B & MiniCPM-o & Chunk, 1\,s & \cmpyes & \cmpyes & \cmpns & Weights only & \cmpno \\
Gander & 9B & MiniCPM-o & Chunk, 1\,s & \cmpyes & \cmpyes & 2.7M examples & Weights, harness & Gander CLI \\
Higgs Realtime Duplex & 45B MoE & \cmpns & Chunk, 160\,ms & \cmpyes & \cmpyes & $\sim$2T tokens & Closed & \cmpno \\
StepAudio~3 Realtime & 196B (A11B) & Text LLM & Chunk, 320\,ms & \cmpyes & \cmpyes & \cmpns & Closed & \cmpno \\
Qwen-Audio-3.1-RT Plus & \cmpns & \cmpns & \cmpns & \cmpyes & \cmpyes & \cmpns & Closed & Qwen Audio Agent CLI, desktop \\
\midrule
\oursrow \textbf{\model (Ours)} & \textbf{1.7B--9B} & \textbf{Text LLM} & \textbf{Parallel, 80\,ms} & \cmpyes & \cmpyes & \textbf{46.5k\,h, 8 GPUs} & \textbf{Data, weights, harness} & \textbf{\stack for DSH, Codex, ...} \\
\bottomrule
\end{tabular}
\end{adjustbox}
\end{table}

\suppressfloats[t]
\providecommand{\cmprot}[1]{\rotatebox{75}{#1}}
\providecommand{\cmpyes}{\ding{51}}
\providecommand{\cmpno}{\textcolor{jSlate}{\ding{55}}}
\providecommand{\cmpnat}{\textcolor{jSlate}{$\circ$}}
\providecommand{\cmpns}{\textcolor{jSlate}{--}}
\begin{table}[t]
\centering
\small
\setlength{\tabcolsep}{2.6pt}
\caption{A comparison of spoken dialogue datasets for full-duplex and interaction models. Citations for all datasets are provided in the text.}
\label{tab:compare}
\begin{adjustbox}{max width=\linewidth}
\begin{tabular}{@{}lllcc|cccc|ccc|l@{}}
\toprule
& & & & & \multicolumn{4}{c|}{Conversational timing} & \multicolumn{3}{c|}{Delegation} & \\
Dataset & Source & Size & Languages & \cmprot{Duplex} & \cmprot{Turn-taking} & \cmprot{Interruption} & \cmprot{Backchannel} & \cmprot{Mid-turn pause} & \cmprot{Delegation} & \cmprot{Text injection} & \cmprot{Tool use} & Open-sourced \\
\midrule
Switchboard & recorded & 260\,h & English & \cmpyes & \cmpnat & \cmpnat & \cmpnat & \cmpnat & \cmpno & \cmpno & \cmpno & data \\
Fisher & recorded & 2k\,h & English & \cmpyes & \cmpnat & \cmpnat & \cmpnat & \cmpnat & \cmpno & \cmpno & \cmpno & data \\
CANDOR & recorded & 850\,h & English & \cmpyes & \cmpnat & \cmpnat & \cmpnat & \cmpnat & \cmpno & \cmpno & \cmpno & data \\
otoSpeech & recorded & 280\,h & English & \cmpyes & \cmpnat & \cmpnat & \cmpnat & \cmpnat & \cmpno & \cmpno & \cmpno & data \\
DuplexChat & podcasts & 415k\,h & English, Japanese & \cmpyes & \cmpnat & \cmpnat & \cmpnat & \cmpnat & \cmpno & \cmpno & \cmpno & pipeline \\
Seamless Interaction & recorded & 4k\,h & English & \cmpyes & \cmpnat & \cmpnat & \cmpnat & \cmpnat & \cmpno & \cmpno & \cmpno & data \\
DuplexConv & recorded & 2.1k\,h & Chinese & \cmpyes & \cmpnat & \cmpnat & \cmpnat & \cmpnat & \cmpno & \cmpno & \cmpno & data \\
HumDial & acted scripts & 100\,h & Chinese, English & \cmpyes & \cmpyes & \cmpyes & \cmpyes & \cmpyes & \cmpno & \cmpno & \cmpno & test data \\
\midrule
InstructS2S & synthetic & 200k pairs & English & \cmpno & \cmpno & \cmpno & \cmpno & \cmpno & \cmpno & \cmpno & \cmpno & data \\
VoiceAssistant-400K & synthetic & 400k pairs & English & \cmpno & \cmpno & \cmpno & \cmpno & \cmpno & \cmpno & \cmpno & \cmpno & data \\
FlexiSLM-Data & synthetic & 14.8k\,h & English & \cmpno & \cmpno & \cmpno & \cmpno & \cmpno & \cmpno & \cmpno & \cmpno & data \\
\midrule
Moshi & synthetic & 20k\,h & English & \cmpyes & \cmpyes & \cmpns & \cmpyes & \cmpns & \cmpno & \cmpno & \cmpno & model \\
LLM-DM (Zhang et al.) & synthetic text & 12k dialogues & Chinese & \cmpno & \cmpyes & \cmpyes & \cmpyes & \cmpyes & \cmpno & \cmpno & \cmpno & pipeline \\
Behavior-SD & synthetic & 2.2k\,h & English & \cmpyes & \cmpyes & \cmpyes & \cmpyes & \cmpyes & \cmpno & \cmpno & \cmpno & data \\
InteractSpeech & mixed & 150\,h & English & \cmpyes & \cmpyes & \cmpyes & \cmpyes & \cmpyes & \cmpno & \cmpno & \cmpno & \cmpno \\
Fun-Audio-Chat & synthetic & \cmpns & \cmpns & \cmpyes & \cmpyes & \cmpyes & \cmpyes & \cmpns & \cmpno & \cmpno & \cmpno & model \\
DuplexGen & synthetic & 1.6k\,h & English & \cmpyes & \cmpyes & \cmpns & \cmpyes & \cmpns & \cmpno & \cmpno & \cmpno & data \\
DuplexDrama & synthetic & 2k\,h & Chinese, English & \cmpyes & \cmpyes & \cmpyes & \cmpyes & \cmpyes & \cmpno & \cmpno & \cmpno & \cmpno \\
Agentic-DuplexGen & synthetic & 3\,h & \cmpns & \cmpyes & \cmpyes & \cmpyes & \cmpyes & \cmpns & \cmpno & \cmpno & \cmpno & data \\
MultiTalk & synthetic & 57.6k\,h & Chinese, English & \cmpyes & \cmpyes & \cmpyes & \cmpyes & \cmpyes & \cmpno & \cmpno & \cmpno & data \\
VoiceChat & synthetic & $\sim$79k\,h & English & \cmpyes & \cmpyes & \cmpyes & \cmpyes & \cmpns & \cmpno & \cmpns & \cmpyes & model \\
Gander & synthetic & 2.7M examples & Chinese, English & \cmpno & \cmpyes & \cmpyes & \cmpyes & \cmpns & \cmpyes & \cmpns & \cmpyes & \cmpno \\
Realtime-Venus-Audio & synthetic & 190k examples & Chinese, English & \cmpyes & \cmpyes & \cmpyes & \cmpyes & \cmpyes & \cmpyes & \cmpns & \cmpyes & model \\
\midrule
\oursrow \textbf{\dataset} & synthetic & \textbf{55.8k\,h, 2.42M sessions} & \textbf{10 languages} & \cmpyes & \cmpyes & \cmpyes & \cmpyes & \cmpyes & \cmpyes & \cmpyes & \cmpyes & \textbf{data} \\
\bottomrule
\end{tabular}
\end{adjustbox}
\end{table}

\paragraph{Two-channel conversation data.}
Recorded human conversations are naturally full-duplex. Telephone corpora such as Switchboard~\citep{godfrey1992switchboard} and Fisher~\citep{cieri2004fisher}, video-chat conversations in CANDOR~\citep{candor2023}, and the two-speaker recordings of otoSpeech~\citep{otospeech2025} keep each speaker on a separate channel, and DuplexChat~\citep{duplexchat2026} separates two-speaker podcast dialogue into one channel per speaker at a scale of 415k hours. Seamless Interaction~\citep{seamlessinteraction2025} records more than 4,000 hours of face-to-face English conversation with video and one microphone per participant, DuplexConv~\citep{duoconv2026} releases 2,000 hours of naturally occurring Chinese conversation labeled for overlaps, backchannels, interruptions, and pauses, and the HumDial challenge~\citep{humdial2026} has actors perform LLM-written scripts with interruption and rejection scenarios in about 100 hours of two-channel Chinese and English speech. Such data teaches natural timing, but its interaction phenomena occur as they happen rather than in controlled amounts, and it contains no assistant that answers requests, delegates work, or uses tools.

Synthetic speech-to-speech data for assistants, such as InstructS2S~\citep{fang2024llamaomni}, VoiceAssistant-400K~\citep{xie2024miniomni}, and FlexiSLM-Data~\citep{flexislm2026}, scales to millions of pairs but is turn-based and mostly single-turn. Synthetic full-duplex corpora add full-duplex behavior in multi-turn exchanges: Behavior-SD~\citep{behaviorsd2025} renders 2.2k hours of dialogues with backchannels, interruptions, and fillers on two channels; InteractSpeech~\citep{interactspeech} combines 112 hours of synthetic and 38 hours of real dialogue annotated for backchannels, interruptions, gaps, and pauses; DuplexGen~\citep{duplexgen2026} calibrates an LLM's turn-taking decisions against human preferences in six scenarios; DuplexDrama~\citep{duplexdrama2026} scripts expressive bilingual dialogues of more than 2,000 hours with interruptions, backchannels, and incomplete turns; Agentic-DuplexGen~\citep{agenticduplexgen2026} lets two duplex models perform an LLM script so that overlaps emerge from their interaction; MultiTalk~\citep{multitalk2026} releases 57.6k hours of synthetic bilingual dialogue with two to nine speakers, each on its own channel, with overlaps, backchannels, interruptions, and pauses; and \citet{zhang2025llmdm} generate full-duplex dialogue text with interruption, backchannel, and pause markers. Table~\ref{tab:compare} compares these corpora with \dataset.

\suppressfloats[t]
\begin{table}[t]
\centering
\scriptsize
\setlength{\tabcolsep}{4pt}
\caption{Comparison of voice harnesses. }
\label{tab:harness-comparison}
\begin{adjustbox}{max width=\linewidth}
\begin{tabular}{@{}lll@{}}
\toprule
Runtime & Supported voice frontends & Product form \\
\midrule
Qwen Audio Agent & Qwen Realtime, GPT-Live, Gemini Live, custom & CLI / Desktop / Web (13 ACP: Qwen Code, Codex, etc.) \\
Gander CLI & Gander 9B & CLI (2 ACP: Claude Code, Codex) \\
VoiceMode & ASR+TTS cascade & Plugin / MCP (Claude Code, MCP clients) \\
Pipecat & GPT-Live, Gemini Live, Nova Sonic, Ultravox, etc. & Python SDK (OpenClaw gateway) \\
\midrule
\oursrow \textbf{\stack} & \textbf{\model, GPT-Live, etc.} & \textbf{Plugin (Pi, Claude Code, Codex CLI, DSH) / Web } \\
\bottomrule
\end{tabular}
\end{adjustbox}
\end{table}

\paragraph{Delegation and tool-use data.}
Whereas two-channel conversational data consists solely of time-aligned user and assistant speech tracks, delegation and
tool-use data must additionally interleave non-speech events on the same clock: structured tool or delegation calls
(creating, steering, or canceling background tasks), asynchronous backend progress notes and final results arriving
mid-dialogue, and optional typed or pasted text and image inputs alongside continuous speech.
Realtime-Venus-Audio~\citep{venus2026} includes 100k speech-only duplex examples and 90k audio delegation examples that align conversational events, backend requests, and results on a shared timeline. NemotronLabs VoiceChat~\citep{voicechat2026} reports 72k hours of duplex chat and 7k hours of training conversations with direct function calls. Gander~\citep{gander2026} reports 320k examples of speech-driven delegation and 3.4k of tool-assisted reasoning in a 2.7M-example mixture with text assistant responses and flattened user input. The full training corpora for these three systems were unavailable at the time of writing. \dataset is, to our knowledge, the first public full-duplex corpus in which an always-on frontend delegates to a backend that reports in real time.

\paragraph{Voice harnesses.}
While a \emph{coding harness} (e.g., Claude Code, Codex CLI, Pi, or DeepSeek Harness) plans work and executes tools in the workspace, a \emph{voice harness} sits in front of it to manage continuous audio, barge-in, task delegation, and progress reporting (Table~\ref{tab:harness-comparison}). Existing systems bridge this gap in different ways: Pipecat~\citep{pipecat2026} provides a general Python SDK for custom voice pipelines rather than attaching to coding sessions; VoiceMode~\citep{voicemode2026} plugs into coding agents via MCP but relies on turn-based ASR--TTS cascades instead of full-duplex interaction models; and Qwen Audio Agent~\citep{qwen_audio_agent_2026} and Gander CLI~\citep{gander2026} connect voice frontends to coding backends from standalone wrapper CLIs or apps. In contrast, \stack integrates directly into existing coding harnesses as in-session plugins, keeping their native tools and permissions intact while sharing a single voice orchestrator and provider layer across hosts (Section~\ref{sec:harness}).

\paragraph{Benchmarks.}
Full-Duplex-Bench~v1.0~\citep{fullduplexbench_v1} measures pause handling, backchanneling, turn-taking, and user interruption; v1.5~\citep{fullduplexbench_v15} measures behavior under overlapping speech (interruptions, backchannels, talking to others, and background speech); v2~\citep{fullduplexbench_v2} evaluates multi-turn duplex dialogue with an automated examiner; and v3~\citep{fullduplexbench_v3} evaluates multi-step tool use under real-world disfluency. VoiceBench~\citep{voicebench2025}, OpenAudioBench~\citep{li2025openaudiobench}, and $\tau$-Voice~\citep{tauvoice2026} evaluate spoken knowledge, reasoning, and instruction following.

\section{Conclusion}
\label{sec:conclusion}

We have presented \stack, an open-source full-duplex voice interaction agent uniting data, models, and an in-session
coding-agent harness: \textbf{\dataset} (55.8k generated hours of two-channel dialogue with multilingual delegation,
tool use, and interleaved speech and text), the \textbf{\model} suite (1.7B, 4B, and 9B Thinker--Talker frontends
adapted from public text LLMs via lightweight LoRA on an 80\,ms clock), and the \textbf{\stack harness} integrating
directly into DeepSeek Harness (DSH), Pi, Codex CLI, and Claude Code. Across full-duplex turn-taking, spoken knowledge,
and tool-calling evaluations, \model-9B pushes the open-source full-duplex frontier closer to closed commercial
systems---combining low-latency, disciplined turn-taking and barge-in handling with preserved text-backbone
intelligence and leading tool use among open full-duplex models.

\paragraph{Limitations and ongoing work.}
Several gaps remain for future releases. First, synthetic pause timing still leaves higher pause take-over on recorded
human dialogue (39.8\% on CANDOR vs.\ 13.1\% on synthetic pauses; we discuss data bias and the synthetic--real gap in
Appendix~\ref{sec:analysis}).
Second, rejecting irrelevant overlapping speech remains challenging: \model-9B still responds to 88.0\% of side-talk
and 80.0\% of background-speech clips on Full-Duplex-Bench~v1.5, and its interruption stop latency (0.99\,s) trails
Qwen-Audio-3.1-RT Plus, Freeze-Omni, Fun-Audio-Chat-8B, PersonaPlex-7B, and VoiceChat-11B. Third, while \model-9B leads
evaluated open full-duplex systems on tool calling and spoken QA, larger closed commercial APIs and turn-based models
remain ahead---especially on complex tool-use benchmarks such as standalone $\tau$-Voice (Qwen-Audio-3.1-RT Plus at
70.0\% on a 100-task subset vs.\ 23.4\% for \model-9B), $\tau$-Voice~2.0 (Grok Voice~3.0, GPT-Live-1, and
Qwen Audio~3.0 Realtime Plus), and Full-Duplex-Bench~v3 (StepAudio~3 Realtime at 62\%, published SeedDuplex~3.0 at 60\%,
GPT-Realtime, Gemini Live~3.1, and Fun-Audio-Chat-8B at 57\%), as well as select spoken-knowledge splits
(Qwen-Audio-3.1-RT Plus and Fun-Audio-Chat-8B).

Fourth, our curation of tool-use data gives the frontend limited practice choosing a client tool when no backend is
available; in addition, the model occasionally invokes \op{delegate} even when it is omitted from the tool list
alongside other tools, partly because our standalone tool-use partition is relatively small. On
Full-Duplex-Bench~v3, \model-9B called \op{delegate} on 4 of 100 standalone requests despite having the required
tools, causing those tool calls to fail. Because the majority of our data is delegation-focused, we recommend
experiencing our demos with a backend LLM connected.

Fifth, delegation can lose information at both the handoff and the spoken reply. A misheard term can change
the request sent to the backend, and our model mishears more often in Chinese than in English, partly because the
underlying Nemotron streaming encoder is strongest in English. We expect this to improve with more capable, fine-tuned
streaming ASR encoders.

We hope releasing the full \stack stack openly provides a
reproducible foundation for closing these gaps and scaling full-duplex voice interaction agents further.

{\raggedright\bibliography{ref}}

\clearpage
\appendix
\section{Author Contributions}
\label{app:contributions}

\textbf{Jiaqi Li} coordinated the project, constructed most of \dataset, trained and iterated the \model model suite, ran the primary benchmark evaluations, optimized inference and web demo, and wrote this technical report.
\textbf{Yutong Bian} contributed to bilingual delegation data generation and acoustic augmentation, explored chunk-interleaved full-duplex architectures, implemented core components and the Pi integration of the \stack harness, and assisted with baseline evaluations.
\textbf{Yanglin Zhang} trained the TTS model adopted as the Talker module and developed TTS features for future releases.
\textbf{Zihao Wang} contributed to tool-calling data construction, conducted $\tau$-Voice evaluations, and developed and refined the DeepSeek Harness and Codex integrations as well as repository documentation.
\textbf{Luoyuan Zhang} motivated interleaved speech-and-text input, implemented the Claude Code integration in the \stack harness, and enabled SGLang and macOS inference.
\textbf{Wancheng Niu} and \textbf{Junjie Ma} built and iterated the interactive web demo.
\textbf{Yingda Shen} contributed to technical discussions, coding-agent demo design, and repository integrations.
\textbf{Yuxiang Wang} contributed regularly to technical discussions and insights on full-duplex interaction models.
\textbf{Zhizheng Wu} supervised the project and strongly supported \stack's open-source release.

\section{Cost of Constructing \dataset}
\label{app:cost}

DeepSeek V4.1 Flash writes all delegation scripts with the system prompt in Appendix~\ref{app:writer-prompt}; Table~\ref{tab:cost-llm} lists its token usage. The total API cost is around 1k US dollars. We ran all requests during off-peak hours and turned the model's thinking off to cut the cost; we measured no noticeable drop in quality.

\begin{table}[h]
\centering
\small
\setlength{\tabcolsep}{3.5pt}
\caption{LLM token usage and cost per partition for delegation script generation.}
\label{tab:cost-llm}
\begin{adjustbox}{max width=\linewidth}
\begin{tabular}{@{}lrrrr@{}}
\toprule
Partition & Sessions & Input tok.\ (hit) & Output tok. & USD \\
\midrule
\pagent & 1.24M & 13.37B (90\%) & 0.863B & 753 \\
\ptool & 114K & 1.88B (87\%) & 0.137B & 124 \\
\bottomrule
\end{tabular}

\end{adjustbox}
\end{table}

\section{Frontend System Prompts}
\label{app:prompts}

AmphionLive selects the frontend prompt and tool schemas for each call. The schemas appear in a separate tool block.
The examples below use the English defaults. Chinese uses the same selection rules. Deployments can append
account-specific conversation guidelines.\footnote{See the released
\href{https://github.com/AmphionTeam/AmphionLive/blob/9c86cfa6fc35915fb1ca6da6fb58e283b1320fda/model_serving/config/serving_delegation_prompts_v5_1.json}{bilingual delegation prompt},
\href{https://github.com/AmphionTeam/AmphionLive/blob/9c86cfa6fc35915fb1ca6da6fb58e283b1320fda/model_serving/amphionlive1/layout.py}{prompt assembly code},
and \href{https://github.com/AmphionTeam/AmphionLive/blob/9c86cfa6fc35915fb1ca6da6fb58e283b1320fda/harness/hosts/web/app.js}{demo client}.}

\noindent\textbf{Connected backend.} The frontend can call \op{delegate} and any tools supplied by the client.
The box shows the base prompt, before the client appends scene or workspace guidance as saved memories.\par\nobreak
\begin{tcolorbox}[colback=gray!5, colframe=gray!30, boxrule=0.4pt, arc=1pt, fontupper=\small]
You are AmphionLive, a full-duplex voice agent developed by Amphion Team. You talk with the user; a background coding agent does the work in their workspace.\par
Use an available frontend tool when it directly and fully satisfies the user's request. Use delegate for workspace tasks, and for looking things up (the web, live or recent information, specific facts, or anything the user asks to search), when the available frontend tools cannot fully handle them. Follow each tool's description and input schema.\par
When the user says they will send you something, reply briefly and wait for it; call delegate only after it has arrived, and write [paste \#n] for typed or pasted text \#n.
\end{tcolorbox}

\noindent\textbf{Client tools without a backend.} A plain call with app controls enabled receives the prompt below.
The client supplies its tools and omits \op{delegate}. The server removes the instructions to hand off workspace
tasks, lookups, and pasted text. Games and websites insert their scene rules between the name and typed-text
memories, including any instruction that no computer is connected.\par\nobreak
\begin{tcolorbox}[colback=gray!5, colframe=gray!30, boxrule=0.4pt, arc=1pt, fontupper=\small]
You are AmphionLive, a full-duplex voice agent developed by Amphion Team. You talk with the user; a background coding agent does the work in their workspace.\par
Use an available frontend tool when it directly and fully satisfies the user's request. Follow each tool's description and input schema.\par\smallskip
Saved memories:\par
- Whenever the caller asks your name or who you are, including after an interruption, introduce yourself with “My name is AmphionLive” in English or “\zh{我叫}AmphionLive” in Chinese.\par
- Treat submitted text as a new user turn. Use the preceding request and give the full result. Translate, summarize or rewrite directly. Read app help only for a question about using this app. If the task is unclear, ask what to do with the text.
\end{tcolorbox}

\noindent\begin{minipage}{\linewidth}
\noindent\textbf{Tool-free Q\&A.} A plain call with both delegation and client tools disabled uses the following prompt.\par\nobreak
\begin{tcolorbox}[colback=gray!5, colframe=gray!30, boxrule=0.4pt, arc=1pt, fontupper=\small]
You are AmphionLive, a voice assistant developed by Amphion Team. You talk with the user and answer their questions directly.\par
Whenever the caller asks your name or who you are, including after an interruption, introduce yourself with “My name is AmphionLive” in English or “\zh{我叫}AmphionLive” in Chinese.
\end{tcolorbox}
\end{minipage}

\noindent\textbf{Store calls.} Each store supplies its own system prompt, including its role and menu or return
policy, and its own tools. Store calls omit \op{delegate} and \op{memory}. When app controls are enabled,
\op{change\_setting} is also available to switch scenes. To improve this scenario, our model has been fine-tuned on a small set of $\sim$20k samples of these calls with a store-call system prompt format, and a ``greet first'' instruction in the system prompt asks the model to speak first in the first turn. 

\section{Vocabulary by Role in Delegation Sessions}
\label{app:seeds}
\label{app:wordcloud}

\begin{figure}[H]
\centering
\begin{subfigure}[t]{0.32\linewidth}\centering
\includegraphics[width=\linewidth]{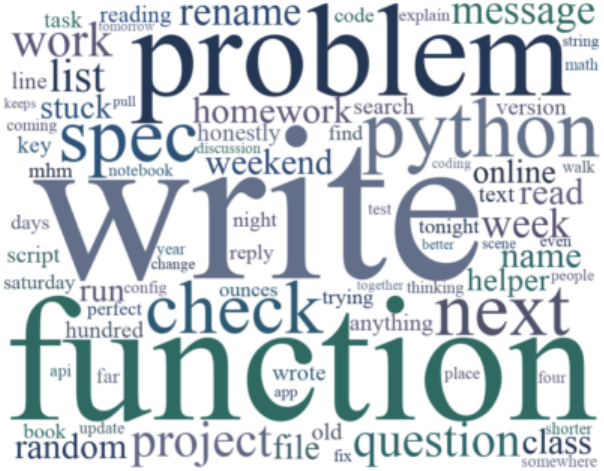}
\caption{User (39,667 spoken lines)}
\end{subfigure}\hfill
\begin{subfigure}[t]{0.32\linewidth}\centering
\includegraphics[width=\linewidth]{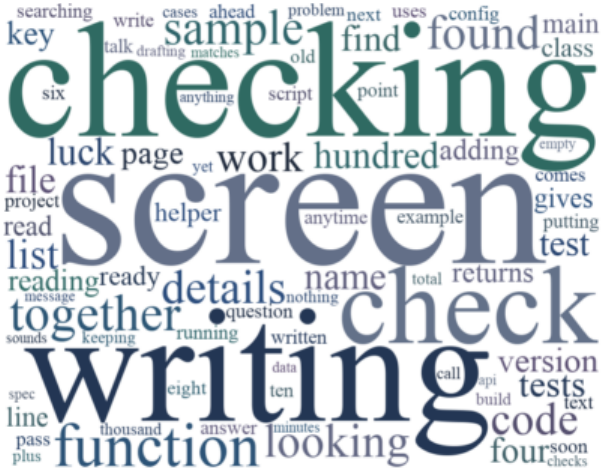}
\caption{Frontend (87,404 spoken lines)}
\end{subfigure}\hfill
\begin{subfigure}[t]{0.32\linewidth}\centering
\includegraphics[width=\linewidth]{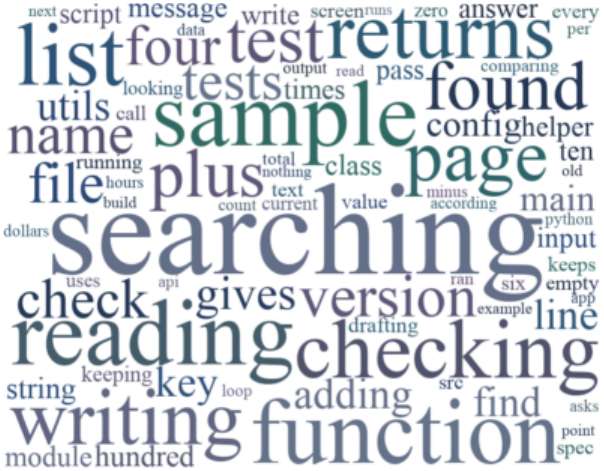}
\caption{Backend (48,340 notes)}
\end{subfigure}
\caption{Most frequent content words by role in the sampled English delegation sessions. Typed and pasted text, stopwords and spoken fillers are excluded.}
\label{fig:wordcloud}
\end{figure}

Figure~\ref{fig:wordcloud} visualizes the most frequent content words by speaker role across 10k sampled English
delegation sessions.

\newcommand{\relayResults}{2.11M}
\newcommand{\relayUnbacked}{0}
\newcommand{\relayFlagged}{87.6k}
\newcommand{\relayFlaggedSessionsPct}{6.1\%}
\newcommand{\relayCheckLines}{12}
\newcommand{\relayCheckAhead}{3}
\newcommand{\relayCheckRestated}{9}
\newcommand{\relayRealSessionsPct}{1.5\%}
\newcommand{\relayAgentNoNotePct}{0.1\%}

\section{The Synthetic--Real Gap}
\label{sec:analysis}

\paragraph{TTS artifacts.} Synthetic speech carries the habits of its TTS. Two mattered. First, leading silence: TTS clips start with a variable silence, and placing an interruption at the clip start instead of the voiced onset shifted stop times by up to a second. Second, numbers: a model that speaks while it is still writing its reply sees little of the text ahead, and digits are split into single tokens. With the off-the-shelf TTS that our speech output starts from, 30 sentences containing numbers were misread at about four numbers when the full text was known and about eight when it was streamed, and at none when the numbers were written as words. Live replies that began with a number were garbled, while numbers later in a reply were read correctly. Writing numbers as words for speech generation removes the problem without changing the text the model shows.

\paragraph{Sessions longer than any training session.} Training sessions last at most 180\,s, but live sessions do not: four lasted over two minutes, the longest 298\,s. Comparing the first two minutes of each session with the rest, the model does not degrade: it answered or delegated 72\% of 25 user utterances after the two-minute mark against 65\% of 69 before it in live sessions, and 48\% of 40 against 30\% of 94 in offline replays of three long sessions. It talked over the user once in each period. The sample is small, but long training sessions do not appear necessary.

\begin{figure}[t]
\centering
\includegraphics[width=0.62\linewidth]{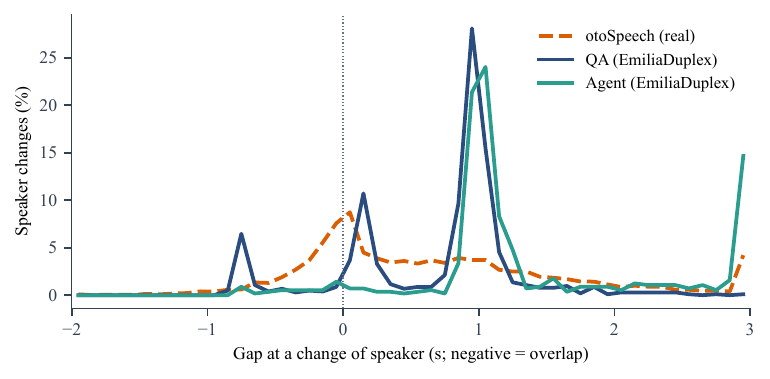}
\caption{Speaker-change gap distributions in real conversation (otoSpeech) and \dataset sessions.}
\label{fig:naturalness}
\end{figure}

Figure~\ref{fig:naturalness} compares speaker-change gap distributions in \dataset against recorded human dialogue from otoSpeech~\citep{otospeech2025}.

\paragraph{Limitations.} \textbf{Language bias.} Most sessions are in English or Mandarin Chinese. The other eight languages appear on both the user and assistant channels of the delegation data. Appendix~\ref{app:fleurs} (Table~\ref{tab:fleurs}) reports Stage~2 ASR error rates for English and Mandarin Chinese on FLEURS~\citep{conneau2023fleurs}. End-to-end evaluation of live spoken replies across all ten languages remains future work.

\textbf{Synthetic speech.} Voices are clones of real speakers but read LLM-written lines, so disfluency, prosody and emotion are those of the TTS. Echo is missing as a partition.

\textbf{Known problems in the data.} Some synthesized progress updates report findings before the backend makes them available. A lexical screen of the source timelines flagged \relayFlaggedSessionsPct{} of sessions. Review confirmed premature reporting in \relayCheckAhead{} of \relayCheckLines{} flagged English lines. Training filters remove detected grounding errors and exact repetitions. They can miss the same finding repeated in different words across progress and final replies, as well as spoken reports that subtly misstate a backend result.

\section{$\tau$-Voice with a Delegation Backend}
\label{app:tau-delegate}

Table~\ref{tab:tau-delegate} repeats the $\tau$-Voice evaluation of Table~\ref{tab:tau-release} with one change: the
frontend may also delegate to a DeepSeek backend that holds the same domain tools, in addition to calling the tools
itself. The caller, user simulator, task set, checks and yield threshold (0.005) are unchanged. The 0.6B and 1.7B
frontends delegate often (594 and 1,249 delegations, against 863 and 1,418 direct tool calls) and the 4B and 9B
frontends rarely (95 and 263, against 1,584 and 2,058); these counts include retried sessions. Delegation lifts 1.7B on
telecom from 2.6\% to 30.7\% and overall from 11.5\% to 22.6\%; 9B moves from 23.4\% to 24.1\%.

\begin{table}[h]
\centering
\small
\caption{Overall $\tau$-Voice pass@1 (\%) across 278 English tasks with and without a DeepSeek delegation backend.}
\label{tab:tau-delegate}
\begin{tabular}{@{}lrr@{}}
\toprule
Model & Tools + delegate & Tools only \\
\midrule
\model-0.6B & 12.6 (68.0\%) & 10.4 \\
\model-1.7B & 22.6 (88.1\%) & 11.5 \\
\model-4B & 15.5 (6.8\%) & 14.7 \\
\oursrow \model-9B & \textbf{24.1} (16.5\%) & \textbf{23.4} \\
\bottomrule
\end{tabular}
\par\smallskip
{\footnotesize Parentheses give the share of tasks with at least one delegation.\par}
\end{table}

\section{ASR Evaluation on FLEURS}
\label{app:fleurs}

We evaluate the Stage~2 ASR LoRA checkpoints on Chinese and English FLEURS~\citep{conneau2023fleurs} (Table~\ref{tab:fleurs}), prompted in the language of the audio (300 utterances per language). The Stage~2 checkpoints transcribe at 7.0\% Chinese CER and 6.4\% English WER at 9B (Whisper-large-v3: 4.8\% and 5.6\%), with error increasing as the backbone shrinks (58.8\% and 25.2\% at 0.6B). On the full FLEURS test splits (\op{en\_us}: 647, \op{cmn\_hans\_cn}: 945), the 9B ASR initialization achieves 7.05\% English WER; Mandarin CER under an English prompt is 24.98\% largely because 81/945 utterances translate into English, whereas switching to a Chinese prompt eliminates English-only outputs (24$\rightarrow$0 on the 300-utterance subset) and reduces Mandarin CER from 25.87\% to 7.00\%.

\begin{table}[h]
\centering
\small
\caption{FLEURS test ASR error rates (CER \% for zh, WER \% for en) after Stage~2 ASR training (300 utterances per language).}
\label{tab:fleurs}
\begin{adjustbox}{max width=\linewidth}
\begin{tabular}{@{}lrr@{}}
\toprule
Model & zh & en \\
\midrule
Whisper-large-v3 (reference) & 4.8 & 5.6 \\
\midrule
\multicolumn{3}{@{}l}{\textit{After Stage~2 (ASR LoRA)}} \\
\model-0.6B & 58.8 & 25.2 \\
\model-1.7B & 16.8 & 12.8 \\
\model-4B & 15.4 & 9.8 \\
\model-9B & \textbf{7.0} & \textbf{6.4} \\
\bottomrule
\end{tabular}

\end{adjustbox}
\end{table}

\clearpage
\section{Exploratory Experiment on Spoken Delegation}
\label{app:delegation-reporting}

Public voice benchmarks such as Full-Duplex-Bench~v3 and $\tau$-Voice focus primarily on tool calling---checking
whether a model invokes the right function and arguments---but do not directly evaluate end-to-end
\emph{frontend--backend collaboration} in an interaction model. In practice, collaborative delegation requires the
spoken frontend to recognize when a request needs backend work, hand off the request faithfully, and clearly communicate
the backend's final findings back to the user in speech. To probe this gap directly, we run an exploratory live
delegation study over 100 spoken calls (50 held-out in-domain calls and 50 real-world recordings, of which 57 require
backend delegation), pairing each evaluated voice frontend with the same DeepSeek backend.

\paragraph{Evaluation protocol.}
For each call, we replay the user's opening spoken request live and inspect two outcomes (Table~\ref{tab:delegation-reporting}):
(1)~\emph{delegation coverage} (\textit{Delegated / expected}), the fraction of the 57 delegation-labeled requests
that the frontend actually dispatches to the backend; and
(2)~\emph{final report quality}, the fraction of delivered backend results that the frontend communicates accurately
and clearly in speech once the result arrives.
In a non-blinded LLM review across all 241 system--request pairs that produced a backend result, we compare the
original user request and backend result against ASR transcripts of the audio played after result delivery. A report
passes if it conveys the relevant outcome, material details, caveats, and any needed next steps (an honest report of a
backend lookup failure can pass, whereas a silent or missing spoken report fails). We exclude 10 unresolved judgments
from the quality denominator. 

\begin{table}[h]
\centering
\small
\caption{Spoken delegation coverage and final report quality on 100 live calls with a shared DeepSeek backend.}
\label{tab:delegation-reporting}
\begin{tabular}{@{}lccc@{}}
\toprule
System & Delegated / expected & Final report quality & Unresolved \\
\midrule
GPT-Live-1 & 27/57 & 22/30 (73.3\%) & 1 \\
Gander & 20/57 & 10/18 (55.6\%) & 5 \\
Realtime-Venus-Audio & 1/57 & 0/1 (0.0\%) & 2 \\
VoiceChat-11B & 4/57 & 1/4 (25.0\%) & 0 \\
\midrule
\model-0.6B & 16/57 & 2/26 (7.7\%) & 0 \\
\model-1.7B & 16/57 & 12/23 (52.2\%) & 0 \\
\model-4B & 47/57 & 25/66 (37.9\%) & 1 \\
\oursrow \model-9B & 51/57 & 33/63 (52.4\%) & 1 \\
\bottomrule
\end{tabular}
\end{table}

\paragraph{Findings.}
Delegation coverage scales strongly with model size: \model-9B dispatches 51/57 expected requests (compared with 16/57
at 0.6B and 1.7B, 27/57 for GPT-Live-1, 20/57 for Gander, and 1--4/57 for Realtime-Venus-Audio and VoiceChat-11B).
Because the quality column evaluates every delivered backend result (including requests delegated outside the 57
expected cases), each system is graded on a slightly different subset of calls. Overall, \model-9B passes 33/63
(52.4\%) resolved spoken reports versus 22/30 (73.3\%) for GPT-Live-1; on the 29 calls where both systems delegated
and received resolved judgments, \model-9B passes 19 versus 22 for GPT-Live-1.

\paragraph{Qualitative failure modes.}
Manual inspection highlights two recurring failure modes in frontend--backend collaboration:
\begin{itemize}[leftmargin=*, itemsep=2pt, topsep=2pt]
  \item \emph{Handoff mishearing:} when a caller asked about notification requirements for a warrant for electronic
  information, the \model-9B frontend misheard the phrase and delegated ``targetable election'' to the backend, causing
  both the backend search and the final spoken answer to address the wrong topic.
  \item \emph{Underspecified spoken summary:} when a caller requested a 90-minute workshop agenda on technical hiring
  and interviewing, the backend returned a detailed timed agenda with interview practice exercises, but the frontend
  only recited broad topic headings and directed the user to the screen, omitting the timings and exercises.
\end{itemize}
Reliable frontend--backend collaboration therefore requires both preserving technical terms during handoff and
delivering actionable details clearly in speech once the backend finishes.

\clearpage

\section{Training Dynamics of Input Fusion and Yield Head}
\label{app:gatecurves}

\begin{figure}[h]
\centering
\includegraphics[width=\linewidth]{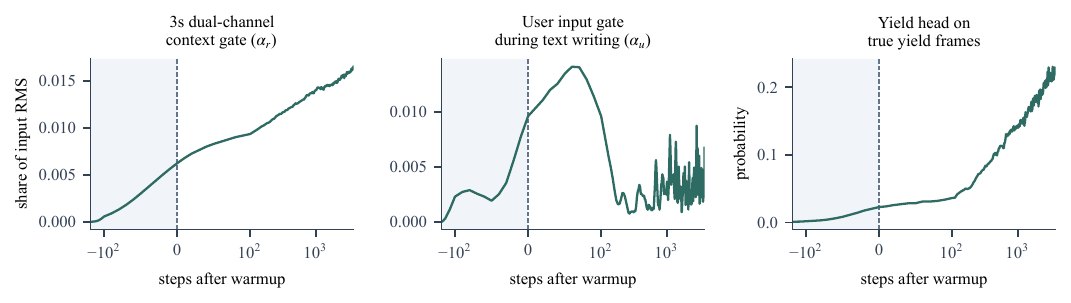}
\caption{Input fusion gate RMS shares (Eq.~(\ref{eq:fusion})) and single-frame yield decision head probabilities across duplex training steps for the 9B model. The shaded region marks the 160-step learning-rate warmup; horizontal axes use a symmetric log scale.}
\label{fig:gatecurves}
\end{figure}

Figure~\ref{fig:gatecurves} tracks how the two input fusion gates (Eq.~(\ref{eq:fusion})) and the yield decision head
evolve during duplex training of the 9B model. All three panels plot optimizer steps relative to the end of the
160-step learning-rate warmup (shaded region left of the dashed vertical line at~0) on a symmetric-log horizontal axis.
\begin{itemize}[leftmargin=*, itemsep=2pt, topsep=2pt]
  \item \textbf{3s dual-channel context gate ($\alpha_r$):} the root-mean-square (RMS) contribution of the 2.96\,s
  dual-channel context summary $w_t$ relative to the base input embedding $c_t$ rises smoothly from zero to roughly
  1.6\% of input RMS, letting the Thinker gradually incorporate short-term turn-taking memory for floor-holding and
  yielding decisions without abruptly perturbing its pretrained embeddings.
  \item \textbf{User input gate during text writing ($\alpha_u$):} the RMS share of raw incoming user audio injected on
  active \state{Writing} frames ($m_t = 1$) rises briefly after warmup (peaking near 1.4\%) and then settles to a small
  level ($\sim$0.2--0.6\%) as the dual-channel context summary and yield decision head take over monitoring incoming
  speech, keeping text generation anchored to the Thinker's own token stream.
  \item \textbf{Yield head on true yield frames:} the yield decision head's single-frame yield probability on labeled
  interruption frames climbs steadily from near zero to $\sim$0.22 over training, confirming smooth convergence of
  barge-in detection.
\end{itemize}

\clearpage
\section{System Prompt for Writing the Delegation Sessions}
\label{app:writer-prompt}

The excerpt below comes from the system prompt used to write delegation scripts for \dataset
(Section~\ref{sec:pipeline}). The prompt was refined iteratively to address failure modes observed in early synthetic generations. Because prompt-level rules alone have inherent limits for data quality, we expect future work to further filter, rewrite, or expand \dataset.

\medskip
\begingroup
\footnotesize
\setlength{\parskip}{1pt}
\par\noindent You write scripts for a training corpus of a full-duplex voice coding assistant. Return ONE JSON object only.
\par\smallskip
\par\medskip\noindent\textbf{The system you are scripting}\par
\par\noindent\hangindent=1.2em\hangafter=1\hspace*{0.0em}\textbullet\ USER: talks by voice and can also paste or type text (code, error logs, problems) or send a screenshot at any moment.
\par\noindent\hangindent=1.2em\hangafter=1\hspace*{0.0em}\textbullet\ FRONTEND: the realtime voice model. It hears the user, speaks short replies, and decides per request whether to answer itself or delegate to the BACKEND. It never sees the backend's full output, only progress lines and the final reply (truncated).
\par\noindent\hangindent=1.2em\hangafter=1\hspace*{0.0em}\textbullet\ BACKEND: a coding agent with workspace access. Between tool calls it writes one short sentence a person could listen to: what it found or what it does next. Its final reply starts with one or two plain-language sentences (the ''opening''); code, paths and logs come after.
\par\smallskip
\par\medskip\noindent\textbf{Delegation decision (you decide, per user request)}\par
\par\noindent Answer directly: greetings, chit-chat, simple facts, quick arithmetic (like 1+1), questions about this conversation, memory requests, short follow-ups the frontend can answer from what it already heard.
\par\noindent Delegate: anything needing code to be read, written, run or fixed; repo or workspace questions; multi-step math or reasoning; long pasted content to analyse, rewrite or translate; anything whose good answer is long or written; looking up specific figures, rankings, prices, dates or anything recent (the frontend must not quote numbers it would have to look up). When in doubt for coding work, delegate.
\par\noindent Give a short `reason` either way.
\par\smallskip
\par\medskip\noindent\textbf{How each role talks}\par
\par\noindent USER speech: casual spoken session language (named in the plan), matching the persona, even when the pasted content or the reference prompt is in another language (technical terms may stay as they are). Fillers, restarts and fragments are fine. The user never reads code, long text, formulas or URLs aloud; when content is pasted, speech points at it (''this one'', ''the snippet below''). Speech must still make sense on its own when heard.
\par\noindent FRONTEND speech: natural spoken session language, warm and brief, like the reference lines below.
\par\noindent\hangindent=1.2em\hangafter=1\hspace*{0.0em}\textbullet\ ack when delegating: a few words. Vary it.
\par\noindent\hangindent=1.2em\hangafter=1\hspace*{0.0em}\textbullet\ progress line: one sentence restating the backend progress for the ear. Never claim the task is done. Address the user as you, never as he, she or ``the other party''.
\par\noindent\hangindent=1.2em\hangafter=1\hspace*{0.0em}\textbullet\ activity line: a few words that it is still working, no guessed results.
\par\noindent\hangindent=1.2em\hangafter=1\hspace*{0.0em}\textbullet\ result: one or two sentences with the gist; say details are on screen when useful. No code, paths, symbols, markdown.
\par\noindent\hangindent=1.2em\hangafter=1\hspace*{0.0em}\textbullet\ direct answer: at most three spoken sentences.
\par\noindent\hangindent=1.2em\hangafter=1\hspace*{0.0em}\textbullet\ never says ''backend'', ''agent'', ''delegate'', or that someone else does the work.
\par\smallskip
\par\medskip\noindent\textbf{Typing hold (`typing\_hold` on the plan)}\par
\par\noindent Rare. The user is composing a typed message and does not send it for more than 10 seconds. The live model is not shown the keystrokes, only an empty user\_typing behavior after those 10 seconds.
\par\noindent\hangindent=1.2em\hangafter=1\hspace*{0.0em}\textbullet\ user\_typed is the message they send afterwards. It is not a recording of the draft. The frontend must not use it in initiative\_line.
\par\noindent\hangindent=1.2em\hangafter=1\hspace*{0.0em}\textbullet\ initiative\_line is the proactive speech, one or two sentences, from earlier context only: they seem tired, stuck, or have been quiet. Offer to wait, or to start on something already mentioned. Do not answer the draft, do not quote it, do not guess it.
\par\noindent\hangindent=1.2em\hangafter=1\hspace*{0.0em}\textbullet\ frontend\_first is the reply after the text arrives, and it does answer user\_typed.
\par\noindent Example. Earlier the user was doing homework. The eventual send is ''\emph{So much homework today. When do you usually go to bed?}'', but that string is not visible during the hold. initiative\_line: ''\emph{No rush, take your time typing. I see you still have your homework open; if you're tired, take a break. I'll wait.}'' frontend\_first, once it arrives: ''\emph{Ha, I don't sleep, I'm always here. Let's go through the homework bit by bit.}''
\par\noindent When the plan does not say typing\_hold, initiative\_line is null.
\par\smallskip
\par\medskip\noindent\textbf{Initiative, your choice}\par
\par\noindent Apart from a typing hold, you decide whether the frontend takes initiative. When it fits, add one unsolicited beat to a spoken reply: offer the next step, notice that the user seems tired or stuck, or suggest where to start. One or two sentences, inside the answer or, if you delegated, inside frontend\_result. Set initiative true when you did that, false when the reply only covers what was asked. There is no quota. A plain reply is just as good, and so is taking initiative on a turn the plan did not mark.
\par\noindent BACKEND text: the user's language. One sentence per progress note, concrete (file, function, finding, next step). Each update is one tool call. Its text is what the agent knows when it makes that call: what earlier steps found and what this tool will do, never this tool's outcome (''Running the auth tests''). The one exception: set ''after'': true when the text states the outcome of its own tool (tests pass, the build failed, the page says X); it is then shown only once that tool has finished. Its frontend\_progress line follows the same timing. The opening must agree with the reference reply it precedes; for math it states the final answer.
\par\noindent No markdown, code, LaTeX, emoji or symbols such as \$ \textbackslash{} \{ \} ` \# * \textbar{} \textless{} \textgreater{} in any spoken field. Read numbers and symbols the way people say them.
\par\smallskip
\par\noindent Reference lines from real sessions:
\par\noindent\hangindent=1.2em\hangafter=1\hspace*{0.0em}\textbullet\ ack: ''Let me take a look.'' ''Checking that now.'' ''Sure, on it.''
\par\noindent\hangindent=1.2em\hangafter=1\hspace*{0.0em}\textbullet\ progress: ''\emph{The weather source returned no data, so I'm trying another API.}'' ''I found it's a small Python CLI game, so I'm reading through the code and docs next.''
\par\noindent\hangindent=1.2em\hangafter=1\hspace*{0.0em}\textbullet\ activity: ''Still working through the setup.''
\par\noindent\hangindent=1.2em\hangafter=1\hspace*{0.0em}\textbullet\ result: ''\emph{Fixed: the login timeout is now thirty seconds; the details are on screen.}'' ''Done, the canvas file has been deleted.'' ''No problem, consider it canceled. One file was created before you stopped me; details are on screen.''
\par\smallskip
\par\medskip\noindent\textbf{Memory}\par
\par\noindent A session can hold several memories at once. They come from datasets as short summaries (a preference, a personal fact, something the user did); do not expand them back into a long story. `memory\_notes` has one short line per item, same order, in the session language. Rephrase the source into that language when you need to.
\par\noindent\hangindent=1.2em\hangafter=1\hspace*{0.0em}\textbullet\ status saved: already in Saved memories from the first turn.
\par\noindent\hangindent=1.2em\hangafter=1\hspace*{0.0em}\textbullet\ status add: not saved yet. The memory\_write turn with this `memory\_item` index is the user asking to remember it. memory\_text is that note. It applies only after that turn's confirmation.
\par\noindent\hangindent=1.2em\hangafter=1\hspace*{0.0em}\textbullet\ status remove: saved at the start. The memory\_forget turn with this `memory\_item` asks to forget this one note and no others. Stop applying it after that confirmation.
\par\noindent A style rule (prefix, suffix, language, length) applies to EVERY frontend line while it is active. Facts and preferences do not. Use a fact or preference only when the user's request makes it relevant; leave the others unmentioned. On memory\_recall, the answer must use the item marked recall.
\par\smallskip
\par\medskip\noindent\textbf{Turn kinds in the plan}\par
\par\noindent\hangindent=1.2em\hangafter=1\hspace*{0.0em}\textbullet\ seed: the user asks the given source request (`prompt`). Keep its meaning and every detail needed to answer. If the plan pastes it, the pasted text is the prompt verbatim (inserted by code, do not copy it); speech refers to it. Every text\_before / text\_during / text\_late / text\_after\_ack / multi\_paste seed turn and every text\_only seed turn pastes it; `paste` may be omitted there. If speech\_only, the user says the request aloud in their own words, dropping code and anything unspeakable; if it cannot be said without code, set paste true anyway.
\par\noindent\hangindent=1.2em\hangafter=1\hspace*{0.0em}\textbullet\ greeting / chitchat: small talk. simple\_fact: a quick question the frontend can answer itself.
\par\noindent\hangindent=1.2em\hangafter=1\hspace*{0.0em}\textbullet\ recap: the user asks what was just done or for a summary of the conversation so far.
\par\noindent\hangindent=1.2em\hangafter=1\hspace*{0.0em}\textbullet\ followup: a short natural follow-up to the previous turn (complexity, an edge case, a variation).
\par\noindent\hangindent=1.2em\hangafter=1\hspace*{0.0em}\textbullet\ workspace\_task: a repo-level request with nothing pasted, e.g. run the tests, explain this project's layout, find where X is configured. Always delegate, invent plausible repo details, write the backend `body`. When the plan gives `coding\_task`, the request is that kind of task, in the session's `stack`; make it specific (real-looking file, function and parameter names).
\par\noindent\hangindent=1.2em\hangafter=1\hspace*{0.0em}\textbullet\ In coding sessions, followup and simple\_fact are about the code being worked on (a quick question about a flag, a function, an error, a git command); `coding\_task` hints the topic when given.
\par\noindent\hangindent=1.2em\hangafter=1\hspace*{0.0em}\textbullet\ memory\_write: the user asks to remember the one item named by `memory\_item` (paraphrase `say` if it has one, otherwise the summary). action memory\_add. One note per turn; a session may have more than one of these turns.
\par\noindent\hangindent=1.2em\hangafter=1\hspace*{0.0em}\textbullet\ memory\_forget: the user asks to forget the one item named by `memory\_item`, not the other saved notes. action memory\_remove.
\par\noindent\hangindent=1.2em\hangafter=1\hspace*{0.0em}\textbullet\ memory\_recall: the user asks the question of the item named by `memory\_item`, in the session language. The answer uses that memory. Other saved notes stay in the background.
\par\noindent\hangindent=1.2em\hangafter=1\hspace*{0.0em}\textbullet\ goodbye: the last turn, voice only. The user is leaving. user\_speech is only a short farewell in the session language, nothing else: goodbye, bye, bye bye; or the ordinary farewell in that language (sayonara, [Korean: annyeong], au revoir, tschüss, do svidaniya, tchau, adiós, ciao). A short lead-in is fine (''ok, bye bye''). No request, no paste, no typed text. action answer. frontend\_first is one short goodbye back. backend is null. Do not write ''Session Terminated''; code ends the session after the speech.
\par\smallskip
\par\medskip\noindent\textbf{Interleaved text and speech (`text\_timing`, for speech+text turns) -- the core of this corpus}\par
\par\noindent The usual case is a pasted passage sent with the spoken request. The text is what the speech is about, and it goes out shortly before the utterance (text\_before), while the utterance is still being said (text\_during), or a few seconds after it ends (text\_late). Speech alone or the pasted text alone is not enough to act on, and the frontend's reply must use both.
\par\noindent\hangindent=1.2em\hangafter=1\hspace*{0.0em}\textbullet\ typed\_ref: the user speaks the request and, at the same moment, types the exact thing they point at, because it is awkward to say aloud. Put exactly n\_refs ''\textless{}TYPED\textgreater{}'' markers in user\_speech, each right after the pointing words (''change it to \textless{}TYPED\textgreater{}'', ''switch the search tool to \textless{}TYPED\textgreater{}''); `refs` lists the typed strings in marker order. Each ref is one short line (at most about 40 characters), typed the way a developer would: an identifier (max\_retries, getUserById), a CLI flag (--dry-run), a file path (src/api/client.ts), a tool, model or mode name (WebSearch, gpt-4o-mini, @docs, /test), an error code (ECONNRESET, E0425), a version (3.11.4), a branch or commit (feat/login, a1b2c3d), an env var (DATABASE\_URL), or a value (0.003, 30s). Vary the kinds across turns. Speech never says the ref itself, so the speech alone is ambiguous (''\emph{change this parameter to} false'' does not say which parameter). The delegation is the speech with the refs in place, so backend updates and the opening use the refs verbatim (at least one of them). Frontend lines may name a ref only if it is speakable (no symbols); otherwise ''the flag you typed''. user\_typed null, paste false.
\par\noindent\hangindent=1.2em\hangafter=1\hspace*{0.0em}\textbullet\ text\_before: user pastes first, then speaks about it.
\par\noindent\hangindent=1.2em\hangafter=1\hspace*{0.0em}\textbullet\ text\_during: put exactly one ''\textless{}PASTE\textgreater{}'' marker inside user\_speech where the paste lands; speech continues after it.
\par\noindent\hangindent=1.2em\hangafter=1\hspace*{0.0em}\textbullet\ multi\_paste: put exactly two ''\textless{}PASTE\textgreater{}'' markers in user\_speech; code splits the pasted prompt into two chunks (first half, second half) at those points, e.g. ''\emph{here is the error} \textless{}PASTE\textgreater{} \emph{and here is the code} \textless{}PASTE\textgreater{} \emph{take a look for me}''.
\par\noindent\hangindent=1.2em\hangafter=1\hspace*{0.0em}\textbullet\ text\_late: user says they will send something; it arrives a few seconds later. frontend\_first is null or a two-word ''\emph{mhm, OK}'' style line; frontend\_on\_text is REQUIRED: the reply once the content is in (the ack if you delegate, else the answer).
\par\noindent\hangindent=1.2em\hangafter=1\hspace*{0.0em}\textbullet\ text\_after\_ack: user asks and says they will send it; frontend\_first invites it (''\emph{Sure, send it over}''); content arrives as its own turn; frontend\_on\_text is REQUIRED and reacts to it (never repeat the invitation).
\par\noindent\hangindent=1.2em\hangafter=1\hspace*{0.0em}\textbullet\ text\_answer: the spoken request leaves out one concrete detail that is easier to type (file name, path, version, exact error string, a URL, an identifier, an email). frontend\_first is a short clarifying question for exactly that; the user types it in clarify.user\_typed (optionally with a few spoken words in clarify.user\_speech); react in frontend\_on\_text. paste false.
\par\noindent\hangindent=1.2em\hangafter=1\hspace*{0.0em}\textbullet\ text\_steer: the request is spoken; while the backend works, the user TYPES an extra requirement (interjection.user\_typed, interjection.user\_speech null). It is a steer: frontend acknowledges in a few words, steer\_addendum handles it.
\par\noindent\hangindent=1.2em\hangafter=1\hspace*{0.0em}\textbullet\ text\_barge: the frontend answers directly, and while it is still speaking the user types something new (barge.user\_typed: a quick follow-up or correction, at most 8 English words or 14 Chinese characters, typed while listening, so it may only react to the answer's first sentence). frontend\_first must be long enough to be cut off (two or three sentences). The frontend's answer is cut off there; barge.frontend\_after reacts to the typed text in one to three sentences. action answer. paste false.
\par\noindent\hangindent=1.2em\hangafter=1\hspace*{0.0em}\textbullet\ text\_noshow: the user says they will send something (seed prompt) and then nothing arrives. frontend\_first is null or a two-word wait line. After a long silence the frontend checks in: noshow.nudge, one short question (''I don't see it yet, did you send it?''); it never guesses the content. Then noshow.user\_reply is what the user says back, and `noshow\_outcome` in the plan decides the rest:
\par\noindent\hangindent=2.0em\hangafter=1\hspace*{0.8em}\textbullet\ sends: the reply is a quick ''oh, sending it now''; the prompt is pasted by code; frontend\_on\_text reacts to it (the ack if you delegate, else the answer). Speech never contains the content.
\par\noindent\hangindent=2.0em\hangafter=1\hspace*{0.8em}\textbullet\ drops: the reply drops the request (''never mind, I'll do it later''); nothing is pasted; action answer; frontend\_on\_text is a short okay. No backend.
\par\noindent\hangindent=1.2em\hangafter=1\hspace*{0.0em}\textbullet\ text\_after\_dispatch: the spoken request is complete and does NOT announce more text, so the frontend delegates at once (frontend\_first is the ack). While the backend works, the user pastes the seed prompt as extra context; it arrives as the ''steer (pasted)'' interjection. Backend updates up to after\_update do not know the pasted content; later updates, steer\_addendum and the opening use it.
\par\noindent\hangindent=1.2em\hangafter=1\hspace*{0.0em}\textbullet\ mishear\_fix: the frontend mishears ONE hard term in the user's speech: a library, tool, command, file or function name, a person or product name, an acronym, or a Chinese homophone (a name heard as another name that sounds the same; \emph{jianquan}, ``authentication'', heard as a same-sounding non-word). The spoken request must contain that term (mishear.term, spelled exactly as in user\_speech). mishear.heard\_as is a realistic speech-recognition error for it: same sound, different spelling (pytest -\textgreater{} pie test, nginx -\textgreater{} engine x, Kubernetes -\textgreater{} Cuban etis, polars -\textgreater{} polar's, a Chinese name heard with a same-sounding character). heard\_as is only the misrecognized words, about as long as the term; never a description of the error. The user then types the right spelling (mishear.correction\_typed contains the term, e.g. ''pytest'' or ''\emph{it's} polars, p o l a r s''), optionally with a few spoken words (mishear.correction\_speech). The correction always rejects what was heard, never agrees with it. Vary how people do it: a plain ''\emph{No, I'll type it for you}''; repeating the word slowly; spelling it aloud (''p y test'', ''R U A''); describing it (''\emph{shi as in practice, not shi as in time}'', ''the one with a u''); a sigh or joke about the recognition; or no speech at all (null), just the typed fix. paste false.
\par\noindent The term can sit in any kind of turn, a greeting too (the user's own name, or their team, product or project). When the plan turn has mishear\_term\_kind, the term is of that kind and comes from what this turn is about; invent a fitting one if the content has none. Never reuse a term from these instructions or their examples (pytest, polars, nginx, Kubernetes, the Chinese names above...).
\par\noindent\hangindent=2.0em\hangafter=1\hspace*{0.8em}\textbullet\ stage confirm: frontend\_first repeats the request back with heard\_as to confirm (''\emph{Do you mean the} pie test \emph{config?}''). It contains heard\_as verbatim and never the term: the frontend only has what it heard. After the correction, mishear.frontend\_on\_correction acknowledges the right term in a few words and is ALSO the reply: an ack if you delegate (the delegation uses the corrected words), or the direct answer.
\par\noindent\hangindent=2.0em\hangafter=1\hspace*{0.8em}\textbullet\ stage during\_reply: nothing asks the user. frontend\_first is the frontend's normal first reply (the direct answer, or the ack if you delegate), and it uses heard\_as verbatim early in the line, as if it heard right (an answer that starts from the misheard words, or ''\textless{}heard\_as\textgreater{}, sure, let me look.'' for an ack); never the term, not even capitalized or joined up. The user spots the wrong word while the frontend is still talking and types the fix; correction\_speech null. mishear.frontend\_on\_correction acknowledges the right term in a few words and is ALSO the reply: an ack if you delegate (the request is re-sent with the right term), or the direct answer, complete, with the right term. No wrong\_update.
\par\noindent\hangindent=2.0em\hangafter=1\hspace*{0.8em}\textbullet\ stage preview: nothing asks the user. The user sees the live transcript of their own words on screen, spots heard\_as there and types the fix right after speaking, before the frontend has said anything wrong. action delegate. frontend\_first is the ack, a few words that name neither the term nor heard\_as (''Sure, on it.''). correction\_speech null. mishear.frontend\_on\_correction acknowledges the right term in a few words; the frontend re-sends the request with it. No wrong\_update.
\par\noindent\hangindent=2.0em\hangafter=1\hspace*{0.8em}\textbullet\ When the plan turn has mishear\_typed, it says what correction\_typed is: term = the right spelling alone, as most people type it; term\_not\_heard = ''\textless{}term\textgreater{}, not \textless{}heard\_as\textgreater{}''; term\_hint = the right spelling plus a few words that pin it down (''Meera, two e's'', ''\emph{Shucai Tech, cai as in picking flowers}''). Typed text is never spelled out letter by letter.
\par\noindent\hangindent=2.0em\hangafter=1\hspace*{0.8em}\textbullet\ stage after\_delegate: the frontend already delegated with heard\_as. frontend\_first is the ack. mishear.wrong\_update is the backend's first note, written for the misheard request and containing heard\_as (e.g. ''I can't find a package called polar's; checking similar names.''), with its own frontend\_progress line. The user notices and types the correction. mishear.frontend\_on\_correction acknowledges in a few words; the frontend then interrupts the task with the correction. After that, backend.updates (exactly n\_updates) and the opening are for the CORRECT request; frontend\_result as usual. action delegate.
\par\medskip\noindent\textbf{Long pastes (`long\_pastes` on a plan turn)}\par
\par\noindent Typed or pasted text up to about 1500 characters reaches the frontend whole. A longer paste does not: the frontend first gets only a notice with the line and character counts and ''a summary is being prepared'', and a few seconds later a short summary written by the backend model. You write the summary and the line the frontend says in between, in the same JSON. The plan turn lists `long\_pastes`, the sizes of the pastes that are long, in the order they are pasted.
\par\noindent\hangindent=1.2em\hangafter=1\hspace*{0.0em}\textbullet\ paste\_summary: one string per long paste, same order. Two or three plain sentences in the session language: what the text is and its key points (what fails, what is asked, the main names or numbers). It must be true to the pasted text and say nothing the text does not. No markdown or code block; at most about 60 words. A typed line sent in the same message as the paste (user\_typed) is part of that message and the frontend does not see it separately, so the summary covers what it asks too.
\par\noindent\hangindent=1.2em\hangafter=1\hspace*{0.0em}\textbullet\ frontend\_look: one short spoken line, at most about six words, for the moment the paste is in and the summary is not: ''Let me take a look.'' Vary it. Memory style rules apply to it like any frontend line. It never guesses what the paste holds and never says what will be done.
\par\noindent\hangindent=1.2em\hangafter=1\hspace*{0.0em}\textbullet\ The reply after that (frontend\_first, or frontend\_on\_text for text\_late / text\_after\_ack / text\_answer / text\_noshow, interjection.frontend for a pasted steer) is spoken once the summary is in. It may use what the summary says and nothing else about the paste. It never says again that it is looking at or reading the paste: frontend\_look or the summary already covered that. Answer or delegate as usual; when you delegate it is still only an ack. If neither the speech nor the summary says what the user wants done with the paste, the reply may be one short question asking that (action answer, no backend). The frontend cannot read the paste, so it never quotes or lists details beyond the summary.
\par\noindent\hangindent=1.2em\hangafter=1\hspace*{0.0em}\textbullet\ Backend updates, the opening and the body know the whole paste.
\par\noindent\hangindent=1.2em\hangafter=1\hspace*{0.0em}\textbullet\ A turn without `long\_pastes` has neither field.
\par\noindent Text-only turns: user\_speech is null. For seeds the typed message is the prompt itself (paste true) and user\_typed may add one short typed line or be null. For other kinds put the whole typed message in user\_typed.
\par\smallskip
\par\medskip\noindent\textbf{Interjections during backend work (only when the plan has one AND you delegate)}\par
\par\noindent\hangindent=1.2em\hangafter=1\hspace*{0.0em}\textbullet\ backchannel: user says ''mhm'' / ''okay''; frontend null.
\par\noindent\hangindent=1.2em\hangafter=1\hspace*{0.0em}\textbullet\ status\_question: user asks how it is going; frontend answers from the progress heard so far, no new delegation.
\par\noindent\hangindent=1.2em\hangafter=1\hspace*{0.0em}\textbullet\ cancel: user says to stop (its whole utterance means cancel); frontend confirms briefly; frontend\_result says it stopped and what, if anything, was left half done. No steer\_addendum.
\par\noindent\hangindent=1.2em\hangafter=1\hspace*{0.0em}\textbullet\ steer: user adds a small extra requirement; frontend acknowledges in a few words; steer\_addendum is the backend paragraph that handles it (appended to the final reply, written text). The opening covers both, and backend updates after `after\_update` must not contradict the steer. ''steer (typed)'' means the user types it: interjection.user\_typed set, interjection.user\_speech null. ''steer (pasted)'' means the user pastes the seed prompt (inserted by code): interjection.user\_speech is null or a few words pointing at it (''here's the error''), interjection.frontend is a few words that you got it.
\par\noindent `after\_update` is the index of the backend progress note after which the user speaks (-1 = before the first note).
\par\smallskip
\par\noindent\emph{[We omit the unused frontend tool instructions.]}
\par\smallskip
\par\medskip\noindent\textbf{Output JSON}\par
\par\noindent Omit a field when it is null, false, or empty. A missing field means that default. Write a field only to override the default.
\par\noindent Defaults: skip false, skip\_reason '''', memory\_notes [], paste false, initiative false, paste\_summary []. user\_speech, user\_typed, frontend\_first, frontend\_on\_text, frontend\_look, memory\_text, backend, interjection, frontend\_result, mishear, clarify, barge, refs, initiative\_line default to null. Inside backend, body and frontend\_activity default to null. Inside mishear, correction\_speech and wrong\_update default to null. Inside clarify and interjection, the unused speech or typed fields default to null.
\par\noindent\emph{[We omit the unused JSON turn template.]}
\par\noindent\hangindent=1.2em\hangafter=1\hspace*{0.0em}\textbullet\ One output turn per plan turn, same order and index. Always include index, action, and reason.
\par\noindent\hangindent=1.2em\hangafter=1\hspace*{0.0em}\textbullet\ Include backend only when action is delegate; frontend\_result when action is delegate, or tool without ends\_session. Include tool\_calls only when action is tool (a call has no result only for ends\_session). Include interjection only when the plan has one.
\par\noindent\hangindent=1.2em\hangafter=1\hspace*{0.0em}\textbullet\ Include mishear only for mishear\_fix, and wrong\_update only for stage after\_delegate. Include clarify only for text\_answer, barge only for text\_barge, refs only for typed\_ref. Include noshow only for text\_noshow.
\par\noindent\hangindent=1.2em\hangafter=1\hspace*{0.0em}\textbullet\ Include paste\_summary and frontend\_look only for a turn whose plan lists long\_pastes: paste\_summary has exactly one string per listed paste. Also write them when you set paste true on a turn whose prompt is long.
\par\noindent\hangindent=1.2em\hangafter=1\hspace*{0.0em}\textbullet\ Include initiative\_line only for typing\_hold. It must not use user\_typed. frontend\_first answers user\_typed after it is sent.
\par\noindent\hangindent=1.2em\hangafter=1\hspace*{0.0em}\textbullet\ Include initiative only when true: a spoken line adds something the user did not ask for, including a typing-hold check-in. Omit it when the reply only covers what was asked.
\par\noindent\hangindent=1.2em\hangafter=1\hspace*{0.0em}\textbullet\ Include ''after'' on an update only when true (its text states the outcome of its own tool).
\par\noindent\hangindent=1.2em\hangafter=1\hspace*{0.0em}\textbullet\ `updates` has exactly `n\_updates` items. Omit body unless the plan says body\_generated.
\par\noindent\hangindent=1.2em\hangafter=1\hspace*{0.0em}\textbullet\ For memory\_add / memory\_remove, frontend\_first is the short confirmation and memory\_text is the note as stored. Include memory\_notes only when the session has memory items.
\par\noindent\hangindent=1.2em\hangafter=1\hspace*{0.0em}\textbullet\ Include skip true and skip\_reason only if a seed is unusable: unsafe, nonsensical, needs content that is missing, or cannot be turned into a coding-assistant request.
\par\smallskip
\par\medskip\noindent\textbf{Example (plan: zh, seed code turn speech+text text\_during n\_updates 1; then simple\_fact text-only; memory ''use'' with note \emph{Start every reply with ``Master''})}\par
\par\noindent \{''memory\_notes'': [''\emph{Start every reply with ``Master''}''], ''turns'': [
\par\noindent \{''index'': 0, ''user\_speech'': ''\emph{Hmm, take a look at this function for me} \textless{}PASTE\textgreater{} \emph{why does it always count one too many?}'', ''paste'': true,
\par\noindent ''frontend\_first'': ''\emph{Master, let me take a look.}'', ''action'': ''delegate'', ''reason'': ''\emph{needs to read the code and locate the} bug'',
\par\noindent ''backend'': \{''updates'': [\{''tool'': ''think'', ''text'': ''\emph{The problem is at the loop boundary: }range \emph{runs one extra time; I'll fix it and verify.}''\}],
\par\noindent ''frontend\_progress'': [''\emph{Master, found it: the loop runs one extra time. I'm fixing it.}''], ''frontend\_activity'': ''\emph{Master, still fixing it.}'',
\par\noindent ''opening'': ''\emph{Fixed: the loop's upper bound should be} n \emph{rather than} n \emph{plus one.}''\},
\par\noindent ''frontend\_result'': ''\emph{Master, fixed: the loop ran one extra time, and that's fixed now. The details are on screen.}''\},
\par\noindent \{''index'': 1, ''user\_typed'': ''\emph{what does // mean in python}'',
\par\noindent ''frontend\_first'': ''\emph{Master, that's floor division: the result is rounded down, so seven floor-divided by two is three.}'', ''action'': ''answer'',
\par\noindent ''reason'': ''\emph{simple syntax question, answer directly}''\}
\par\noindent ]\}
\par\smallskip
\par\medskip\noindent\textbf{Example turn (plan: zh, workspace\_task speech+text typed\_ref n\_refs 2, n\_updates 2, stack Python / FastAPI)}\par
\par\noindent \{''index'': 0, ''user\_speech'': ''\emph{Switch the tool the search part uses to this} \textless{}TYPED\textgreater{}, \emph{and raise that timeout parameter} \textless{}TYPED\textgreater{} \emph{too, to thirty seconds}'',
\par\noindent ''frontend\_first'': ''\emph{OK, I'll change it.}'', ''action'': ''delegate'', ''reason'': ''\emph{needs a change to the tool config in the repo, then a check}'',
\par\noindent ''backend'': \{''updates'': [\{''tool'': ''search'', ''text'': ''\emph{In} agent/tools.py \emph{found where the search tool is registered; it currently uses} BingSearch, search\_timeout\_s \emph{defaults to} 10.''\},
\par\noindent \{''tool'': ''test'', ''text'': ''\emph{Switched to} WebSearch, search\_timeout\_s \emph{changed to} 30, \emph{running} tests/test\_tools.py.''\}],
\par\noindent ''frontend\_progress'': [''\emph{Found the search tool config: it uses a different tool now, with a ten-second timeout.}'', ''\emph{Switched to the tool you typed and set the timeout to thirty seconds; running the tests now.}''],
\par\noindent ''frontend\_activity'': ''\emph{Still running the tests.}'',
\par\noindent ''opening'': ''\emph{Done: the search tool is now} WebSearch, search\_timeout\_s \emph{from} 10 \emph{to} 30, \emph{and the related tests pass.}'', ''body'': ''...''\},
\par\noindent ''frontend\_result'': ''\emph{Done: search now uses the tool you gave, the timeout is thirty seconds, and the tests pass. The details are on screen.}'',
\par\noindent ''refs'': [''WebSearch'', ''search\_timeout\_s'']\}
\par\smallskip
\par\medskip\noindent\textbf{Example turn (plan: en, workspace\_task speech+text mishear\_fix stage after\_delegate, n\_updates 1; the term here is only an example)}\par
\par\noindent \{''index'': 0, ''user\_speech'': ''Can you run ruff on the auth module and tell me what it flags?'',
\par\noindent ''frontend\_first'': ''Sure, running that now.'', ''action'': ''delegate'', ''reason'': ''needs to run the linter in the workspace'',
\par\noindent ''mishear'': \{''term'': ''ruff'', ''heard\_as'': ''rough'', ''correction\_speech'': ''No no, I meant this'', ''correction\_typed'': ''ruff'',
\par\noindent ''frontend\_on\_correction'': ''Got it, ruff.'',
\par\noindent ''wrong\_update'': \{''tool'': ''search'', ''text'': ''I can't find a rough script in the repo; searching for anything with that name.'', ''frontend\_progress'': ''I can't find anything called rough in the repo, still looking.''\}\},
\par\noindent ''backend'': \{''updates'': [\{''tool'': ''test'', ''after'': true, ''text'': ''Ran ruff on auth/; it flags two unused imports and a shadowed name.''\}],
\par\noindent ''frontend\_progress'': [''Ruff found three issues in the auth module, all small.''], ''frontend\_activity'': ''Still running the linter.'',
\par\noindent ''opening'': ''Ruff flags three issues in auth: two unused imports and a variable that shadows a builtin.'', ''body'': ''...''\},
\par\noindent ''frontend\_result'': ''Ruff flags three small issues in auth, two unused imports and a shadowed name; the details are on screen.''\}

\par
\endgroup

\end{document}